\PassOptionsToPackage{comma,numbers,sort,compress}{natbib}
\documentclass[letterpaper]{gigaevo-preprint}
\usepackage{natbib}
\usepackage{float,algorithm,algpseudocode,wrapfig}
\usepackage{longtable}
\usepackage{etoc}
\makeatletter
\newcommand{\equationrefalias}[2]{%
  \protected@write\@auxout{}{\string\newlabel{#1}{{\getrefnumber{#2}}{\getpagerefnumber{#2}}{}{\getrefbykeydefault{#2}{anchor}{}}{}}}}
\makeatother

\usepackage{tikz}
\usetikzlibrary{arrows.meta,positioning,fit,backgrounds,calc}
\definecolor{ink}{HTML}{17324D}
\definecolor{simcolor}{HTML}{2579A8}
\definecolor{realcolor}{HTML}{B96935}
\definecolor{knowledgecolor}{HTML}{56846A}
\definecolor{pendingcolor}{HTML}{925421}
\tikzset{
box/.style={draw=ink!40,fill=ink!3,rounded corners=3pt,line width=.7pt,
align=center,inner sep=7pt,font=\sffamily\fontsize{9}{11}\selectfont,
text=ink,minimum height=1cm},
sim/.style={box,draw=simcolor,fill=simcolor!7},
real/.style={box,draw=realcolor,fill=realcolor!8},
knowledge/.style={box,draw=knowledgecolor,fill=knowledgecolor!9},
flow/.style={-{Stealth[length=2.4mm]},draw=ink!75,line width=.85pt},
feedback/.style={flow,dashed},
edge label/.style={font=\sffamily\fontsize{7}{8}\selectfont,fill=white,inner sep=2pt,
text=ink,align=center},
heading/.style={font=\sffamily\bfseries\large,text=ink}}

\definecolor{titlegreen}{HTML}{3C7F32}
\hypersetup{colorlinks=true,allcolors=titlegreen}
\renewcommand{\bibnumfmt}[1]{\textcolor{titlegreen}{[#1]}}
\renewcommand{\HorRule}{\makebox[\linewidth][l]{\color{black}\rule{\textwidth}{1pt}}}
\renewcommand{\titlefont}{\normalfont\bfseries\fontsize{21}{23}\selectfont\color{titlegreen}}
\title{GigaEvo-Robotics: From Failed Rollouts to Reusable Skills for Long-Horizon Tasks in Simulation and on Real Robots}

\DeclareRobustCommand{\coleadmark}{\ding{72}}
\DeclareRobustCommand{\equalcontribmark}{\ding{117}}

\author[1, 2,\coleadmark,\equalcontribmark]{Egor~Cherepanov}
\author[1,\equalcontribmark]{Nikita~Kachaev}
\author[1,\equalcontribmark]{Aleksandr~Ermakov}
\author[1, 2, 3,\equalcontribmark]{Aleksei~Staroverov}
\author[2,\equalcontribmark]{Anatoly~Onishchenko}
\author[2]{Damir~Shodiev}
\author[1, 2]{Artem~Pshenitsyn}
\author[1]{Andrei~Spiridonov}
\author[1]{Konstantin~Soshin}
\author[1]{Alexander~Krapukhin}
\author[1]{Viktoriia~Zinkovich}
\author[4]{Victoria~Smirnova}
\author[1, 3, 4]{Vlad~Shakhuro}
\author[1, 2]{Dmitry~Yudin}
\author[1, 2]{Aleksandr~I.~Panov}
\author[1, 2]{Alexey~K.~Kovalev}
\author[1, 2,\coleadmark]{Tatiana~Zemskova}

\affil[1]{AXXX}
\affil[2]{MIRAI}
\affil[3]{NUST MISIS}
\affil[4]{Lomonosov Moscow State University}

\newcommand{\projectlink}{\url{https://gigaevo-robotics.com/}}
\renewcommand{\projectline}{\smallskip\noindent
  \makebox[\linewidth][l]{\makebox[\textwidth]{\normalfont\large\bfseries
    \urlstyle{same}\projectlink}}\par}
\date{}

\begin{abstract}
\end{abstract}

\begin{document}
\etocdepthtag{main}
\maketitle
\begingroup
\makeatletter\let\@footnotetext\H@@footnotetext\makeatother
\renewcommand{\thefootnote}{\coleadmark}
\footnotetext{These authors jointly led the project.}
\renewcommand{\thefootnote}{\equalcontribmark}
\footnotetext{These authors contributed equally to VERA-Volve, the first version of the
GigaEvo-Robotics pipeline. They developed this version with Damir~Shodiev and
Tatiana~Zemskova for the 2026 BEHAVIOR Challenge.}
\endgroup

\enlargethispage{13pt}
\vspace*{-40pt}
\begin{figure}[H]
\centering
\includegraphics[width=\linewidth]{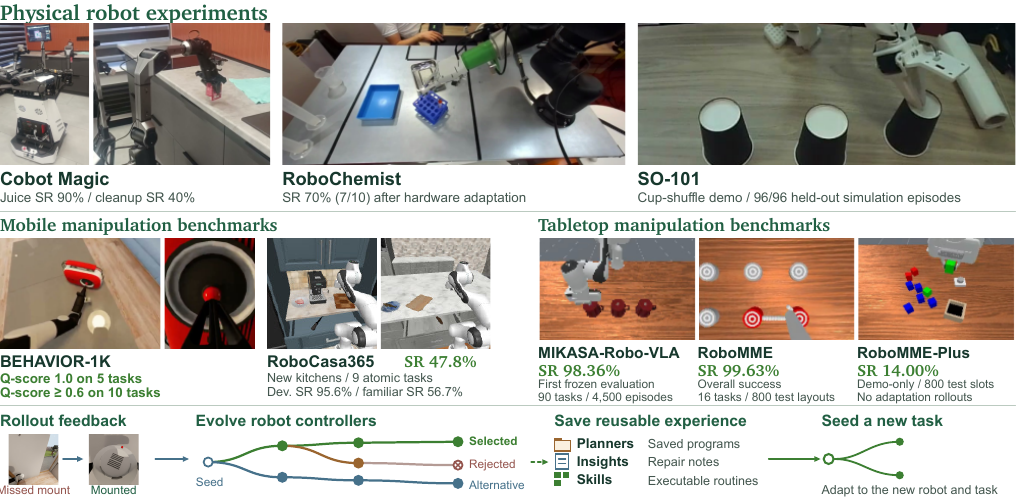}
\vspace{-1em}
\caption{\textbf{Overview of GigaEvo-Robotics.}
Coding agents evolve executable robot controllers through
rollout-driven program refinement and quality-diversity search,
while accumulating reusable skills, textual insights, and complete
planners to inform subsequent searches.
GigaEvo-Robotics achieves state-of-the-art performance on
memory-intensive manipulation benchmarks, reaching 98.36\%
success on MIKASA-Robo-VLA and 99.63\% on RoboMME.
We further demonstrate successful real-to-sim-to-real transfer
of evolved robotic strategies for tabletop and long-horizon
mobile manipulation across three physical robotic platforms.}
\label{fig:pipeline-overview}
\end{figure}

\vspace{-1.2em}
{\absfont\linespread{1.0}\selectfont\noindent\textbf{Abstract:} Developing reliable robot controllers for long-horizon manipulation requires iterative debugging, task-specific adaptation, and the reuse of previously acquired capabilities. We introduce GigaEvo-Robotics, an agentic evolutionary framework for the automated development, refinement, and reuse of robot controllers. The framework combines coding agents, rollout-driven program refinement, and quality-diversity search to evolve executable closed-loop controllers operating on RGB or RGB-D observations and proprioception. Evaluating each offspring and its parent on identical task configurations yields paired rollouts that reveal improvements and regressions and guide evolutionary selection. Experience accumulated during search is distilled into a persistent library of executable skills, textual insights, and complete planners, allowing subsequent searches to build upon previously developed solutions. We conduct an extensive evaluation of GigaEvo-Robotics on long-horizon mobile manipulation, with evolved planners achieving a mean task-level Q-score of 0.689 across the 14 reported BEHAVIOR-1K tasks and perform manipulation tasks in previously unseen RoboCasa365 kitchens without further adaptation. We also evaluate real-to-sim-to-real transfer across different robot embodiments and test the controllers on memory-intensive tabletop tasks, where they achieve 98.36\% success across 90 MIKASA-Robo-VLA tasks and 99.63\% on RoboMME Original. Project website: \projectlink.\par}

\begin{figure}[!t]
    \centering
    \includegraphics[width=\linewidth]{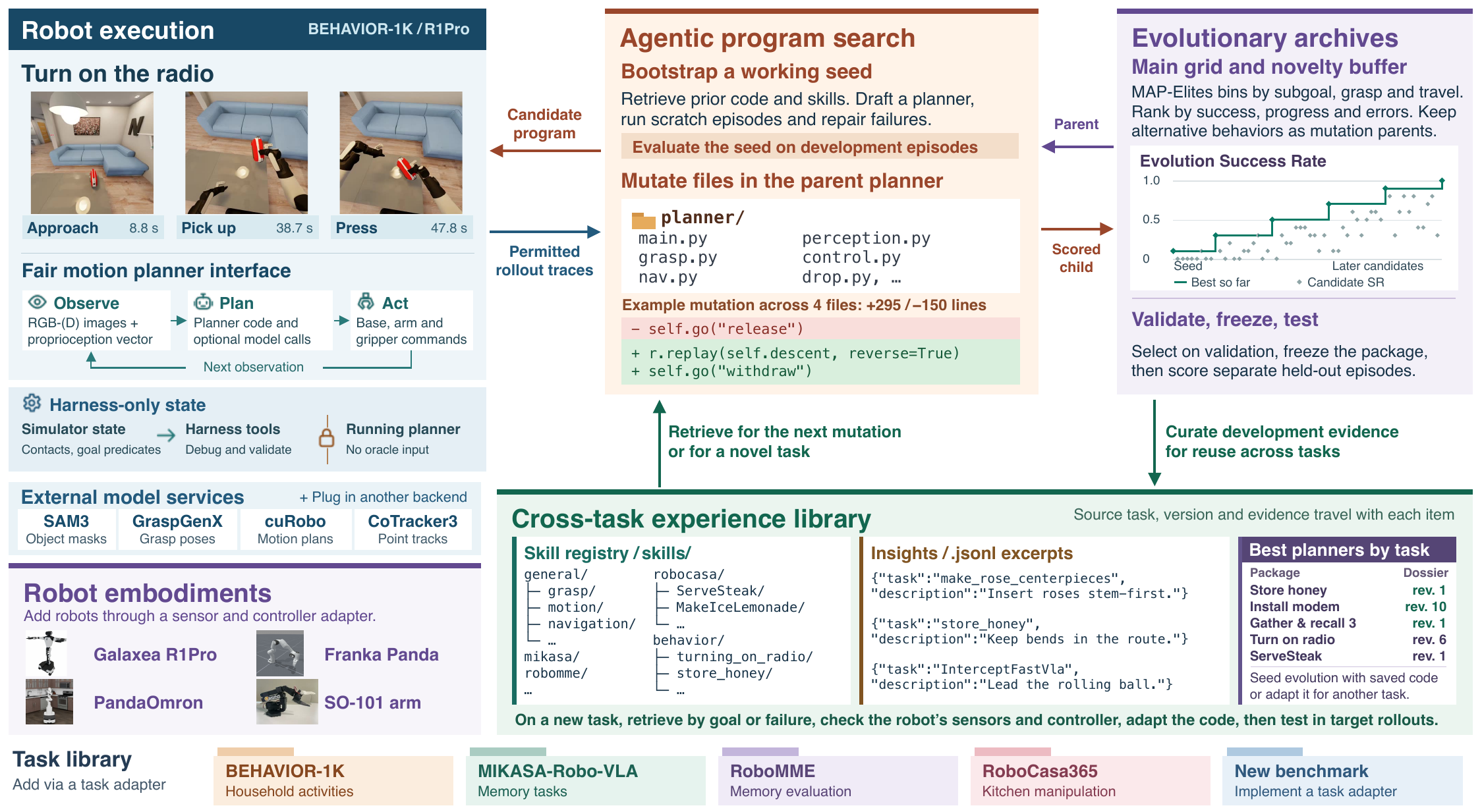}
    \caption{\textbf{Evolution of a closed-loop robot planner.} The planner acts on sensor observations. Between rollouts the coding agent revises its code. The archives retain parents and the cross-task library stores reusable procedures and lessons. The success-rate curve is schematic.}
    \label{fig:method}
\end{figure}

\section{Introduction}
\label{sec:introduction}


Developing general-purpose robotic systems requires the ability to
acquire new capabilities, adapt existing behaviors, and reliably
execute long-horizon tasks. Household manipulation is particularly
challenging because robots must coordinate perception, navigation,
motion planning, and interaction with diverse objects
\citep{li2023behavior1k}. Failures may occur after many successful
interactions, requiring targeted corrections that preserve previously
acquired capabilities. An important research problem is therefore
how to automate robot controller development while accumulating
experience that can inform the acquisition of subsequent capabilities.

Learning-based approaches, including Diffusion Policy
\citep{chi2024diffusion} and vision-language-action (VLA) models
such as OpenVLA~\citep{kim2024openvla},
$\pi_0$~\citep{black2024pi0},
$\pi_{0.5}$~\citep{physicalintelligence2025pi05},
and GR00T~\citep{nvidia2025groot}, have substantially expanded
robotic capabilities. However, reliable long-horizon execution
remains challenging, particularly in partially observable
environments~\citep{dai2026robomme}. A complementary approach
represents robotic behavior as executable programs.
Code as Policies~\citep{liang2023code} demonstrated that language
models can compose perception and control primitives into
robotic behaviors. Voyager~\citep{wang2023voyager} introduced
iterative skill acquisition and reuse in virtual environments.
More recently, ASPIRE~\citep{lu2026aspire} and
RAX~\citep{huang2026rax} have explored automated robot programming
through environmental interaction and iterative refinement,
while AMP1~\citep{chen2026amp} investigates agentic
decision-making during robot execution.

Recent advances in LLM-guided evolutionary optimization provide
additional opportunities for automated program discovery.
Eureka~\citep{ma2024eureka} evolves reward functions for reinforcement
learning, while AlphaEvolve~\citep{novikov2025alphaevolve} and
GigaEvo~\citep{khrulkov2025gigaevo} support evolutionary
optimization of executable programs. Quality-diversity algorithms,
such as MAP-Elites~\citep{mouret2015mapelites}, enable the exploration
of alternative solutions across distinct behavioral regions.
Applying these approaches to robotics introduces specific challenges:
candidate programs must operate under partial observability, coordinate
multiple robotic subsystems, and improve performance across diverse
environment configurations without introducing regressions.

We introduce \textbf{GigaEvo-Robotics}, an agentic evolutionary
framework for the automated development, refinement, and reuse
of executable robot controllers
(Figure~\ref{fig:pipeline-overview}).
The framework treats complete closed-loop controllers as units
of evolutionary optimization, allowing coding agents to modify
perception routines, manipulation strategies, internal memory,
decision-making logic, and recovery mechanisms. Candidate programs
are refined using rollout feedback and evaluated on matched task
instances to identify improvements and regressions relative to
their parents. Quality-diversity archives retain alternative
strategies for subsequent exploration. The resulting controllers
operate using observations and resources permitted by the declared
robot interface.

A central component of GigaEvo-Robotics is experience accumulation
at multiple temporal scales. Controllers maintain internal state
within episodes, evolutionary memory preserves the outcomes of
previous mutations within tasks, and a persistent cross-task
library stores textual insights, versioned executable skills,
and complete robot planners. This experience informs the
initialization and refinement of controllers for subsequent tasks.
The modular architecture supports multiple robotic embodiments,
simulation environments, and external robotic algorithms.
It also enables real-to-sim-to-real workflows
\citep{torne2024rialto}, in which evolutionary search in reconstructed
environments informs the development of controllers for physical
robots.

GigaEvo-Robotics builds on our VERA-Volve entry in the BEHAVIOR
Challenge~\citep{vera2026volve}, which reported 25\% full-task
success on the public challenge instances~\citep{behavior2026public}.\footnote{Official BEHAVIOR Challenge 2026 leaderboard:
\url{https://huggingface.co/spaces/behavior-1k/2026-challenge-leaderboard}.} The present work extends this approach
towards a general framework for evolutionary robot programming
and cumulative experience reuse.

We conduct an extensive validation of the proposed approach. For long-horizon household activities, the planners achieve a mean task-level Q-score of 0.689 across the 14 reported BEHAVIOR-1K tasks~\citep{li2023behavior1k}. On four of these tasks, search finds a planner that solves all ten development layouts. On RoboCasa365~\citep{nasiriany2026robocasa365}, frozen planners complete 43 of 90 trials of individual kitchen tasks in new kitchens. We adapt the resulting strategies to physical manipulation tasks. In a cafeteria, a mobile robot moves juice cartons to a worktop and clears discarded drink packaging from tables. In a laboratory, a robot arm extracts a tube from a rack without disturbing the neighboring tube. 

We also use evolutionary search to develop strategies for tasks in which the robot must remember what it saw earlier to choose its next action. In a physical shell game, a robot arm uses a strategy evolved in simulation to track the cup concealing a target as a person shuffles identical cups, then hovers over its chosen cup. In simulation, the controllers achieve 98.36\% success across 90 memory-intensive tabletop tasks in MIKASA-Robo-VLA~\citep{cherepanov2026mikasa} and 99.6\% on RoboMME Original~\citep{dai2026robomme}. On RoboMME-Plus~\citep{dai2026robommeplus}, we study how evolutionary search can use the provided demonstrations to develop controllers for this class of tasks.

\Needspace{4\baselineskip}
\paragraph{Contributions.}
The main contributions are:

\begin{enumerate}

    \item \textbf{Agentic evolutionary robot programming.}
    We introduce a framework combining coding agents,
    rollout-driven program refinement, quality-diversity search,
    and paired evaluations for the automated development of
    closed-loop robot controllers.

    \item \textbf{Multi-level experience accumulation and reuse.}
    We integrate intra-task evolutionary memory with a persistent
    library of textual insights, executable skills, and complete
    planners, supporting experience-guided initialization and
    refinement across tasks.

    \item \textbf{Real-to-sim-to-real robot development.}
    We demonstrate the transfer of evolutionarily developed
    controllers to physical robots across tabletop and
    long-horizon mobile manipulation tasks. Our approach
    supports multiple levels of environment reconstruction,
    including full-stack digital twins with firmware-level
    emulation and unmodified robot drivers.

    \item \textbf{State-of-the-art performance and extensive
    empirical evaluation.}
    GigaEvo-Robotics achieves state-of-the-art success rates
    of 98.36\% on MIKASA-Robo-VLA and 99.63\% on RoboMME. We further evaluate the framework on
    RoboMME-Plus, BEHAVIOR-1K, and RoboCasa365, investigating
    long-horizon manipulation, controller generalization,
    and performance under restricted environmental feedback.

\end{enumerate}

\section{Related Work}
\label{sec:related}

\paragraph{Learning-based robot control.}
Diffusion Policy~\citep{chi2024diffusion} models visuomotor
control through conditional action generation. Early approaches to multimodal transformer-based control
explored fine-tuning pretrained models for action generation
in both virtual and real environments~\citep{staroverov2023fine}. 
More recent vision-language-action models, including
OpenVLA~\citep{kim2024openvla},
$\pi_0$~\citep{black2024pi0},
$\pi_{0.5}$~\citep{physicalintelligence2025pi05}, and
GR00T~\citep{nvidia2025groot}, leverage large-scale pretraining
to acquire instruction-conditioned robotic behaviors.
In object-goal navigation, OVSegDT~\citep{zemskova2025ovsegdt}
integrates open-vocabulary semantic segmentation into a
transformer-based navigation policy.
At the level of sequential decision-making,
ZeroHero~\citep{sorokin2026zerohero} trains compact language
agents through expert imitation and reinforcement learning
for multi-step interactive tasks.
GigaEvo-Robotics instead optimizes the implementation of
executable controllers, allowing perception, memory,
decision-making, and recovery mechanisms to be modified
directly through source code. Learned models can themselves
serve as components of these controllers, making evolutionary
robot programming complementary to policy learning.

\paragraph{Language-model planning and agentic robot programming.}
Prior work surveys how pretrained language models generate action plans for
embodied agents~\citep{kovalev2022application} and evaluates different
modes of plan generation~\citep{sarkisyan2023evaluation}.
Subsequent planning systems structure reasoning through specialized agents or
dynamic scene representations: HELP~\citep{korchemnyi2026help} assigns
household planning subtasks to specialized language-model agents,
LookPlanGraph~\citep{onishchenko2027lookplangraph} updates a scene graph from
the agent's camera during execution, and SG-RAPL~\citep{yudin2026scene}
uses scene graphs for high-level action planning on a humanoid robot.
Complementary research on structured scene representations explores
object-aware multimodal 3D mapping~\citep{yudin2025m3dmap}
and dynamic scene graph generation from video~\citep{makarov2026scenegraphvlm}.
Semantic 3D scene graphs support language-based spatial
reasoning~\citep{zemskova20253dgraphllm} and open-vocabulary
object grounding~\citep{linok2025beyond}, enabling language-based
planners to resolve object references in task instructions and
associate planned actions with specific objects in the environment.
To catch infeasible plans before execution, LLMs can check action sequences for
common-sense errors~\citep{grigorev2024common} or combine language reasoning
with linear temporal logic as in VerifyLLM~\citep{grigorev2025verifyllm}.
SayCan~\citep{ahn2022saycan} grounds language-based task reasoning in learned
estimates of skill feasibility.
IGOR~\citep{volovikova2024instruction} combines language-model planning
with goal-conditioned reinforcement learning for instruction following,
while SuperIgor~\citep{volovikova2026self} jointly improves the planner
and the execution policy through iterative feedback from agent interaction.
Code as Policies~\citep{liang2023code} represents robotic behaviors
directly as executable programs composing perception and control interfaces.

Recent agentic robot programming frameworks move beyond single-shot synthesis
to refine executable controllers through closed-loop interaction.
ASPIRE~\citep{lu2026aspire} pairs a coordinator--actor coding-agent loop with
a robot execution engine that records per-primitive multimodal traces
(keyframes, visual overlays, grasp candidates, and planner statuses) for
failure attribution and iterative repair; it broadens exploration with
synchronous top-$k$ evolutionary branching on debug seeds and consolidates
verifier-checked fixes into an in-context skill library guided by task
curriculum and backward reruns.
RAX~\citep{huang2026rax} scales autonomous online exploration across
embodiments through a frontend--backend tool interface exposing raw control,
RGB-D sensing, force feedback, and kinematic helpers without policy training or
hand-engineered action primitives: the agent initially acts via tool calls,
compiles working 3D perception and planning logic into modular Python control
programs (with review feedback and exception-triggered fallback to the agent
under unexpected variations), and parallelizes exploration across environments.
HiPhys-RSI~\citep{huawei2026hiphys} iteratively refines hierarchical executable
pipelines from execution traces and video while routing between programs and
learned policies at inference, and AMP1~\citep{chen2026amp} explores an
execution-time paradigm in which a frontier model generates and adapts code
online during robot interaction.
Compared to ASPIRE and RAX (Table~\ref{tab:agent-roles}), GigaEvo-Robotics
differs along three axes. First, instead of synchronous top-$k$ selection by
aggregate score (ASPIRE) or open-ended workspace exploration and code
versioning (RAX), it organizes search around asynchronous
MAP-Elites~\citep{mouret2015mapelites} quality-diversity archives and
regression-aware paired parent--child evaluations across matched task layouts,
distinguishing genuine repairs from cross-layout regressions before cell
competition. Second, rather than relying on isolated per-task debugging traces
or workspace scratchpad notes, it couples lineage mutation history with
outcome-conditioned intra-task evolutionary memory that models immediate and
delayed fitness gains. Third, GigaEvo-Robotics freezes the evolved controller
for standalone sensor-constrained execution with no test-time LLM calls,
avoiding online model-in-the-loop control~\citep{chen2026amp},
incremental block generation during evaluation~\citep{lu2026aspire}, and
exception-based agent fallback~\citep{huang2026rax}.

\paragraph{LLM-guided evolutionary optimization.}
FunSearch~\citep{romeraparedes2024funsearch} combines
LLM-generated programs with automated evaluation and
population-based search.
AlphaEvolve~\citep{novikov2025alphaevolve} extends evolutionary
program optimization to diverse scientific and algorithmic
problems, while ShinkaEvolve~\citep{lange2025shinkaevolve}
investigates sample-efficient program evolution through
parent selection and code novelty.
GigaEvo~\citep{khrulkov2025gigaevo} provides an extensible
framework for LLM-guided evolutionary optimization.
In robotics, Eureka~\citep{ma2024eureka} applies evolutionary
search to reward function design for reinforcement learning,
and ASPIRE~\citep{lu2026aspire} uses round-based evolutionary
branching over top-scoring control programs to escape local
debugging loops.
GigaEvo-Robotics builds upon GigaEvo and
MAP-Elites~\citep{mouret2015mapelites} to evolve complete
closed-loop robot controllers asynchronously. Its selection
mechanism accounts for full-task success, intermediate
progress, behavioral diversity across main and novelty
archives, and regressions observed during matched rollout
evaluations.

\paragraph{Memory and cumulative experience.}
Memory-intensive manipulation requires retaining information
that may no longer be available in the current observation,
as studied in RoboMME~\citep{dai2026robomme} and
MIKASA-Robo-VLA~\citep{cherepanov2026mikasa}.
MemoryVLA~\citep{shi2025memoryvla} addresses this problem
through learned perceptual and cognitive memory.
A complementary direction concerns experience accumulation
across tasks. Voyager~\citep{wang2023voyager} maintains
a growing library of executable skills in an open-ended
virtual environment. In robotics, ASPIRE~\citep{lu2026aspire}
distills validated repairs into compact in-context textual
skills (failure signatures, applicability conditions, and
repair strategies) admitted after independent reproduction on
the source task, whereas RAX~\citep{huang2026rax} pairs
session-level workspace notes with a versioned repository of
executable skills committed only after unattended execution
succeeds.
GigaEvo-Robotics integrates three distinct levels of memory:
controller state within episodes, outcome-conditioned
evolutionary memory within a task, and a persistent
cross-task library unifying textual insights, staged versioned
executable skills, and complete planner packages. Unlike systems that admit skills only after full task or
subtask execution succeeds, GigaEvo-Robotics can also extract
candidate skills from verified intermediate subgoals before
full-task success is reached.

\paragraph{Mobile manipulation benchmarks.}
BEHAVIOR-1K~\citep{li2023behavior1k} and RoboCasa365~\citep{nasiriany2026robocasa365}
provide simulated household activities. Mind and Motion Aligned~\citep{kachaev2025mind}
introduces an Isaac Sim benchmark that jointly evaluates task planning and
low-level control for mobile manipulation.

\paragraph{Real-to-sim-to-real robot development.}
RialTo~\citep{torne2024rialto} improves manipulation policies
through reinforcement learning in reconstructed simulation
environments.
DreMa~\citep{barcellona2025drema} constructs compositional
world models to generate additional trajectories for
imitation learning.
GigaEvo-Robotics uses reconstructed environments for
evolutionary optimization of executable robot controllers.
The resulting strategies can subsequently be adapted to
physical embodiments, providing a program-based alternative
to policy optimization in digital twins.





\section{Method}
\label{sec:method}

GigaEvo-Robotics formulates robot controller development as evolutionary
search over executable programs (Figure~\ref{fig:method}). The framework
operates at three temporal scales. Within an episode, a controller maps
sensor observations and internal state to robot actions
(Section~\ref{sec:method-interface}). Within a task, coding agents construct
initial controllers (Section~\ref{sec:method-bootstrap}), propose
source-code mutations (Section~\ref{sec:method-mutation}), and refine
alternative strategies using rollout evidence
(Section~\ref{sec:method-evolution}).
Evolutionary memory informs subsequent mutations
(Section~\ref{sec:method-memory}), while a persistent library of skills,
insights, and complete planners supports experience reuse across tasks
(Section~\ref{sec:method-experience}).

We use the term \emph{planner} to denote a complete closed-loop robot
controller implemented as a multi-file Python package. An initial package is
called a \emph{seed}, an evaluated candidate selected for modification is a
\emph{parent}, and the resulting modified package is a \emph{child}. Each
submitted package is identified by its content hash. GigaEvo~\citep{khrulkov2025gigaevo}
provides asynchronous program search and evolutionary memory, and
MAP-Elites~\citep{mouret2015mapelites} provides the basis for behavior-conditioned
archives. GigaEvo-Robotics integrates these mechanisms with a sensor-constrained
execution interface, matched rollout evaluation, and persistent robotic
experience. The description below follows the reference implementation and
identifies optional mechanisms where relevant. Historical experiments may
use different resolved configurations.

\subsection{Sensor-constrained planner interface and task objective}
\label{sec:method-interface}

\paragraph{Task formulation.}
A robotic task $T$ defines an embodiment $E_T$, including its controller,
state space $\mathcal X_T$, observation space $\mathcal O_T$, action space
$\mathcal U_T$, initial-state distribution $\rho_T$, transition model $p_T$,
observation model $\Omega_T$, official success predicate $G_T$, and maximum
episode horizon $H_T$. At reset, the simulator samples a latent robot and
scene state $x_0\sim\rho_T$. At each control step, the observation satisfies
$o_t\sim\Omega_T(\cdot\mid x_t)$, and executing action $a_t$ induces a transition
$x_{t+1}\sim p_T(\cdot\mid x_t,a_t)$. A task instruction, when provided, is
available through the declared interface.

The planner receives RGB camera observations $I_t$, optional depth $d_t$,
and proprioceptive measurements $q_t$, such as joint positions and gripper
opening. Its internal state $h_t$ persists across control steps and is
initialized at episode reset. We represent one closed-loop control step as
\begin{equation}
    o_t=(I_t,d_t,q_t),\qquad
    (a_t,h_{t+1})=P(o_t,h_t\mid\Gamma_T),
    \label{eq:robot-step}
\end{equation}
where $\Gamma_T$ denotes the declared task information, calibration, runtime
services, and fixed priors available to the planner. For stochastic implementations, the right-hand side denotes a draw
from the conditional output distribution of $P$. Internal state may retain an earlier visual cue, an estimated
object pose, the current execution stage, or information required for recovery.
Subsequent actions use fresh observations after the preceding motion.

\paragraph{Executable representation.}
The worker reconstructs a package from its content-addressed manifest and
loads its entry point, typically \texttt{main.py}. The function
\texttt{make\_planner(spec)} constructs a controller using the declared robot
specification. The worker calls \texttt{reset(info)} at episode initialization
and repeatedly invokes \texttt{act(obs)}, which returns the action vector
expected by the adapter. The internal state update in Eq.~\eqref{eq:robot-step}
is implemented within the controller. Perception, navigation, manipulation,
and recovery logic may be implemented in separate source files and may call
pinned skill versions (Appendix~\ref{app:robot-interface}).

\paragraph{Optimization objective.}
A rollout $\tau$ contains the sequence of states, observations, and actions
from reset to termination. The benchmark assigns $G_T(\tau)\in\{0,1\}$ according
to its official task-success condition. Let $\Pr_T^P$ denote the rollout
distribution induced by planner $P$ on task $T$, and let $\mathcal P_T$ denote
the set of packages compatible with the embodiment and observation contract.
The ideal optimization objective is
\begin{equation}
    J_T(P)=\mathbb E_{\tau\sim\Pr_T^P}[G_T(\tau)],\qquad
    P^\star\in\arg\max_{P\in\mathcal P_T}J_T(P).
    \label{eq:robot-objective}
\end{equation}
In practice, evolutionary search returns a planner $P_B$ under a configured
budget $B$. The budget may constrain submitted children, interactive trials,
coding-agent turns, and execution time. Seed construction, scored evaluations,
and required rechecks contribute to development cost. Official success can
remain zero until the final required action. BEHAVIOR-1K~\citep{li2023behavior1k}
also reports a Q-score based on satisfied goal conditions. The search uses
additional progress measurements to distinguish partially successful
controllers, as described in Section~\ref{sec:method-evolution}.

\paragraph{Information isolation.}
The framework separates the information available to the running planner,
the coding agent, and the evaluator. At deployment, the planner receives
only the observations and resources declared by the task, without access to
undeclared simulator ground-truth poses or goal predicates. The evaluator
may use privileged simulator state for success and progress measurements.
Between rollouts, the coding agent receives a filtered record of execution.
Under strict feedback, this record may include official outcomes, planner
logs, robot-camera frames, and diagnostics derived from permitted sensors.
Simulator-assisted feedback can additionally expose selected contact or
subgoal measurements. The selector may use private progress measurements in
either mode. Information restrictions also apply to interactive trials and
retrieved experience, including access to historical planner packages
(Appendix~\ref{app:robot-feedback}). The permitted feedback profile is part
of the experimental condition and must comply with the target benchmark's
protocol.

\begin{wrapfigure}{r}{0.38\linewidth}
    \vspace{-2em}
    \centering
    \includegraphics[width=\linewidth]{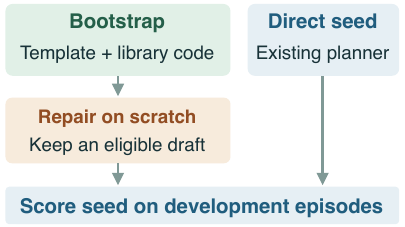}
    \caption{\textbf{Seed initialization.} The framework repairs a template on scratch episodes or loads an existing planner. In either case, it scores the seed on development episodes.}
    \label{fig:seed-initialization}
    \vspace{-2em}
\end{wrapfigure}

\paragraph{Runtime services and geometric priors.}
The modular execution interface allows planners to invoke external robotic
algorithms on permitted observations and declared priors. For example,
SAM3~\citep{carion2026sam3segmentconcepts} can segment an object in RGB,
and the masked pixels can be back-projected using depth and camera
calibration to construct a point cloud for grasp generation with
GraspGenX~\citep{han2026graspgenx}. Other supported services include
cuRobo~\citep{sundaralingam2023curobo} for motion planning and
CoTracker3~\citep{karaev2024cotracker3simplerbetterpoint} for point tracking.
Coding agents can modify the conditions under which services are invoked,
combine their outputs with other controller components, and implement
fallback behavior. Additional services can be registered under the same
information restrictions.

Some task profiles additionally declare fixed geometric assets. For example,
the saved \emph{turn on the radio} planner uses a known room map and a CAD
model of the radio. Its current object pose is estimated from observations,
and the controller reacquires the radio after moving the base. Such assets
constitute explicit priors beyond sensor observations and are reported with
the corresponding task profile (Appendix~\ref{app:robot-evidence}).

\subsection{Experience-guided initialization}
\label{sec:method-bootstrap}

Evolution requires an executable initial candidate that establishes a
baseline and produces rollout evidence for subsequent refinement. The
framework supports automatic seed construction from a controller template
and direct initialization from an existing package (Figure~\ref{fig:seed-initialization}).
In automatic bootstrap,
the coding agent receives a runnable robot-specific template
(Appendix~\ref{app:bootstrap-template}), the task goal, the permitted robot
interface, and compatible experience retrieved from the library. It can
adapt existing modules after inspecting their sensor requirements,
coordinate frames, controller commands, and dependencies.

We distinguish four episode sets when the full evaluation protocol is
used: scratch episodes $S$ for seed construction and selection, development
episodes $D$ for evolutionary search, validation episodes $V$ for final
planner selection, and held-out episodes $U$ for evaluation of the frozen
planner. Scratch and development outcomes inform program construction.
Validation selects among already constructed candidates, while held-out
outcomes are excluded from search and experience extraction.

\paragraph{Progressive subgoal-based bootstrap.}
The coding agent constructs and refines a sequence of drafts using interactive
scratch trials, where enabled. Each submitted draft is subsequently scored on
the designated scratch set. To provide a useful ranking before the first
full-task success, the reference bootstrap uses a progressively extended
prefix of ordered subgoals. Let $m$ be the number of annotated subgoals,
$s_i(P)=G_T(\tau_i)$ the official success indicator, and $v_{ij}(P)\in\{0,1\}$
indicate whether subgoal $j$ has been verified by the end of episode $i$.
For prefix length $p\in\{1,\ldots,m\}$, the score is
\begin{equation}
    \operatorname{Pref}_p(P)=\frac{1}{|S|}\sum_{i\in S}
    \left[s_i(P)+\frac{1-s_i(P)}{p}
    \sum_{j=1}^{p}\prod_{r=1}^{j}v_{ir}(P)\right].
    \label{eq:method-prefix}
\end{equation}
An unsuccessful episode receives credit only for its consecutively verified
prefix, whereas official success receives unit credit regardless of the
intermediate annotations. Tasks without annotated subgoals use zero prefix
score. Drafts are ranked lexicographically by scratch success rate, current
prefix score, overall verified progress, and next-subgoal progress, with
recency breaking ties. When the measured prefix score reaches the configured
threshold, the prefix is extended, provided further subgoals remain. The next
draft starts from the best measured package under the current ranking
(Figure~\ref{fig:robot-prefix}). This curriculum changes the draft-ranking
criterion rather than the task's official success predicate.

\begin{wrapfigure}{r}{0.38\linewidth}
    \vspace{-1.5em}
    \centering
    \includegraphics[width=\linewidth]{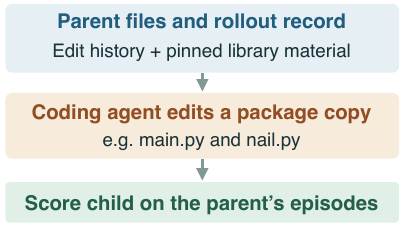}
    \caption{\textbf{Rollout-conditioned mutation.} The agent edits a copy of the parent package using rollout evidence, edit history, and pinned library material. The evaluator scores the child on the parent's development episodes.}
    \label{fig:mutation-workflow}
\end{wrapfigure}

The reference recipe evaluates up to three drafts and retains at most one,
with up to four interactive calls of at most three scratch episodes per
draft. By default, a completed scratch evaluation is sufficient for seed
eligibility, including a draft with zero full-task successes. An optional
quality gate requires a specified metric to exceed a configured threshold.
The full bootstrap procedure and independent resource limits are described
in Appendix~\ref{app:robot-bootstrap}.

Alternatively, search may start directly from a compatible existing package,
including a planner saved during an earlier search. The historical radio run,
for example, used a fixed known-map v23 planner
(Appendix~\ref{app:robot-evidence}). In either initialization mode, retained
seeds receive a separate scored evaluation on $D$ before they are offered to
the archives. These development evaluations, rather than scratch scores,
establish the baselines for subsequent evolutionary comparisons.
Algorithm~\ref{alg:planner-search} summarizes the complete search procedure.

\subsection{Rollout-conditioned program mutation}
\label{sec:method-mutation}

A mutation is a source-code transformation of a previously evaluated parent
package $P_k$, conditioned on the task and available development experience
(Figure~\ref{fig:mutation-workflow}).
The harness reconstructs the parent in a working directory and provides three
complementary sources of context. The first, $E_D(P_k)$, is the filtered
record of the parent's development evaluations. The second, $C_k$, contains
available mutation history and optional recommendations from intra-task
evolutionary memory. The third, $K_k$, contains permitted experience retrieved
from the library snapshot pinned for this mutation. Writing $\mathcal M_\theta$
for the coding agent with model and settings $\theta$, the proposed child is
\begin{equation}
    P'_k\sim\mathcal M_\theta\big(P_k,T,E_D(P_k),C_k,K_k\big).
    \label{eq:robot-mutation}
\end{equation}
The operator acts on the controller implementation rather than on a fixed
parameter vector or a predefined sequence of actions. A single mutation may
therefore change multiple interacting modules, modify the controller's
internal memory, introduce a new recovery strategy, or alter how external
services are composed. Here $k$ indexes an individual mutation, not a
synchronous evolutionary generation.

When interactive evaluation is enabled, the agent can test its working copy
on selected development episodes and revise it before submission. The
submitted package is checked against the declared entry point and editable
path constraints. Empty, unchanged, or detected duplicate submissions do
not proceed as new scored candidates. Valid submissions are stored by
content hash, enabling the evaluator to reconstruct the exact source tree.
Only a fresh, complete evaluation on the designated development set $D$
provides the child's selectable fitness. Interactive trial outcomes guide
editing but do not enter this fitness directly.

\begin{figure}[htbp]
    \centering
    \includegraphics[width=\linewidth]{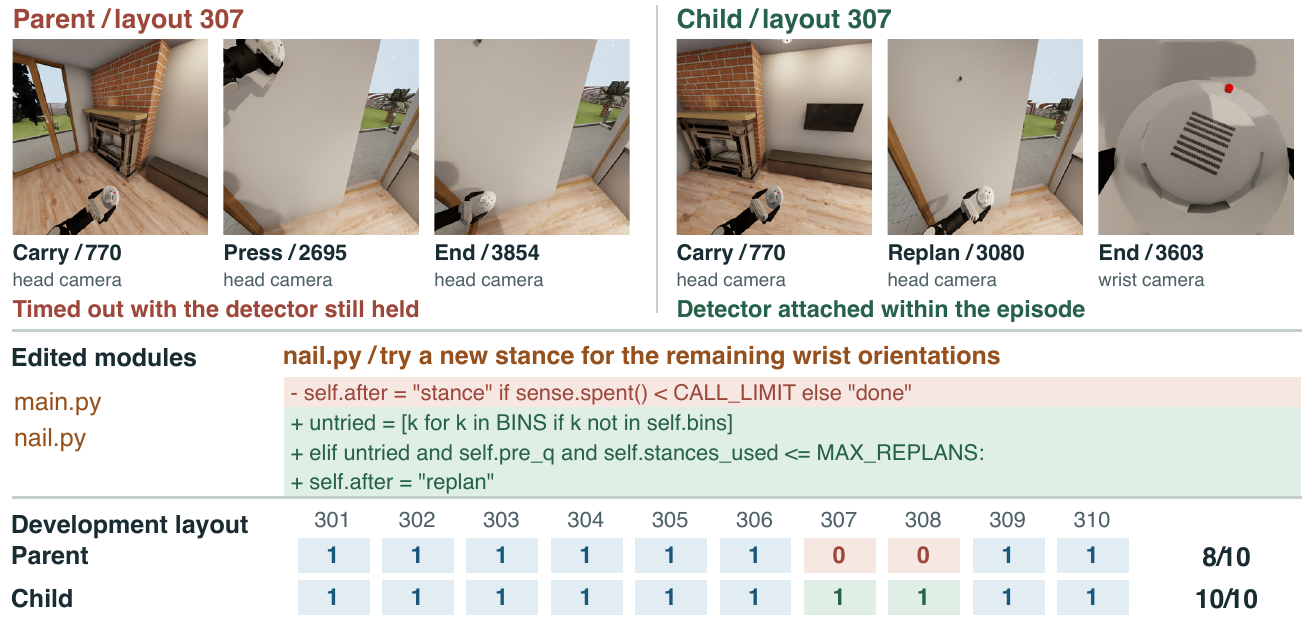}
    \caption{\textbf{Changing the base stance to mount a smoke detector.}
    Each filmstrip follows a separate rollout on BEHAVIOR-1K layout 307, from
    carrying the detector to the last recorded frame. The head and wrist views
    show what the robot saw. The evaluator determined whether the detector was
    attached. The selected lines from the patch add a stance for untried wrist orientations.
    On the same ten development layouts, the child retained all eight parent
    successes and completed layouts 307 and 308 as well. The source records are in
    Appendix~\ref{app:robot-evidence}.}
    \label{fig:paired-install}
\end{figure}

Figure~\ref{fig:paired-install} illustrates a mutation that modifies multiple
modules of a smoke-detector installation planner. The parent carried the
detector to the wall but failed to mount it on two of ten development
layouts. Its recovery routine retried from the same base stance. The child
modified both \texttt{main.py} and \texttt{nail.py} to select a second stance
for the remaining wrist orientations. It completed the two previously failed
layouts while retaining all eight parent successes. The example illustrates
how a semantic modification can target a localized failure without replacing
the entire controller. Its archive disposition follows the selection rules
in Section~\ref{sec:method-evolution}.

\subsection{Paired quality-diversity evolution}
\label{sec:method-evolution}

The search maintains two archives of evaluated controllers. Admission of a
child involves two distinct decisions: a regression-aware comparison against
its parent on matched episodes, followed by competition for a cell in a
behavior-conditioned archive. The first determines whether the modification
is eligible for retention, while the second determines whether the candidate
is retained as a representative of its behavioral region.

\begin{algorithm}[!t]
\small
\caption{Evolutionary search and final evaluation for one robot task}
\label{alg:planner-search}
\begin{algorithmic}[1]
    \Require Task $T$, initial library $\mathcal L_0$, budget $B$, seed recipe, stopping criteria, shortlist size $K$
    \Require Scratch, development, validation, and held-out episode sets $S,D,V,U$ as required by the protocol
    \Ensure Search archives and, when finalization succeeds, frozen planner manifest and held-out success rate
    \State Initialize archives and, if enabled, evolutionary memory
    \State Bootstrap seeds on $S$ using $\mathcal L_0$, or load specified packages
    \State Score seeds on $D$ and offer valid seeds to the archives
    \If{no eligible parent exists} \State Stop and record the disposition \EndIf
    \While{child budget remains, target is unmet, and no-child limit is not reached}
        \State Select an eligible parent $P_k$ from the archives
        \State Pin the library view and retrieve permitted experience $K_k$
        \State Construct filtered evidence $E_D(P_k)$ and context $C_k$, including optional memory assignment
        \State Propose $P'_k\sim\mathcal M_\theta(P_k,T,E_D(P_k),C_k,K_k)$
        \If{no eligible new package is submitted}
            \State Record the attempt and any applicable memory endpoint
            \State \textbf{continue}
        \EndIf
        \State Evaluate $P'_k$ on $D$ using Eq.~\eqref{eq:robot-step}
        \If{the evaluation is invalid or incomplete after retries}
            \State Record the outcome and any applicable memory endpoint
            \State \textbf{continue}
        \EndIf
        \State Compute $F_D(P'_k)$ and $b_D(P'_k)$
        \State Apply paired admission against $P_k$, including required rechecks
        \State If permitted, attempt insertion into the selected archive cell
        \State Record the outcome, archive disposition, and applicable memory endpoint
        \State Make eligible development records available for experience writing and skill extraction
    \EndWhile
    \If{final evaluation is enabled and search completes successfully}
        \State Rank valid archive members on $D$ and evaluate the top $K$ on $V$
        \State Require complete, valid validation records and select $P_B$ by validation success, breaking ties by development rank
        \State Freeze $P_B$ and its dependencies, then evaluate on $U$
        \State \Return frozen manifest and held-out success rate
    \EndIf
\end{algorithmic}
\end{algorithm}

\paragraph{Quality and partial progress.}
For an episode $i$ in the development set $D$, the evaluator records the
official success indicator $s_i(P)$, the fraction of verified subgoals
$g_i(P)$, and the progress $u_i(P)\in[0,1]$ toward the first unverified
subgoal. When $m>0$ subgoals are specified,
\begin{equation}
    g_i(P)=\frac{1}{m}\sum_{j=1}^{m}v_{ij}(P),\qquad
    \operatorname{SR}_D(P)=\frac{1}{|D|}\sum_{i\in D}s_i(P).
    \label{eq:method-progress}
\end{equation}
Subgoal verification can require sustained satisfaction of a predicate and
verification of its prerequisites. Once verified, a subgoal remains credited
for development progress even if its condition subsequently ceases to hold.
The next-subgoal metric records the best measured partial progress toward
the first unverified subgoal and equals one when all subgoals are verified.
Missing progress diagnostics contribute zero. Incomplete evaluations do not
receive a selectable score.

The main archive uses the lexicographic quality tuple
\begin{equation}
    F_D(P)=\big(\operatorname{SR}_D(P),\bar g_D(P),\bar u_D(P),-e_D(P)\big),
    \label{eq:method-fitness}
\end{equation}
where the bars denote averages over $D$ and $e_D(P)$ counts episodes ending
with planner exceptions. Official task success has priority over intermediate
progress. The progress metrics distinguish controllers with equal success
rates, including candidates that have yet to complete the task. These metrics
are distinct from the benchmark's official Q-score, which measures completion
of its own goal conditions. A profile can use Q-score as its stopping target
while retaining Eq.~\eqref{eq:method-fitness} for main-archive competition.

\paragraph{Behavior-conditioned archives.}
Following MAP-Elites~\citep{mouret2015mapelites}, the quality of a controller
is distinguished from its behavioral descriptor. The reference descriptor is
\begin{equation}
    b_D(P)=\frac{1}{|D|}\sum_{i\in D}
    \big(f_i(P),r_i(P),\ell_i(P)\big),
    \label{eq:method-descriptor}
\end{equation}
where $f_i$ is the furthest verified subgoal index (zero if none), $r_i$ is
the fraction of control steps spent holding an object, and $\ell_i$ is the
distance traveled by the mobile base. Descriptor coordinates are discretized
into cells with adaptive bounds. The main archive $\mathcal A^{\mathrm{main}}$
retains high-quality representatives using $F_D$, subject to its tie and
capacity rules. The novelty archive $\mathcal A^{\mathrm{nov}}$ uses a finer
behavioral grid and favors recent representatives, including eligible
alternatives with mixed improvements and regressions. Its retention rule
provides additional exploration without defining a separate novelty-distance
objective. Descriptor coordinates can be uninformative for particular
embodiments or tasks, such as base displacement for a stationary robot.

\paragraph{Parent selection.}
When both archives contain eligible parents, the initial sampling distribution
is a mixture of tournament selection from the main archive and uniform
selection from the novelty archive:
\begin{equation}
    p(P\mid\mathcal A)=\alpha p_{\mathrm{tour}}(P\mid\mathcal A^{\mathrm{main}})
    +(1-\alpha)p_{\mathrm{unif}}(P\mid\mathcal A^{\mathrm{nov}}),
    \label{eq:method-parent-selection}
\end{equation}
where $\mathcal A=(\mathcal A^{\mathrm{main}},\mathcal A^{\mathrm{nov}})$ and
$\alpha$ controls the initial archive-selection probability. The main
archive tournament ranks candidates lexicographically by quality, using
recency to break ties. Availability of eligible parents, including whether a
parent is already being edited, can modify the effective sampling process.
Appendix~\ref{app:robot-search} specifies the cell discretization, archive
capacities, and sampling rules, and Figure~\ref{fig:radio-map} shows a measured
archive from a radio turn-on search.

\paragraph{Regression-aware paired admission.}
Each child with a complete evaluation is compared against the stored parent
outcomes on episodes matched by seed, layout, and style. Define the
per-episode outcome tuple $z_i(P)=(s_i(P),g_i(P),u_i(P))$, and let
$\succ_\epsilon$ denote lexicographic comparison with the configured
coordinate-wise tolerances. The sets of improvements and regressions are
\begin{equation}
    \begin{aligned}
        D^+(P,P')&=\{i\in D:z_i(P')\succ_\epsilon z_i(P)\},\\
        D^-(P,P')&=\{i\in D:z_i(P)\succ_\epsilon z_i(P')\}.
    \end{aligned}
    \label{eq:method-paired-sets}
\end{equation}
This comparison distinguishes modifications that recover previously failed
episodes from those that exchange successes or partial progress across
configurations, even when their aggregate success rates coincide. In the
smoke-detector example, the child improves two episodes without regressions
on the other eight.

Pure improvements follow the ordinary archive-routing rule, subject to a
required recheck for marginal gains. Mixed outcomes may be offered directly
to the novelty archive with a configured probability, while certain
success-priority improvements qualify for ordinary routing after replication.
Equivalent outcomes may be retained through a neutral-drift rule. Persistent
regressions without gains are rejected under the reference rules. A recheck
repeats the child's evaluation on the matched panel and compares it with the
stored parent outcomes. The first evaluation supplies the archive fitness.
These are regression-aware selection heuristics on the development panel,
not statistical guarantees of improvement on unseen episodes.

If comparable episode records are unavailable, the reference gate bypasses
the paired comparison. If comparable records exist but the episode keys
differ, the child is rejected. A child passing the paired comparison must still satisfy the selected
archive's cell-retention rules. In particular, improving a parent does not
necessarily imply replacing an incumbent with higher quality in the child's
target cell. Algorithm~\ref{alg:robot-gate} gives the complete admission,
recheck, and routing procedure, including the treatment of seeds and parents
without comparable episode records.

\subsection{Intra-task evolutionary memory}
\label{sec:method-memory}

Evolutionary search generates information about both successful and
unsuccessful controller modifications. GigaEvo-Robotics reuses this
information through two complementary mechanisms: mutation history and,
when enabled, the Memory V2 system provided by the pinned
GigaEvo~\citep{khrulkov2025gigaevo} core. Mutation history retains previous
repair hypotheses, attempted modifications, and measured outcomes associated
with the parent and available lineage. Memory V2 maintains a bank of textual
cards describing repair hypotheses or program strategies, allowing relevant
experience to inform subsequent mutations. Both mechanisms operate across
rollouts and are distinct from the controller state $h_t$, which is reset at
the beginning of each episode.

\paragraph{Contextual recommendation.}
Let $\mathcal B_k$ denote the memory bank available at mutation $k$, and
$\xi_k$ the parent context, including normalized primary fitness, behavioral
coordinates, and search stage. The memory policy proposes an eligible card
$c_k\in\mathcal B_k$ or abstains. Conditional on proposing a card, a separate
randomized assignment $a_k\in\{0,1\}$ determines whether its text is delivered
to the coding agent. Both assignments retain ordinary mutation history and
permitted rollout evidence. Abstracting away additional diagnostics, the intra-task context in
Eq.~\eqref{eq:robot-mutation} can be represented as
\begin{equation}
    C_k=\big(\mathcal H_k(P_k),R_k\big),\qquad
    R_k=\begin{cases}
        \operatorname{text}(c_k), & \text{if a proposed card is delivered},\\
        \varnothing, & \text{otherwise},
    \end{cases}
    \label{eq:method-memory-context}
\end{equation}
where $\mathcal H_k(P_k)$ denotes available mutation history. Other enabled
diagnostics can accompany this context under the task's feedback policy.

\paragraph{Outcome-conditioned utility estimation.}
Memory V2 estimates the effect of providing a recommendation rather than
ranking cards solely by textual relevance. For a valid evaluated child, the
immediate target is the oriented change in the primary metric normalized by
its declared range. When this metric is success rate, the target reduces to
\begin{equation}
    y_k=\operatorname{SR}_D(P'_k)-\operatorname{SR}_D(P_k).
    \label{eq:method-memory-gain}
\end{equation}
A Bayesian regression predicts this gain conditioned on the card, parent
context, and delivery assignment. A separate probabilistic model estimates
the probability of an invalid outcome. The models distinguish valid and
invalid terminal outcomes from censored attempts. Invalid terminals inform
the invalidity model without contributing an observed numeric gain.

Memory V2 also accounts for delayed improvements along the evolutionary
lineage. A mutation can introduce a useful program structure whose benefit
becomes apparent only after subsequent edits. A separate regression models
additional lineage gain using improvements of admitted descendants within a
bounded horizon. Immediate gain is subtracted from the delayed credit, and
overlapping claims are resolved to avoid assigning the same improvement to
multiple competing decisions.

For a posterior draw under assignment $a$, let $d_a$ denote immediate gain,
$v_a$ the nonnegative additional lineage gain, and $p_a$ the probability of
invalidity. The utility of the assignment and the incremental effect of
delivering card $c$ are
\begin{equation}
    \begin{aligned}
        U_a&=(1-p_a)\operatorname{clip}(d_a+v_a,l,u)+p_a l,\\
        \Delta_c&=U_1-U_0,
    \end{aligned}
    \label{eq:method-memory-utility}
\end{equation}
where $[l,u]$ is the feasible interval of normalized fitness changes for the
current parent. For success rate, $l=-\operatorname{SR}_D(P_k)$ and
$u=1-\operatorname{SR}_D(P_k)$. Invalidity is therefore assigned the largest
feasible loss in this utility model.

\paragraph{Randomized delivery and memory updates.}
The recommendation policy uses posterior draws of $\Delta_c$ to propose a
card or abstain, subject to an invalidity-risk gate and an exploration
mechanism. In the reference profile, a proposed card is delivered with
probability $0.7$, and its text is withheld otherwise. The decision ledger
records the card revision, context, proposal and assignment probabilities
before exposure, and subsequently associates the decision with the observed
outcome, citation, and archive disposition. These records inform later model
updates. A memory-writing pass follows an ingestion sweep with at least one
admitted program and can create cards from eligible measured edits,
merge duplicates, or decline a write. Recommendation credit and archive
admission are separate decisions. The memory bank is local to a run by
default and can be explicitly shared across runs. Its recommendation policy
is distinct from retrieval over the persistent experience library.

Figure~\ref{fig:memory-decisions} traces seven detector-installation edits,
including a proposed card delivered to one editor and withheld from another.
The example demonstrates the assignment and logging mechanism. Because the
two edits use different parents, their outcomes do not establish the causal
effect of card delivery. The posterior models, sampling policy, eligibility
rules, and lineage credit mechanism are specified in
Appendix~\ref{app:robot-memory}.

\subsection{Cross-task experience accumulation and reuse}
\label{sec:method-experience}

Evolutionary search generates reusable information at multiple levels of
abstraction. A persistent experience library
$\mathcal L=(\mathcal L_{\mathrm{insight}},\mathcal L_{\mathrm{skill}},\mathcal L_{\mathrm{planner}})$
stores textual insights, versioned executable skills, and complete planner
packages. These artifacts differ in granularity, embodiment dependence, and
the adaptation required for reuse.

\paragraph{Experience representation.}
An \emph{insight} is a textual observation or repair hypothesis with a source
and applicability scope. For example, the detector run recorded the strategy
of changing the base stance to reach additional wrist orientations. A later
editor can implement and test the same principle using different code.
A \emph{skill} contains executable source, a callable interface, versioned
dependencies, supported targets, and evidence associated with its validation
status. The saved RoboCasa365~\citep{nasiriany2026robocasa365}
\emph{ServeSteak} package, for example, adapts version 1.1.0 of the pan-handle
grasp and uses version 1.2.0 of the carry-to-plate routine during transport.
These version pins establish code reuse rather than its isolated contribution
to task success.

A \emph{saved planner} preserves an entire executable package together with
its task, embodiment, dependencies, and development results. Unlike an
archive entry, which serves as a potential parent within a search, a saved
planner remains addressable in a persistent task dossier. A later search can
load it as a seed or adapt selected modules. The best-per-task catalogue ranks
packages by development-instance coverage, success count at equal coverage,
and Q-score where available. Consequently, archive admission does not
necessarily produce a new dossier revision.

\paragraph{Skill extraction from partial success.}
A controller can reliably execute an intermediate procedure even when it
fails the complete task. When live skill exchange is enabled, the framework
identifies subgoal exemplars from completed development evaluations. For
subgoal $j$, the support of candidate source package $P$ is
\begin{equation}
    n_j(P)=\sum_{i\in D}v_{ij}(P).
    \label{eq:method-skill-support}
\end{equation}
In the reference configuration, extraction can be attempted when
$n_j(P)\geq\max\{2,\lceil |D|/2\rceil\}$, subject to extraction budgets and
other eligibility checks. The extractor examines the source and its
provenance to identify an existing equivalent skill, propose a new callable
procedure, or decline extraction. Eligibility does not require full-task
success or archive retention. The evidence establishes that the source
controller performed the relevant behavior, rather than establishing that
the extracted module works independently.

\paragraph{Validation and executable reuse.}
Extracted procedures enter the registry as candidate revisions. Promotion to
\emph{tested} requires passing sandboxed unit tests for the exact source
digest. The \emph{validated} status additionally requires interface and dependency
checks, comparison with existing implementations, and passing target-specific
simulation evidence on at least five distinct seeds and five episodes in
the reference policy. The \emph{published} status requires a passing independent review.
Executable reuse depends on both compatibility and the target task's allowed
statuses. For example, the fax-machine switch-press exemplar produced a
candidate routine whose instructions were later read by a vacuuming-task
editor. The receiving task permitted executable imports only from published
skills, so this record establishes access to advisory material rather than
execution of the extracted routine (Appendix~\ref{app:robot-extraction}).

\paragraph{Experience retrieval and snapshot pinning.}
Both bootstrap and mutation retrieve experience from a permitted library
view. Planner retrieval ranks related tasks using embodiment, simulator,
capability, subgoal, object, and description descriptors. Insight retrieval
uses permitted failure evidence and previous repair hypotheses as queries,
falling back to the task description when necessary. The reference retriever
combines lexical and embedding similarity with scope and documentation
weights, followed by diversity-aware selection. Skills must additionally
satisfy compatibility, dependency, provenance, and status requirements before
executable import.

For mutation $k$, the library snapshot $\mathcal L^{(k)}$ is pinned before
constructing the mutation context. Abstracting over the retrieval and packing
procedure, the cross-task component in Eq.~\eqref{eq:robot-mutation} is
\begin{equation}
    K_k=\operatorname{Retrieve}\big(\mathcal L^{(k)},T,E_D(P_k),\mathcal H_k(P_k)\big),
    \label{eq:method-retrieval}
\end{equation}
where $\mathcal H_k(P_k)$ denotes the available mutation history. In frozen
library mode, searches retain their launch snapshot. In live mode, subsequent
mutations can use newly available snapshots. Version and status pins identify
the exact material available to the editor without requiring the coding
agent itself to be deterministic. Scratch trials may also leave drafts and
repair notes for a task dossier, while live skill extraction uses completed
development evaluations. Held-out outcomes do not supply new search material.

\subsection{Asynchronous search and finalization}
\label{sec:method-finalization}

Algorithm~\ref{alg:planner-search} summarizes the logical sequence of
operations for the reference single-parent search. In the asynchronous
implementation, multiple coding and evaluation jobs can be outstanding
simultaneously. Each mutation retains the identity of its selected parent,
its evaluation baseline, and its pinned context. Completed children compete
against the current archive contents as their results arrive, while their
paired comparisons use the stored outcomes of their original parents.
Separate limits govern outstanding mutations, coding slots, and evaluation
workers. The default configuration excludes a busy parent until its child
finishes, and an optional sibling mode permits concurrent edits of the same
parent (Appendix~\ref{app:robot-async}). A separate two-parent configuration
allows a read-only donor to supply compatible code while retaining the first
parent as the paired baseline. This configuration disables single-parent
Memory V2 (Appendix~\ref{app:robot-search}).

The search terminates when the configured target is reached, the child
budget is exhausted, or the consecutive no-child limit is reached. A
submitted child that fails every task episode still consumes a child-budget
unit. Infrastructure failures are distinguished from planner failures, and
incomplete evaluations do not silently reduce the episode denominator.
The stopping target is checked upon admission of a valid candidate.
When final evaluation is enabled and search completes successfully, valid
archive members are ranked using their development quality and recency.
The top $K$ form a validation shortlist. Complete and valid validation
records are required before the candidate with the highest validation success
rate is selected, using development rank to break ties. Its source tree and
dependencies are frozen before separate held-out evaluation. Held-out
outcomes never update the search archives or the experience library.

\section{Experiments}
\label{sec:results}

We first evaluate GigaEvo-Robotics on long-horizon mobile manipulation.
In the BEHAVIOR-1K Challenge~\citep{li2023behavior1k}, we examine how
evolutionary search and experience reuse shape controller performance
on household activities (Section~\ref{sec:behavior}).
RoboCasa365~\citep{nasiriany2026robocasa365} tests whether frozen
controllers generalize across initial states, kitchen layouts, and
visual styles (Section~\ref{sec:robocasa}). We then bring mobile
manipulation to a physical cafeteria, where the Cobot Magic transfers
juice cartons to a worktop and clears discarded drink packaging from
tables (Section~\ref{sec:mobile}). With RoboChemist, we extend physical
deployment to a laboratory task that requires fine control during
grasping and extraction: the arm must remove a 5\,ml tube from a rack
without disturbing a neighboring tube and release it into a tray
(Section~\ref{sec:robochemist}).

We next evaluate memory-intensive tabletop manipulation on
MIKASA-Robo-VLA~\citep{cherepanov2026mikasa} and RoboMME
Original~\citep{dai2026robomme}
(Sections~\ref{sec:results-mikasa} and~\ref{sec:results-robomme}).
RoboMME-Plus~\citep{dai2026robommeplus} tests performance when development
is limited to released demonstrations (Section~\ref{sec:results-robomme-plus}).
Finally, we evaluate physical transfer on a tabletop version of the
shell game from the MIKASA-Robo-VLA benchmark. The SO-101 robot arm
uses a visual tracking strategy evolved in simulation to follow the
cup concealing the target as a person shuffles identical cups, then
hovers over the selected cup (Section~\ref{sec:mikasa-shell-game}).

\paragraph{Evaluation scope.}
We distinguish development results, which can inform program
modification and selection, from evaluations of frozen controllers.
We report prior use of evaluation configurations for finalist selection
and distinguish direct program execution from physical deployment with
additional adaptation. Success is defined by the corresponding task
protocol. Intermediate progress metrics, including the BEHAVIOR-1K
Q-score, are reported separately from full-task success. Development
budgets, permitted information, and evaluation protocols vary across
benchmarks, so absolute success rates should be interpreted within
their respective experimental settings.

For physical evaluation, we test whether strategies developed in simulation can perform the corresponding tasks on real robots. We reconstruct each workspace from physical observations and recordings, evaluate candidate programs in the resulting digital twin, and deploy selected strategies through the robot’s sensing and control interfaces. We document any hardware-specific adaptations separately from the simulation search. For household mobile manipulation and laboratory tube handling, we report success across repeated physical trials. For the shell game, we report a single physical demonstration as qualitative evidence of transfer.

\subsection{BEHAVIOR-1K} 
\label{sec:behavior}
\subsubsection{Planner development on household tasks}

BEHAVIOR-1K evaluates long-horizon household activities that require
coordinating navigation, perception, and manipulation over multiple
interdependent stages. We use this benchmark to study controller
refinement under repeated development rollouts, including the acquisition
of intermediate capabilities, recovery from failures, and reuse of
previously developed programs. We report full-task success separately
from the benchmark Q-score, which measures the fraction of satisfied
goal conditions.

\paragraph{Development outcomes.}
Of the 20 attempted tasks, 13 yield at least one evaluated planner with
positive mean Q-score on a development panel. Four tasks yield an
archive-admitted planner completing all ten development layouts:
attaching a camera to a tripod, installing a modem, installing smoke
detectors, and storing honey. These outcomes correspond to different
initialization conditions. The modem campaign constructs a task-specific
planner through bootstrap, the honey and tripod campaigns initialize
search from supplied task programs, and smoke-detector development
includes both initialization routes.

Table~\ref{tab:behavior} reports the 13 tasks meeting the positive-Q
reporting criterion. The distinction between observed and admitted
scores captures the effect of archive admission and rechecks on the
reported development frontier. The four complete solutions constitute
four of the 20 attempted tasks, and their ten-layout results describe
performance on development configurations rather than an independent
held-out benchmark evaluation.

\begin{table}[H]
\centering\small
\caption{\textbf{BEHAVIOR-1K development results for planners with positive mean Q.}
Each task uses its largest qualifying panel of public layouts. \emph{Observed} counts full successes in the
best single evaluation. \emph{Admitted} requires a matching decision to retain
the planner in either search archive. A dash indicates that no admitted
planner met the Q criterion. The last column gives the observed
planner's mean fraction of goal conditions satisfied, breaking ties in success
count by higher mean Q. Bootstrap builds a first task-specific planner and
can draw on the library. Supplied planners already contain code for that task.
Appendix~\ref{app:behavior-frontiers} gives the results for both panel sizes.}
\label{tab:behavior}
\setlength{\tabcolsep}{3.5pt}
\begin{tabular*}{\linewidth}{@{\extracolsep{\fill}}llrrr@{}}
\toprule
\textbf{Task} & \textbf{Origin of task planner} & \textbf{Observed} & \textbf{Admitted} & \textbf{Mean Q}\\
\midrule
\csname @@input\endcsname tables/behavior-task-rows.tex
\bottomrule
\end{tabular*}
\end{table}

\begin{figure}[!t]
\centering
\includegraphics[width=\linewidth]{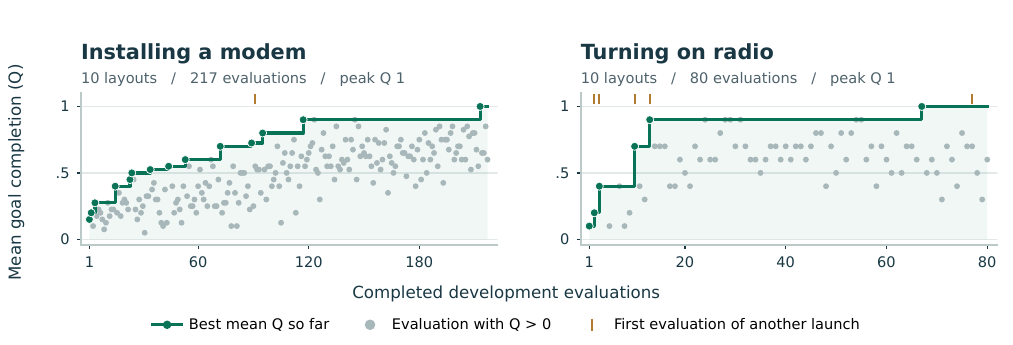}
\caption{\textbf{How many scored evaluations did it take to reach a given Q?}
Each dot is one evaluation with positive mean Q on ten development layouts. A step marks
the first evaluation budget at which a new best mean Q was attained. The
horizontal axis counts every evaluation across launches, including freshly scored seeds.
Short ticks above each plot mark the first score of another launch. The radio
curve includes the 10/10 score that triggered a recheck.}
\label{fig:behavior-q-frontiers}
\end{figure}

\paragraph{Evolutionary progress across restarts.}
Figure~\ref{fig:behavior-q-frontiers} follows two development campaigns
on layouts 301--310. The first ten-layout modem planner completes none
of the installations, while satisfying 0.15 of the goal conditions on
average. By the 89th scored evaluation, the best observed mean Q-score
reaches 0.725. A subsequent launch initializes search from previously
scored packages. The first planner to complete all ten installations
appears at evaluation 213 of 217 and is admitted to the main archive.
This trajectory illustrates how a zero-success controller can provide
a starting point for progressive acquisition of task capabilities.

The radio campaign illustrates the distinction between an observed
improvement and an archive-admitted result. A child reaches 10/10 at
evaluation 67 of 80, recovering layout 303 relative to its parent.
However, it fails on that layout during the required recheck. The
highest admitted score consequently remains 9/10. The two trajectories
illustrate controller improvement and the operation of regression-aware
admission. They use repeatedly evaluated development configurations
and include freshly scored seeds across launches. The evaluation counts
measure scored program evaluations rather than total simulator episodes,
wall-clock time, or token expenditure. Section~\ref{sec:harness}
compares radio controllers on public layouts.

\begin{figure}[!t]
\centering
\includegraphics[width=.97\linewidth]{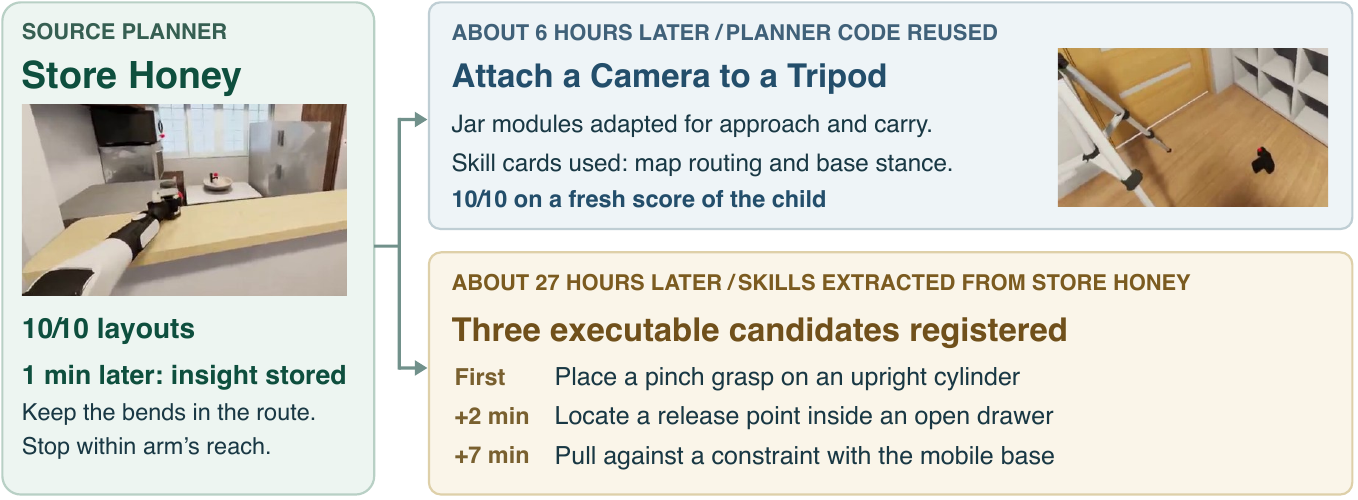}
\caption{\textbf{Two paths out of a successful Store Honey planner.}
The camera task reused planner code and existing skill cards (top) before
the harness extracted three versioned skills from the jar task (bottom).
Images are development rollout frames. Times are relative to the honey result. The tripod repeat
used the same ten layouts.}
\label{fig:behavior-experience}
\end{figure}

\paragraph{Cross-task experience reuse: from honey storage to tripod assembly.}
Figure~\ref{fig:behavior-experience} illustrates two routes by which
experience from the Store Honey task becomes available for reuse.
Following admission of a 10/10 honey planner, the harness records an
insight about transporting the jar: follow the map service's route and
choose a terminal base stance that permits the manipulation. On the
following day, the skill extractor produces three candidate procedures
from the same planner. One procedure compensates for grasp-placement
bias by estimating the cylinder axis from the visible surface of the
jar in depth observations and centering the pinch on that axis.

Before these three candidate skills were extracted, the tripod planner
had already adapted honey-planner code for approach, grasp, and
transport. The tripod strategy record also identifies existing skill
cards for routing and base placement and an insight about verifying the
finger gap after grasping. The adapted camera strategy uses a top-down
grasp that leaves the underside available for mounting. Two supplied
tripod planners achieve 7/10 and 9/10, while an evolved child achieves
9/10 and subsequently 10/10 when reloaded in a later launch on the same
ten layouts.

The chronology distinguishes reuse of existing planner code and cards
from subsequent extraction of versioned skill candidates. The records
establish that earlier experience was accessed and adapted during
controller development. They do not isolate the causal contribution of
particular artifacts or the reduction in search cost attributable to
reuse. Appendix~\ref{app:behavior-experience} identifies the source
modules, cards, and associated evidence.

\subsubsection{Turning on the radio with GigaEvo-Robotics, ASPIRE and AMP1}
\label{sec:harness}

The radio task provides a common household manipulation problem for
comparing three agentic robot programming systems. The
GigaEvo-Robotics planner turns on the radio on 9/10 public layouts,
while ASPIRE~\citep{lu2026aspire} and AMP1~\citep{chen2026amp} each
achieve 10/10 on those layouts.

The controllers differ in both their available information and the
organization of decision-making. GigaEvo-Robotics uses an executable
controller with a declared room map and radio CAD model, estimating the
radio pose from camera observations and adapting the manipulation to the
observed configuration. ASPIRE estimates floor clearance and the button
position from RGB-D observations. AMP1 uses a practice notebook and
revises its motions online during execution.

These results compare complete systems with different priors, reasoning
schedules, and development procedures. The common layout panel makes
the reported task outcomes directly interpretable, but the comparison
does not control for differences in scene information, development
budget, or execution-time model use. Appendix~\ref{app:radio-controllers}
traces each controller from perception to the final button press.

\Needspace{160pt}
\subsection{RoboCasa365: Do frozen planners generalize across kitchens?} 
\label{sec:robocasa}

\begin{wraptable}{r}{0.49\textwidth}
\vspace{-1em}
\centering\small
\caption{\textbf{Frozen RoboCasa365 planners.} Counts are full-task successes
over scored episodes. Familiar kitchens retain the development layouts and
styles with fresh resets. New kitchens use layouts and styles absent from
task development. Eight of the nine atomic new-kitchen batches had already
served in finalist selection. Appendix~\ref{app:robocasa-records} gives
per-task results and the two replacement resets.}
\label{tab:robocasa-summary}
\setlength{\tabcolsep}{2pt}
\begin{tabular*}{\linewidth}{@{}l@{\extracolsep{\fill}}rrr@{}}
\toprule \textbf{Task family} & \textbf{Dev.} & \textbf{Familiar} & \textbf{New}\\
\midrule
Atomic (9 tasks) & 86/90 & 51/90 & 43/90\\
Composite (6 tasks) & 21/60 & 4/60 & 9/60\\
\bottomrule
\end{tabular*}
\end{wraptable}
\paragraph{Generalization protocol.}
RoboCasa365~\citep{nasiriany2026robocasa365} enables evaluation of fixed
robot controllers under changes in initial state, kitchen layout, and
visual style. We consider nine atomic manipulation tasks and six
composite tasks. Each task has ten scored development episodes and
is evaluated in two additional conditions: fresh resets in familiar
kitchens, retaining the development layouts and styles, and new
kitchens with layouts and styles absent from task development. The
controller package remains fixed across these conditions. Eight of the
nine atomic new-kitchen batches had previously been used for finalist
selection, so the aggregate new-kitchen score is not a fully independent
held-out estimate.

\paragraph{Atomic and composite task performance.}
Table~\ref{tab:robocasa-summary} shows a substantial decrease in
success outside the development episodes. Atomic controllers achieve
86/90 (95.6\%) on development, 51/90 (56.7\%) under familiar-kitchen
resets, and 43/90 (47.8\%) in new kitchens. Composite controllers
achieve 21/60 (35.0\%), 4/60 (6.7\%), and 9/60 (15.0\%), respectively.
Atomic tasks have higher pooled success rates in all three conditions.
However, the small composite evaluation panels do not establish that
changing the kitchen improves performance, despite the larger observed
success count in new kitchens than in familiar kitchens.

\paragraph{Analysis of intermediate failures.}
Full-task success conceals differences in the physical operations that
remain functional after configuration changes. For example, the
\emph{SetUpCuttingStation} controller grasps the knife in 7/10 familiar
kitchen episodes, matching its development count, but places it on the
cutting board in 0/10 compared with 3/10 during development. In new
kitchens, the same controller completes three knife placements and two
full tasks. Atomic controllers with identical development success rates
can also differ substantially in generalization: the sink-to-counter
controller succeeds in 8/10 new kitchens, whereas the drawer-to-counter
controller succeeds in 1/10.

These results identify a limitation of optimizing task-specific programs
on small development panels. High development success does not ensure
reliable execution under fresh resets or novel layouts, particularly
when a composite task depends on several successful intermediate
operations. The results characterize the complete closed-loop systems,
including any frozen pretrained components, and do not isolate the
contribution of individual perception or control modules.
Appendix~\ref{app:robocasa-records} provides task-level scores, package
identifiers, intermediate-event records, and details of the two
replacement resets.

\subsection{Household mobile manipulation on the Cobot Magic robot}
\label{sec:mobile}
\begin{figure}[!t]
\centering
\includegraphics[width=.89\linewidth]{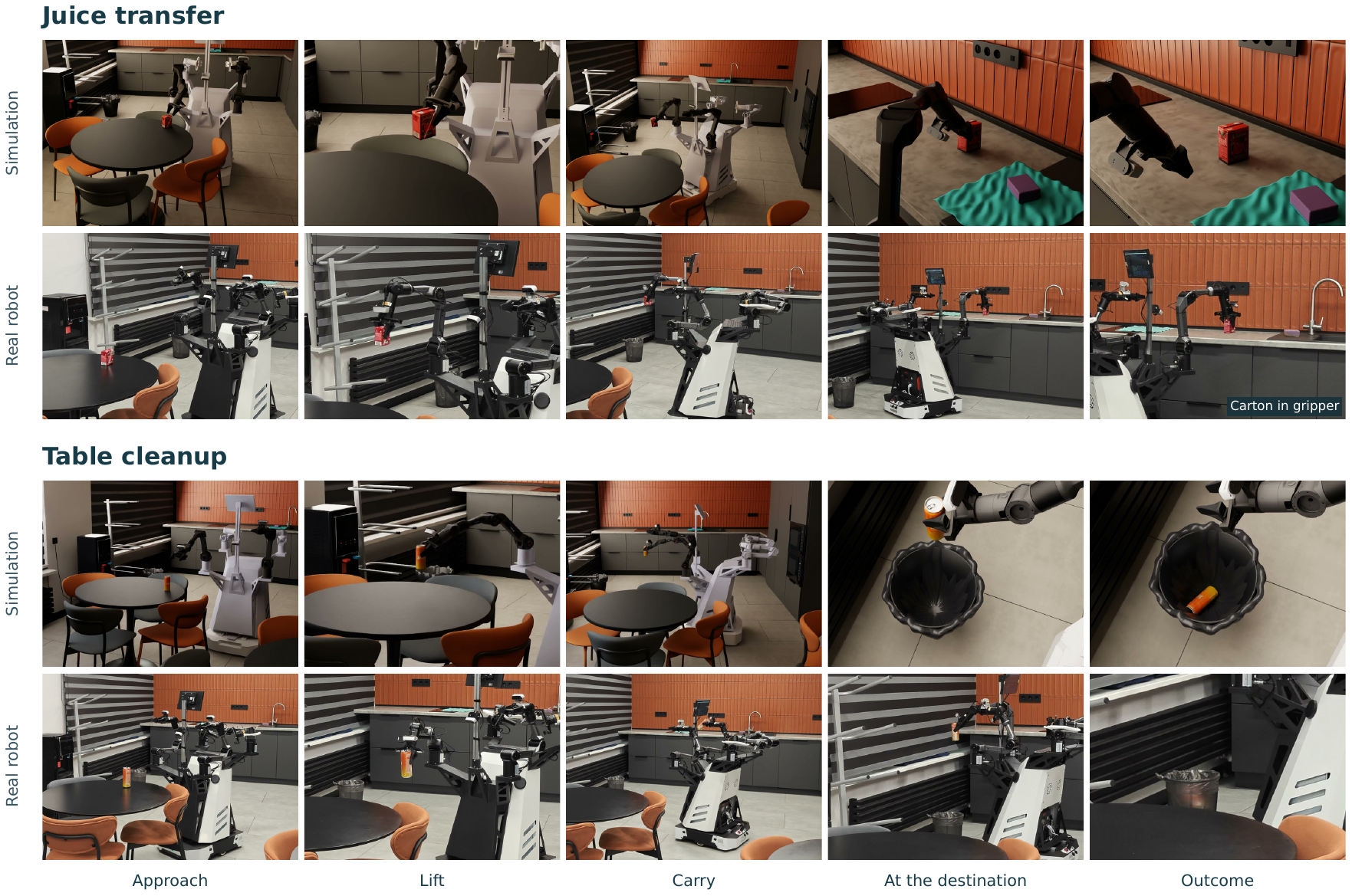}
\caption{\textbf{Juice transfer and table cleanup in simulation and on hardware.} Each row follows a separate trajectory from left to right. The physical juice sequence shows the carton carried to the worktop. The physical cleanup sequence shows a can entering the basket.}
\label{fig:cobot-rollouts}

\par\medskip
\centering
\begin{minipage}{.92\linewidth}
\begingroup
\definecolor{CobotInk}{HTML}{173846}
\definecolor{CobotText}{HTML}{405B65}
\definecolor{CobotSensor}{HTML}{577780}
\definecolor{CobotCommand}{HTML}{00775C}
\definecolor{CobotRule}{HTML}{C2D1D2}
\definecolor{CobotSensorFill}{HTML}{F5F7F7}
\definecolor{CobotCommandFill}{HTML}{F0F6F5}
\definecolor{CobotEval}{HTML}{9A641E}
\setlength{\unitlength}{1bp}
\newcommand{\CobotTextAt}[5]{\put(#1,-#2){\makebox(0,0)[lb]{\color{#3}\sffamily\fontsize{#4}{#4}\selectfont #5}}}
\newcommand{\CobotBox}[6]{%
  \put(#1,-#2){\begin{picture}(0,0)%
    \put(0,-45){\color{#3}\rule{144bp}{45bp}}%
    \put(0,-45){\color{CobotRule}\linethickness{0.55bp}\framebox(144,45){}}%
    \CobotTextAt{7}{14}{CobotInk}{9}{\bfseries #4}%
    \CobotTextAt{7}{27}{CobotText}{8}{#5}%
    \CobotTextAt{7}{38}{CobotText}{8}{#6}%
  \end{picture}}}
\newcommand{\CobotHeading}[2]{\CobotTextAt{#1}{13}{CobotInk}{10}{\bfseries #2}%
  \put(#1,-18){\color{CobotRule}\linethickness{0.6bp}\line(1,0){144}}}
\resizebox{\linewidth}{!}{%
\begin{picture}(496,215)(0,-215)
  \CobotHeading{8}{Devices}
  \CobotHeading{176}{ROS 2 interface}
  \CobotHeading{344}{Task controller}
  \CobotBox{8}{26}{CobotSensorFill}{Virtual or physical sensors}{Head and wrist RGB-D cameras}{Wheel and arm encoders, IMU}
  \CobotBox{176}{26}{CobotSensorFill}{Synchronize observations}{CameraInfo, odometry, joint states}{TF at image exposure}
  \CobotBox{344}{26}{CobotSensorFill}{Localize and plan}{Register the scene and object}{Choose a base pose and arm path}
  \CobotBox{344}{89}{CobotCommandFill}{Execute a task phase}{Grasp, lift, carry, place, withdraw}{Check progress from feedback}
  \CobotBox{176}{89}{CobotCommandFill}{Command safety gate}{Check freshness and drive status}{Watchdog 150 ms $\cdot$ FCL 20 mm}
  \CobotBox{8}{89}{CobotCommandFill}{Base, arm and gripper}{Vendor drivers send wheel, joint}{and gripper targets to the drives}
  {\color{CobotSensor}\linethickness{0.9bp}
   \put(153,-48){\vector(1,0){21}}\put(321,-48){\vector(1,0){21}}
   \put(2,-111){\line(1,0){6}}\put(2,-111){\line(0,1){63}}\put(2,-48){\vector(1,0){5}}}
  \CobotTextAt{12}{82}{CobotSensor}{7}{Motion feedback}
  {\color{CobotCommand}\linethickness{0.9bp}
   \put(416,-72){\vector(0,-1){15}}\put(343,-111){\vector(-1,0){21}}\put(175,-111){\vector(-1,0){21}}}
  {\color{CobotRule}\linethickness{0.6bp}\put(8,-148){\line(1,0){480}}\put(252,-208){\line(0,1){52}}}
  \CobotTextAt{8}{163}{CobotInk}{10}{\bfseries Simulation}
  \CobotTextAt{263}{163}{CobotInk}{10}{\bfseries Hardware}
  \CobotTextAt{8}{177}{CobotInk}{8}{\bfseries Device emulation}
  \CobotTextAt{85}{177}{CobotText}{8}{Arm/base CAN and serial IMU}
  \CobotTextAt{8}{191}{CobotText}{8}{Physics state}
  {\color{CobotEval}\linethickness{0.85bp}\put(60,-188){\line(1,0){3}}\put(65,-188){\line(1,0){3}}\put(70,-188){\vector(1,0){7}}}
  \CobotTextAt{80}{191}{CobotText}{8}{Task evaluator}
  {\color{CobotEval}\linethickness{0.85bp}\put(138,-188){\line(1,0){3}}\put(143,-188){\line(1,0){3}}\put(148,-188){\vector(1,0){7}}}
  \CobotTextAt{158}{191}{CobotText}{8}{Terminal $Q$}
  \CobotTextAt{8}{205}{CobotText}{8}{Episode records include traces and video.}
  \CobotTextAt{263}{177}{CobotText}{8}{Physical devices publish the same observations.}
  \CobotTextAt{263}{191}{CobotInk}{8}{\bfseries Shadow mode}
  \CobotTextAt{327}{191}{CobotText}{8}{Compute and log targets.}
  \CobotTextAt{263}{205}{CobotInk}{8}{\bfseries Execute mode}
  \CobotTextAt{327}{205}{CobotText}{8}{Send commands through the guard.}
\end{picture}%
}
\endgroup
\end{minipage}
\caption{\textbf{The shared ROS~2 control loop in simulation and on hardware.} Blue-gray arrows carry observations and green arrows carry commands. The safety gate stops motion on stale feedback or insufficient clearance. In simulation, a separate evaluator reads object poses and contacts to score the episode (dashed arrows). The controller receives only robot observations.}
\label{fig:cobot-shared-interface}
\end{figure}

We reconstruct physical scenes and estimate camera poses from video using Tapeline~\citep{gabdullin2026tapeline}. We evaluated two household tasks on the AgileX Cobot Magic~\citep{agilex2024cobotmagic} in a reconstructed cafeteria and on the physical robot. In \emph{Juice Transfer}, the robot picks up a carton from a dining table, carries it to the kitchen worktop, and leaves it standing upright with the gripper clear. In \emph{Table Cleanup}, it picks up discarded drink packaging and releases it into the basket beside the water cooler. The simulated cleanup task samples one package on one of three tables. The hardware task requires two pickups from different tables and two deliveries to the same basket. Figure~\ref{fig:cobot-rollouts} shows the corresponding manipulation stages in the twin and on hardware.

\paragraph{Room scan and digital twin.}
We built the twin with an agentic reconstruction pipeline that turns phone
recordings of the room into a Gym-style simulation environment.
The environment consists of separate scene objects.
Each object has a visual model, given as a mesh or a Gaussian splat, and
a collider, given as a set of primitives or a mesh.
A coding agent performs the reconstruction by calling a set of tools,
each of which wraps a neural model or an optimization method, such as
camera pose estimation, open-vocabulary segmentation, Gaussian splatting,
and mesh fitting.
The agent chooses each call from the outputs of the previous ones until
the scene is complete.
We applied the pipeline to a scan of a cafeteria and placed the resulting
objects in the Isaac Sim scene documented in Appendix~\ref{app:mobile}.

\paragraph{Modeling the robot interface in simulation.}
The twin emulates the arm and base CAN interfaces and the IMU serial protocol, so both platforms run the same ROS~2 drivers. Controllers use timestamped RGB-D, camera calibration, transforms, odometry and joint feedback. Odometry gives the actual base pose for the final approach. Figure~\ref{fig:cobot-shared-interface} shows the freshness and collision checks between the controller and the drives.

\begin{figure}[H]
\centering
\includegraphics[width=\linewidth]{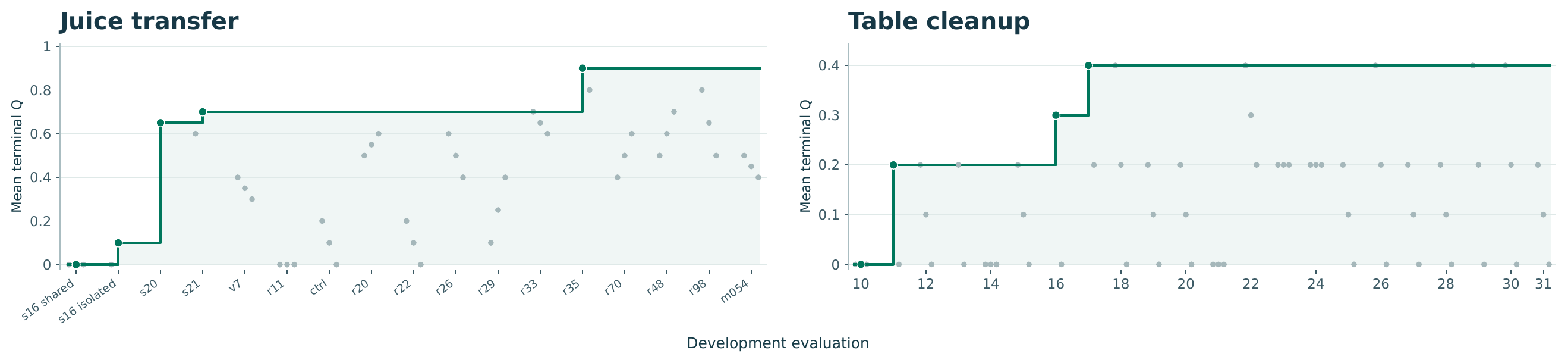}
\caption{\textbf{Controller development in the cafeteria twin.} Green shows the best ten-start mean to date. Gray points show controller and five-start subgroup means at or below it. Juice uses the ten highest-scoring starts across versions, selected retrospectively from 20. Cleanup uses its original ten development starts. The sequence begins at mutation~10, and the search parent scored 0.30.}
\label{fig:cobot-development}
\end{figure}

\paragraph{Controller development in simulation.}
Figure~\ref{fig:cobot-development} tracks mean terminal $Q$ during development. For juice transfer, a successful pickup still required a reachable transport posture and a clean withdrawal after release. On the full 20-start panels, the reference controllers completed 11 juice transfers (mean $Q=0.55$) and five cleanups (mean $Q=0.25$), although the cleanup controller lifted the package on all 20 starts. Juice awards half credit for a controlled release on the worktop and the remainder once the carton stands upright and stable with the fingers clear. Cleanup earns credit when the released package rests entirely inside the basket at episode end.

\paragraph{Physical deployment.}
Deployment exposes two differences between simulation and physical
execution. First, the physical base can terminate navigation away from
the stored target pose, leaving the manipulation target outside the
expected workspace. Second, the physical gripper provides effort
feedback that is unavailable in the simulated room. The adapted
controllers therefore use observed odometry to refine the final approach
and measured gripper effort to verify object pickup. These modifications
illustrate how executable controllers can incorporate platform-specific
feedback into navigation and grasp-verification routines.

\noindent\begin{minipage}[t]{.48\linewidth}\vspace{0pt}
Across ten trials per task (Table~\ref{tab:mobile}), the robot completed nine juice transfers. In the remaining trial the carton reached the worktop but the arm failed to withdraw. The robot delivered 13 of 20 packages during cleanup. Missed drops and difficulty reaching the second table accounted for several incomplete runs.
\end{minipage}\hfill\begin{minipage}[t]{.48\linewidth}\vspace{0pt}
\captionsetup{type=table}
\caption{\textbf{Cobot Magic physical trials.} Object configurations varied across trials.}
\label{tab:mobile}
\centering\small
\begin{tabular}{@{}lcc@{}}
\toprule
\textbf{Task} & \textbf{Full success} & \textbf{Mean $Q$} \\
\midrule
Juice transfer & 9/10 (90\%) & 0.95 \\
Table cleanup  & 4/10 (40\%) & 0.65 \\
\bottomrule
\end{tabular}
\par\smallskip\raggedright\footnotesize
\end{minipage}\par

\subsection{Laboratory tube-to-tray transfer with the RoboChemist platform}
\label{sec:robochemist}

\paragraph{Task and simulation environment.}
We consider a laboratory manipulation task in which a six-joint Rozum RC5
arm must extract a 5\,ml tube from a rack and release it inside a tray
without disturbing a neighboring tube. The reconstructed Isaac Sim cell
provides two RGB-D views, proprioception, camera calibration, and declared
static geometry. A grasp-assistance rule approximates tube retention in
the tendon-driven hand. This approximation facilitates program development
but does not fully reproduce the physical contact dynamics.

\paragraph{Search configurations.}
We compare three controller development configurations. \emph{Bootstrap}
constructs an initial planner from the task specification and execution
interface without the task-specific reference controller. \emph{Ported}
initializes search from an existing demonstration-informed controller.
\emph{Services} starts without that reference controller and additionally
provides external perception, planning, tracking, and placement services.
The evolved programs in the Services run use SAM 3 perception, while
the available cuRobo, CoTracker3, and M2T2 services are not invoked.
On the 30-episode development protocol, the selected Services, Ported,
and Bootstrap planners achieve 30/30 (100\%), 28/30 (93.3\%), and
19/30 (63.3\%) successes, respectively.

\paragraph{Physical transfer and adaptation.}
The physical control interface differs from the simulator's Cartesian
pose interface. We translate the selected strategies into a shared
robot execution layer (the pilot), which provides live perception,
low-level finger closing, and motion checks. Physical recordings guide
adaptation of approach geometry, recovery behavior, wrist orientation,
and placement motions. The resulting variants retain distinct
strategy-level decisions originating from simulation search while using
a common physical execution layer.

\begin{figure}[!t]
\centering
\includegraphics[width=\linewidth]{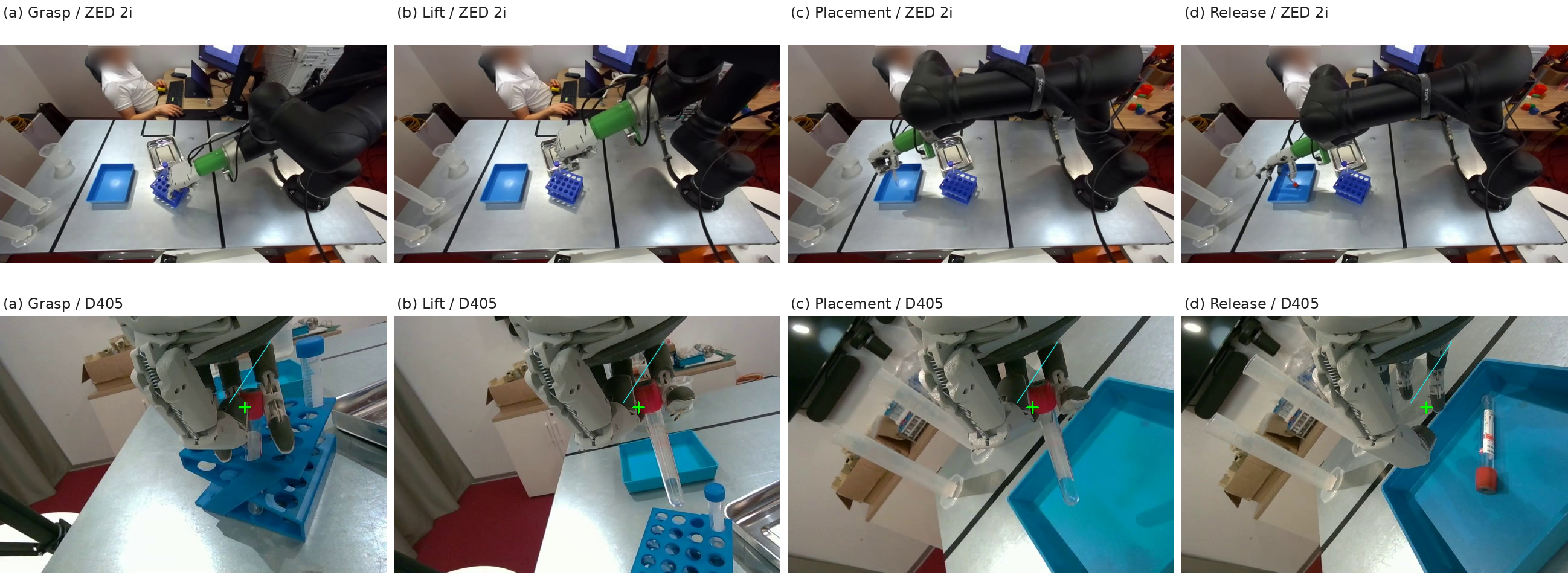}
\caption{\textbf{Physical tube-to-tray execution.} A successful
attempt of the services-derived strategy executed through the common pilot.
Columns show (a) grasping, (b) lifting, (c) placement, and (d) release.
Rows show the fixed ZED 2i view (top) and wrist-mounted D405 view (bottom);
all panels come from the same attempt.}
\label{fig:robochemist-execution}
\end{figure}

On the first ten counted, operator-supervised attempts per adapted
strategy, Services, Ported, and Bootstrap succeed in \textbf{7/10},
\textbf{6/10}, and \textbf{3/10} attempts, respectively. The operator
varies the rack position, target socket, and tray placement. The
strategies undergo no additional on-robot training or evolutionary
optimization, but physical logs and recordings inform their adaptation.
Figure~\ref{fig:robochemist-execution} follows one successful
Services-derived attempt.

The ordering of the observed physical success rates agrees with the
simulation development scores for these three variants, while all
three exhibit reduced performance on hardware. The comparison offers
an indicative assessment of the transferability of the evolved
strategies. It does not isolate the effect of external services or
initialization under a matched development budget, and the ten-attempt
panels do not establish statistically reliable differences between
configurations. Appendix~\ref{app:chem-transfer} documents the camera
views, transfer adaptations, simulation and hardware protocols, and
token accounting, including estimated development costs for the ported
controller.

\subsection{Memory-intensive tabletop manipulation}
\label{sec:memory-experiments}

Memory-dependent manipulation requires controllers to retain information
that may no longer be present in the current observation. Under partial
observability, visually indistinguishable states can require different
actions depending on earlier events. A successful controller must
identify task-relevant information, maintain it across intervening
interactions, and retrieve it when it becomes relevant to action
selection.

The executable controller representation in GigaEvo-Robotics supports
explicit temporal state through $h_t$ (Section~\ref{sec:method-interface}).
The source code specifies both the action-selection procedure
(\emph{code as policy}) and the mechanisms for storing and updating
information from earlier observations (\emph{code as memory}). Evolution
can modify these mechanisms jointly, including the conditions under
which a cue is recorded, the representation in which it is retained,
and the decisions conditioned on it. We evaluate task-specific frozen
controllers rather than a single jointly trained multitask policy.

\subsubsection{MIKASA-Robo-VLA}
\label{sec:results-mikasa}

\paragraph{Benchmark and protocol.}
MIKASA-Robo-VLA~\citep{cherepanov2026mikasa} comprises 80 memory-dependent
manipulation tasks and ten reactive controls. The controllers receive
two RGB camera views, proprioception, the task instruction, and camera
calibration. Each task contributes 50 official evaluation seeds, and
an episode is successful if the benchmark registers the goal at least
once during execution. We report the first frozen evaluation as the
primary result and distinguish subsequent development and reevaluation
in Appendix~\ref{app:mikasa-results}.

\Needspace{185pt}
\begin{wrapfigure}{r}{0.49\textwidth}
\vspace{-1em}
\centering
\includegraphics[width=\linewidth]{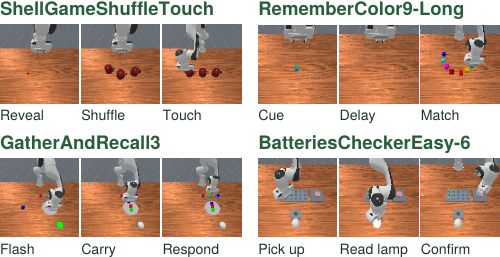}
\caption{\textbf{Four memory demands in MIKASA-Robo-VLA.}
Each strip follows one successful first-evaluation episode from left to right
in the fixed camera. Appendix~\ref{app:mikasa-gallery} shows 16 further episodes.}
\label{fig:results-mikasa-examples}
\end{wrapfigure}
\paragraph{Aggregate performance.}
The first evaluation yields \textbf{4,426/4,500 successes (98.36\%)}
across all 90 tasks. On the 80 memory-dependent tasks alone, the
controllers achieve \textbf{3,940/4,000 successes (98.50\%)}. The ten
reactive controls contribute 486/500 successes (97.20\%). These results
establish that task-specific executable controllers can implement a
range of memory mechanisms while coordinating perception and control.
They do not measure zero-shot acquisition of unseen tasks, since each
controller was developed for its target task. The first evaluation also
informed the selection of tasks for additional development. We therefore
report the subsequent evaluations separately rather than treating the
best observed result as an independent estimate of generalization.

\paragraph{Memory mechanisms.}
Figure~\ref{fig:results-mikasa-examples} shows four uses of memory. The
shell-game controller tracks the cup that first covered the ball through
two swaps. The delayed color matcher retains a cue until the cubes
reappear. In \emph{GatherAndRecall3}, the controller counts votes for three
lamp colors while moving cubes, then uses the stored vote to select a
button. The battery checker records which cells it has tested and their
outcomes.

\par\WFclear

\Needspace{205pt}
\subsubsection{RoboMME Original}
\label{sec:results-robomme}

\begin{wrapfigure}{r}{0.49\textwidth}
\vspace{-2em}
\centering
\includegraphics[width=\linewidth]{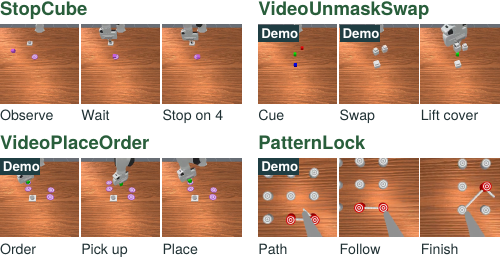}
\caption{\textbf{Four RoboMME Original test episodes.}
Each strip follows a successful episode. Frames labeled \emph{Demo} precede
the robot's actions. \emph{PatternLock} uses the wrist camera.
Appendix~\ref{app:robomme-gallery} shows all 16 tasks.}
\label{fig:results-memory-rollouts}
\end{wrapfigure}
\paragraph{Benchmark and protocol.}
RoboMME Original~\citep{dai2026robomme} evaluates counting, object
permanence, reference to past observations, and imitation across 16
tasks (Figure~\ref{fig:results-memory-rollouts}). In \emph{StopCube},
the controller maintains an arrival count to determine when to press
a button. In \emph{PatternLock}, the benchmark supplies a conditioning
demonstration with images and joint states, and the controller uses the
recorded joint sequence to reproduce the demonstrator's path.
During development, the coding agent could inspect released training
demonstrations and benchmark task code and execute closed-loop training
episodes. Validation selected the packages before testing. The frozen
controllers executed without model API calls.

\paragraph{Test performance.}
GigaEvo-Robotics solves \textbf{797/800 test layouts} at each
of three policy seeds (7, 42, and 0).

\Needspace{17\baselineskip}
\begin{wraptable}{r}{0.53\textwidth}
\vspace{-1em}
\centering\footnotesize
\caption{\textbf{Comparison on RoboMME Original.} Test success (\%) by suite
(four tasks each) and overall (16 tasks). Bold marks the best score in each
column and underlining marks the second-best distinct score.
The human reference uses human-selected high-level actions executed by an oracle
controller. Baseline scores come from the official leaderboard~\citep{robomme2026leaderboard}.}
\label{tab:robomme-original-comparison}
\setlength{\tabcolsep}{1.35pt}
\begin{tabularx}{\linewidth}{lXrrrrr}
\toprule
\textbf{Track} & \textbf{Method} & \textbf{Count.} & \textbf{Perm.} & \textbf{Ref.} & \textbf{Imit.} & \textbf{Overall} \\
\midrule
Human & Human reference & 88.50 & 91.00 & 93.00 & 89.50 & 90.50 \\
\midrule
Non-agentic & GR-SAC~\citep{zhu2026grsac} & 91.50 & 96.00 & 82.00 & 86.00 & 88.88 \\
 & SimpleMemVLA~\citep{yin2026simplememvla} & 91.50 & 96.00 & 82.50 & 83.00 & 88.25 \\
 & PonderPounce~\citep{choi2026ponderpounce} & 74.67 & 62.83 & 72.17 & 33.67 & 60.83 \\
\midrule
Agentic & Code-as-Memory~\citep{dai2026cam}
 & \underline{98.50} & \textbf{100.00} & \underline{99.00} & \textbf{100.00} & \underline{99.38} \\
 & Astra-Guide~\citep{chen2026astraguide} & 97.00 & \underline{97.50} & 97.00 & 97.00 & 97.13 \\
 & MEMI-Astra-Act~\citep{ryu2026memi} & \underline{98.50} & 97.00 & 98.00 & 94.50 & 97.00 \\
\midrule
\rowcolor{titlegreen!10}
This work & \textbf{GigaEvo-Robotics}
 & \textbf{99.50} & \textbf{100.00} & \textbf{99.50} & \underline{99.50} & \textbf{99.63} \\
\bottomrule
\end{tabularx}
\end{wraptable}

All three evaluations miss the same three layouts, one each in
\emph{SwingXtimes}, \emph{VideoPlaceButton}, and \emph{InsertPeg}, yielding
2,391/2,400 successful rollouts in total. Each seed uses the same layout panel,
so the three runs measure repeatability across policy seeds.

Table~\ref{tab:robomme-original-comparison} places GigaEvo-Robotics first
overall among the human, non-agentic, and agentic references shown. Its
99.63\% success rate is 0.25 percentage points above Code-as-Memory. The
frozen controllers lead in Counting and Reference, tie Code-as-Memory at
100.00\% in Object Permanence, and rank second in Imitation (99.50\%).
Development budgets differ across entries. Appendix~\ref{app:robomme-results}
gives per-task outcomes and evaluation conditions, and
Table~\ref{tab:robomme-leaderboards} gives the full comparison.
\par\WFclear

\subsubsection{RoboMME-Plus under demonstration-only development}
\label{sec:results-robomme-plus}

\paragraph{Restricted development protocol.}
RoboMME-Plus~\citep{dai2026robommeplus} evaluates memory generalization
under changes to scene appearance, object motion, and the conditions
under which objects are revealed. In the \emph{Demo-only} track, the
coding agent had access to 50 released training demonstrations across
the suite and could execute no Plus simulator episodes before the
controllers were frozen. Without target-environment rollouts, the agent could
not test and refine a program edit against its parent's behavior before freezing.

\paragraph{Results and failure modes.}
The frozen controllers succeed in \textbf{112/800 test slots (14.00\%)}.
The counting, object-permanence, reference, and imitation suites yield
38/200 (19.00\%), 36/200 (18.00\%), 18/200 (9.00\%), and 20/200 (10.00\%) successes,
respectively.

\Needspace{20\baselineskip}
\begin{wrapfigure}{r}{0.51\textwidth}
\vspace{-1em}
\centering
\includegraphics[width=\linewidth]{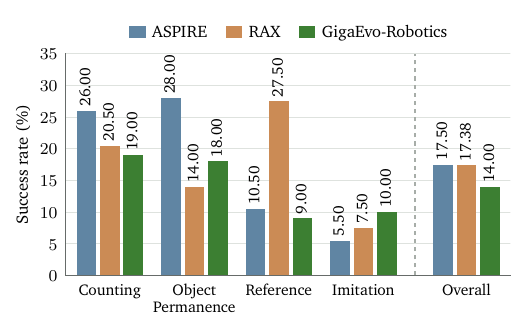}
\caption{\textbf{Performance on RoboMME-Plus in the Demo-only track.}
Success rates for three selected agentic methods (ASPIRE, RAX, and
GigaEvo-Robotics) by suite and across all 16 tasks. Baselines follow the
official Demo-only leaderboard~\citep{robommeplus2026leaderboard}. Appendix~\ref{app:robomme-results} gives per-task outcomes.}
\label{fig:robomme-plus-comparison}
\end{wrapfigure}

Figure~\ref{fig:robomme-plus-comparison} compares our frozen controllers with
ASPIRE~\citep{lu2026aspire} and RAX~\citep{huang2026rax}, which reach 17.50\%
and 17.38\% overall, respectively. Among these three methods, GigaEvo-Robotics
has the highest imitation success rate. In Object Permanence, 29 of our 36
successes come from \emph{VideoUnmask} (29/50), where the controller observes
which objects are concealed and later lifts the corresponding covers. It solved
neither of the two unmask-and-swap variants.

One-shot Embodied-Astra~\citep{jedlicki2026embodied} had the highest overall
score in the recorded Demo-only leaderboard (35.13\%)~\citep{robommeplus2026leaderboard}.
The GigaEvo-Robotics release includes
a team audit. Its denominator includes all five \emph{MoveCube} reset failures.
Organizer verification had not been requested at release.
Both task variations and access to development feedback change between
Original and Plus, so the observed gap cannot isolate either factor.
\par\WFclear

\subsubsection{Shell Game Shuffle on the SO-101}
\label{sec:mikasa-shell-game}

\paragraph{Task and scene reconstruction.}
We investigate visual memory and tracking in a physical tabletop version
of \emph{ShellGameShuffleTouch} (Section~\ref{sec:results-mikasa}). A
person covers a red cube with one of three identical opaque cups and
shuffles them while the SO-101 remains parked. Once the person withdraws
their hands, the robot must hover over the cup containing the cube.
Scene reconstruction and cup selection use RGB streams from a fixed table
camera and a wrist camera, without depth measurements.

We fit a MuJoCo digital twin to three teleoperated demonstrations with
3, 4, and 11 exchanges. The reconstruction uses the recorded camera
views, cup trajectories, timing, and arm motion. During development,
we vary shuffle speed, cup trajectories, occlusion, and other visual
and geometric properties of the scene to expose the candidate programs
to a range of tracking conditions (Appendix~\ref{app:shell-transfer}).

\Needspace{300pt}
\begin{wrapfigure}{r}{0.49\textwidth}
\centering
\includegraphics[width=\linewidth]{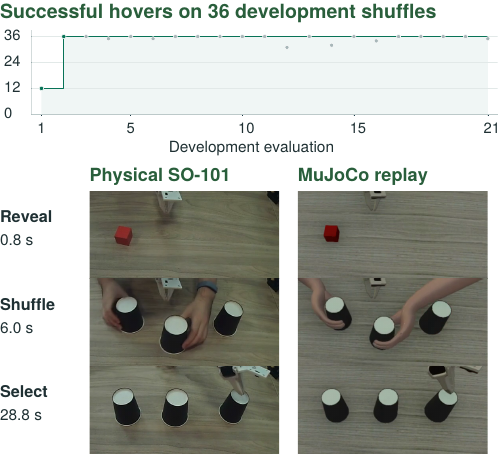}
\caption{\textbf{Shell Game Shuffle on the SO-101.} Each dot scores one
planner on the same 36 development shuffles. The line tracks the best
score. Below, a physical trial and its synchronized MuJoCo replay show the
robot choosing the rightmost cup. The replay uses recorded arm motion.}
\label{fig:mikasa-shell-game}
\vspace{-3em}
\end{wrapfigure}
\paragraph{Program evolution and held-out simulation evaluation.}
Each candidate receives the paired RGB history up to the moment the
hands clear the workspace. It may abstain or select a pixel on a cup
top in the final table-camera image, after which the simulated arm
approaches the selected target. Success requires a stationary,
contact-free hover above the cup containing the cube. This protocol
optimizes visual association and target selection coupled with a shared
approach procedure, rather than evolving every component of the robot's
motion controller.

The seed planner succeeds in 12/36 development episodes (33.3\%). The
first mutation associates the initial cube cue with the cup that covers
it and maintains competing cup-identity assignments through successive
exchanges. The resulting planner solves all 36 development episodes.
Four selected revisions subsequently each solve all 96 held-out
simulation episodes, comprising 72 shuffles with 2--4 exchanges and 24
with 5--15 exchanges. These outcomes establish performance on the
reported held-out simulation panel, including the longer shuffle
sequences.

\paragraph{Physical deployment.}
Figure~\ref{fig:mikasa-shell-game} includes a successful hardware trial
from the first physical campaign, together with the corresponding
MuJoCo replay. The physical result provides qualitative evidence of
RGB-based tracking and target selection in the reconstructed workspace.
The illustrated episode is a single successful trial and does not
establish an aggregate physical success rate.





\section{Limitations}
\label{sec:limitations}

\paragraph{Controller generalization.}
Despite achieving high success rates on several benchmarks,
the evolved controllers remain sensitive to changes in object
appearance, geometry, physical properties, and environmental
configurations. Generalization to previously unseen objects
and task variations without additional program refinement
remains challenging, as demonstrated by our experiments on
RoboMME-Plus and RoboCasa365. Improving controller robustness
requires more diverse development environments, adaptive
generation of challenging scenarios, and optimization
mechanisms that explicitly account for distribution shifts.

\paragraph{Exploration--exploitation trade-off.}
The current evolutionary framework primarily emphasizes
the exploration of alternative strategies and the discovery
of new robotic capabilities. However, once a promising
controller has been identified, systematically eliminating
its remaining failure modes may require a different search
regime focused on targeted refinement rather than behavioral
diversity. Balancing global exploration with local program
optimization, allocating computational resources according
to controller maturity, and developing specialized mechanisms
for failure-driven refinement represent important directions
for improving search efficiency and achieving consistently
reliable robot execution.

\paragraph{Cumulative experience reuse.}
Although GigaEvo-Robotics accumulates reusable skills,
textual insights, and complete planners across tasks,
the effectiveness of their reuse depends on compatibility
with the target task and the coding agent's ability to
identify and adapt relevant knowledge. The current framework
does not yet systematically optimize the experience library
for its utility in subsequent tasks. Developing mechanisms
for experience consolidation, utility-aware retrieval,
and automatic skill adaptation represents an important
direction toward cumulative improvement, where acquiring
new robotic capabilities becomes progressively more
efficient as experience accumulates.

\section{Conclusion}
\label{sec:conclusion}

We introduced GigaEvo-Robotics, an agentic evolutionary framework
for the automated acquisition, refinement, and reuse of robotic
capabilities through executable program optimization.
The framework combines coding agents, rollout-conditioned program
mutation, quality-diversity search, and regression-aware paired
evaluations to develop closed-loop controllers from environmental
feedback. By maintaining diverse behavioral strategies and evaluating
parent--child improvements across matched task configurations,
GigaEvo-Robotics supports iterative refinement of perception,
control, memory, and recovery mechanisms within a unified
optimization process. Intra-task evolutionary memory and a persistent
cross-task library enable the accumulation of development experience
as textual insights, versioned executable skills, and complete
planners that can inform subsequent searches.
Our experiments demonstrate the effectiveness of executable controllers for long-horizon mobile manipulation. Our experiments demonstrate the effectiveness of executable controllers for long-horizon household activities. Across the 14 reported BEHAVIOR-1K tasks, the controllers achieve a mean task-level Q-score of 0.689. For four of these tasks, evolutionary search finds a controller that solves all ten development layouts. On RoboCasa365, we evaluate how well frozen controllers generalize across initial states, kitchen layouts, and visual styles. We then deploy strategies evaluated in reconstructed digital twins on two physical robots. In repeated trials, Cobot Magic transfers juice cartons to a worktop and clears discarded drink packaging from cafeteria tables, while RoboChemist extracts a 5,ml tube from a rack without disturbing a neighboring tube and releases it into a tray.
On memory-intensive tabletop manipulation benchmarks, our controllers achieve a 98.36\% success rate across 90 MIKASA-Robo-VLA tasks and a 99.63\% overall success rate on RoboMME Original, the highest among the methods compared. RoboMME-Plus tests controller performance when development is limited to released demonstrations. Finally, a single physical shell-game demonstration provides qualitative evidence of transfer: the SO-101 arm uses a visual tracking strategy evolved in simulation to follow the cup concealing the target during a human shuffle and then hovers over the selected cup.
These results establish evolutionary robot programming as a
promising approach to automated controller development and provide
a foundation for cumulative robotic capability acquisition, in
which experience obtained while solving previous tasks can support
the development of increasingly complex robotic behaviors.

\clearpage
\bibliographystyle{plainnat}
\bibliography{references}

\clearpage
\appendix
\etocdepthtag{appendices}
\begingroup
\etocsettagdepth{main}{none}
\etocsettagdepth{appendices}{subsection}
\hypersetup{linktoc=all}
\pdfbookmark[0]{Appendix contents}{appendix-contents}
\etocsettocstyle{%
  \section*{Appendix contents}%
  {\color{titlegreen}\rule{\linewidth}{0.9pt}}\par\small
}{}
\tableofcontents
\endgroup

\setlength{\parskip}{0.24\baselineskip plus 1pt}
\setlength{\floatsep}{8pt plus 2pt}
\setlength{\textfloatsep}{9pt plus 2pt}
\setlength{\intextsep}{8pt plus 2pt}
\AddToHook{cmd/subsection/before}{\Needspace{3\baselineskip}}
\clearpage
\section{Extended results on memory-intensive manipulation}
\label{app:memory-results}
\subsection{MIKASA-Robo-VLA}
\label{app:mikasa-results}
\begin{figure}[htbp]\centering
\includegraphics[width=.83\linewidth]{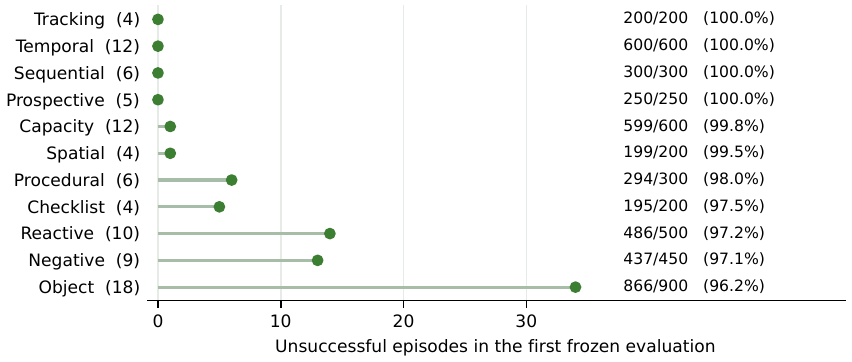}
\caption{\textbf{Where did frozen MIKASA controllers miss the goal?} Parentheses on the left give
task counts. Each dot counts unsuccessful first-evaluation episodes. The right column gives successes,
episode counts and rates so categories of different sizes can be compared.}
\label{fig:mikasa-errors}\end{figure}

The primary evaluation froze one controller per task and scored 50 episodes on seeds
4,242,424,242--4,242,424,291. Success required reaching the goal at least once.
The controller received two RGB views, proprioception, the instruction, and camera calibration.
Figure~\ref{fig:mikasa-errors} separates the ten reactive controls from the 80 memory tasks using
the benchmark taxonomy~\citep{cherepanov2026mikasa}. Of the 74 first-evaluation misses,
34 occurred on the 18 object-memory tasks. The five prospective and six sequential tasks all succeeded.

Across short, medium and long tasks, the first evaluation yielded 1,854/1,900,
1,478/1,500 and 1,094/1,100 successes, respectively. Task composition changes across
horizons. Even within a family, \emph{RememberShape9} scored 39/50 on the standard
variant and 44/50 on the long variant. Neither comparison isolates a horizon effect.

Table~\ref{tab:results-mikasa-all} distinguishes three evaluations. The first scored
4,426/4,500 (98.36\%), including 3,940/4,000 on memory tasks and 486/500 on reactive
controls. The first results identified 15 tasks below 49/50 for further development.
An official-seed repeat scored 4,464/4,500 (99.20\%). The combined release retains the
75 unchanged first scores and substitutes later fresh-range scores for the 15 selected
tasks. Some tasks required several fresh ranges to reach the stopping criterion. Its
4,480/4,500 (99.56\%) therefore describes an adaptively selected collection.

The first frozen release contained 64 family or draft packages and 26 evolutionary children.
Twelve of the 15 reassessed tasks changed package digest. The combined release contains
60 family bootstrap packages, 27 selected evolutionary children and three coding-agent repairs.
The \href{run:../paper-support/data/supplement/tables/mikasa-provenance.pdf}{paired release counts} show how those controller sources changed.
During the first evaluation, the adapter rendered before each step for \emph{ShellGamePush}
to apply hidden-object pose changes. \emph{TakeItBack} was evaluated before that change.
All 4,500 slots returned outcomes. The main-text examples use seed 4,242,424,243.

\begingroup\small
\renewcommand{\arraystretch}{0.94}
\setlength{\LTleft}{\fill}\setlength{\LTright}{\fill}
\begin{longtable}{@{}lllr rr@{}}
\caption{MIKASA-Robo-VLA successes out of 50 per task in each evaluation. The task
names omit the common \texttt{-VLA-v0} suffix. For tasks with fewer than 49 first-evaluation successes,
the combined column reports a later evaluation on fresh seeds. Other rows retain their first score.}\label{tab:results-mikasa-all}\\
\toprule \textbf{Task} & \textbf{Horizon} & \textbf{Memory} & \textbf{First} & \textbf{Repeat} & \textbf{Combined} \\ \midrule
\endfirsthead
\multicolumn{6}{@{}l}{\textit{MIKASA-Robo-VLA task results continued; 50 episodes per entry.}}\\[3pt]
\toprule \textbf{Task} & \textbf{Horizon} & \textbf{Memory} & \textbf{First} & \textbf{Repeat} & \textbf{Combined} \\ \midrule
\endhead
\midrule\multicolumn{6}{r@{}}{\textit{Continued on the next page}}\\
\endfoot
\bottomrule\endlastfoot
ShellGameTouch & Short & Spatial & 49 & 49 & 49 \\
ShellGamePush & Short & Spatial & 50 & 50 & 50 \\
InterceptSlow & Short & Spatial & 49 & 49 & 49 \\
InterceptMedium & Short & Spatial & 45 & 50 & 50 \\
InterceptFast & Short & Spatial & 48 & 49 & 50 \\
InterceptGrabSlow & Short & Spatial & 49 & 49 & 49 \\
InterceptGrabMedium & Short & Spatial & 49 & 49 & 49 \\
InterceptGrabFast & Short & Spatial & 50 & 50 & 50 \\
RotateLenientPos & Short & Spatial & 47 & 50 & 49 \\
RotateLenientPosNeg & Short & Spatial & 49 & 49 & 49 \\
RotateStrictPos & Short & Spatial & 50 & 50 & 50 \\
RotateStrictPosNeg & Short & Spatial & 50 & 50 & 50 \\
TakeItBack & Short & Spatial & 50 & 50 & 50 \\
RememberColor3 & Short & Object & 50 & 50 & 50 \\
RememberColor5 & Short & Object & 50 & 50 & 50 \\
RememberColor9 & Short & Object & 50 & 50 & 50 \\
RememberShape3 & Short & Object & 50 & 50 & 50 \\
RememberShape5 & Short & Object & 49 & 49 & 49 \\
RememberShape9 & Short & Object & 39 & 49 & 50 \\
RememberShapeAndColor3x2 & Short & Object & 49 & 49 & 49 \\
RememberShapeAndColor3x3 & Short & Object & 48 & 49 & 49 \\
RememberShapeAndColor5x3 & Short & Object & 47 & 50 & 49 \\
BunchOfColors3 & Medium & Capacity & 50 & 50 & 50 \\
BunchOfColors5 & Medium & Capacity & 50 & 50 & 50 \\
BunchOfColors7 & Medium & Capacity & 50 & 50 & 50 \\
SeqOfColors3 & Medium & Capacity & 50 & 50 & 50 \\
SeqOfColors5 & Medium & Capacity & 50 & 50 & 50 \\
SeqOfColors7 & Medium & Capacity & 50 & 50 & 50 \\
ChainOfColors3 & Medium & Sequential & 50 & 50 & 50 \\
ChainOfColors5 & Medium & Sequential & 50 & 50 & 50 \\
ChainOfColors7 & Medium & Sequential & 50 & 50 & 50 \\
ShellGameShuffleTouch & Short & Tracking & 50 & 50 & 50 \\
ShellGameShuffleColorLampTouch & Short & Tracking & 50 & 50 & 50 \\
ShellGameColorLampTouch & Short & Spatial & 50 & 50 & 50 \\
FindImposterColor3 & Short & Negative & 50 & 50 & 50 \\
FindImposterColor5 & Short & Negative & 50 & 50 & 50 \\
FindImposterColor9 & Short & Negative & 49 & 49 & 49 \\
FindImposterShape3 & Short & Negative & 50 & 50 & 50 \\
FindImposterShape5 & Short & Negative & 50 & 50 & 50 \\
FindImposterShape9 & Short & Negative & 44 & 49 & 50 \\
FindImposterShapeAndColor3x2 & Short & Negative & 50 & 50 & 50 \\
FindImposterShapeAndColor3x3 & Short & Negative & 49 & 49 & 49 \\
FindImposterShapeAndColor5x3 & Short & Negative & 45 & 49 & 50 \\
BatteriesCheckerEasy-3 & Medium & Checklist & 49 & 49 & 49 \\
BatteriesCheckerEasy-6 & Long & Checklist & 48 & 48 & 50 \\
BatteriesCheckerHard-3 & Long & Checklist & 49 & 49 & 49 \\
BatteriesCheckerHard-6 & Long & Checklist & 49 & 49 & 49 \\
BlinkCountButtonPressEasy & Short & Temporal & 50 & 50 & 50 \\
BlinkCountButtonPressMedium & Short & Temporal & 50 & 50 & 50 \\
BlinkCountButtonPressHard & Medium & Temporal & 50 & 50 & 50 \\
RememberColor3-Long & Medium & Object & 50 & 50 & 50 \\
RememberColor5-Long & Medium & Object & 50 & 50 & 50 \\
RememberColor9-Long & Medium & Object & 50 & 50 & 50 \\
RememberShape3-Long & Medium & Object & 47 & 47 & 50 \\
RememberShape5-Long & Medium & Object & 50 & 50 & 50 \\
RememberShape9-Long & Medium & Object & 44 & 49 & 50 \\
RememberShapeAndColor3x2-Long & Medium & Object & 49 & 49 & 49 \\
RememberShapeAndColor3x3-Long & Medium & Object & 48 & 48 & 50 \\
RememberShapeAndColor5x3-Long & Medium & Object & 46 & 47 & 49 \\
BunchOfColors3-Long & Long & Capacity & 50 & 50 & 50 \\
BunchOfColors5-Long & Long & Capacity & 50 & 50 & 50 \\
BunchOfColors7-Long & Long & Capacity & 50 & 50 & 50 \\
SeqOfColors3-Long & Long & Capacity & 50 & 50 & 50 \\
SeqOfColors5-Long & Long & Capacity & 50 & 50 & 50 \\
SeqOfColors7-Long & Long & Capacity & 49 & 49 & 49 \\
ChainOfColors3-Long & Long & Sequential & 50 & 50 & 50 \\
ChainOfColors5-Long & Long & Sequential & 50 & 50 & 50 \\
ChainOfColors7-Long & Long & Sequential & 50 & 50 & 50 \\
ShellGameShuffleTouch-Long & Medium & Tracking & 50 & 50 & 50 \\
ShellGameShuffleColorLampTouch-Long & Medium & Tracking & 50 & 50 & 50 \\
BlinkCountButtonPressEasy-Long & Long & Temporal & 50 & 50 & 50 \\
BlinkCountButtonPressMedium-Long & Long & Temporal & 50 & 50 & 50 \\
BlinkCountButtonPressHard-Long & Long & Temporal & 50 & 50 & 50 \\
TraceShapeEasy & Medium & Procedural & 50 & 50 & 50 \\
TraceShapeMedium & Medium & Procedural & 48 & 48 & 49 \\
TraceShapeHard & Medium & Procedural & 47 & 47 & 50 \\
TraceShapeSeqEasy & Long & Procedural & 50 & 50 & 50 \\
TraceShapeSeqMedium & Long & Procedural & 50 & 50 & 50 \\
TraceShapeSeqHard & Long & Procedural & 49 & 49 & 49 \\
TimedTransferEasy & Short & Temporal & 50 & 50 & 50 \\
TimedTransferMedium & Medium & Temporal & 50 & 50 & 50 \\
TimedTransferHard & Medium & Temporal & 50 & 50 & 50 \\
TimedTransferEasy-Long & Medium & Temporal & 50 & 50 & 50 \\
TimedTransferMedium-Long & Long & Temporal & 50 & 50 & 50 \\
TimedTransferHard-Long & Long & Temporal & 50 & 50 & 50 \\
GatherAndRecall1 & Short & Prospective & 50 & 50 & 50 \\
GatherAndRecall3 & Medium & Prospective & 50 & 50 & 50 \\
GatherAndRecall5 & Medium & Prospective & 50 & 50 & 50 \\
GatherAndRecall7 & Long & Prospective & 50 & 50 & 50 \\
GatherAndRecall9 & Long & Prospective & 50 & 50 & 50 \\
\midrule
\multicolumn{3}{@{}l}{All 90 tasks (4,500 episodes per column)} & 4,426 & 4,464 & 4,480 \\
\end{longtable}\endgroup

\begin{figure}[H]\centering
\includegraphics[width=\linewidth]{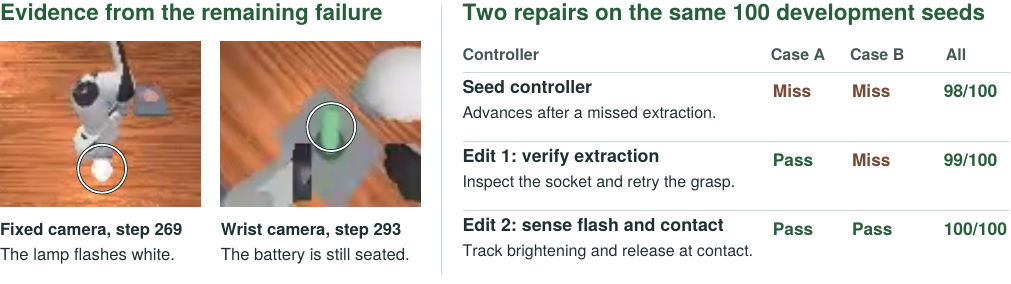}
\caption{\textbf{How two edits repaired battery checking.}
On the episode recovered by the second edit, the first child's fixed camera captures the lamp flash
at step 269. The wrist camera shows the battery still seated at step 293.
The two columns track the only initial failures.
The other 98 episodes succeed with all three controllers.}
\label{fig:results-battery-evolution}
\end{figure}

\paragraph{Battery-checking development episodes.}
On \emph{BatteriesCheckerEasy-6}, the initial controller could advance to the
next step with the battery still in the socket. It succeeded on 98 of 100
development seeds. The first edit used the wrist camera to locate and regrasp
a seated battery and recovered one of the two failed episodes. On the remaining episode, a
second edit detected lamp brightening relative to the initial image and
released the battery when gripper descent stalled near the target.
Figure~\ref{fig:results-battery-evolution} follows both repairs on the same
development seeds. Table~\ref{tab:results-mikasa-all} reports the separate
50-seed task evaluations.

\subsection{RoboMME Original and RoboMME-Plus Demo-only}
\label{app:robomme-results}
On Original, the agent could read task code and five training demonstrations per task,
then run training episodes. Validation selected from fixed packages. The frozen programs used
RGB, proprioception, camera calibration and known object heights. Across the four suites, each
seed yielded 199/200 counting, 200/200 permanence, 199/200 reference and 199/200 imitation
successes. The three policy seeds repeated the same 800 test layouts. All nine failures arose on
the same three layouts. \emph{SwingXtimes} timed out after targeting a fallback location
(index 19), \emph{VideoPlaceButton} triggered the wrong-target condition at placement (43),
and \emph{InsertPeg} timed out with the peg loose after the joint replay (20). Figure~\ref{fig:results-memory-rollouts}
uses layout 1 and policy seed 7. Table~\ref{tab:results-robomme-all} retains all per-task outcomes.

\begin{figure}[htbp]\centering
\includegraphics[width=.82\linewidth]{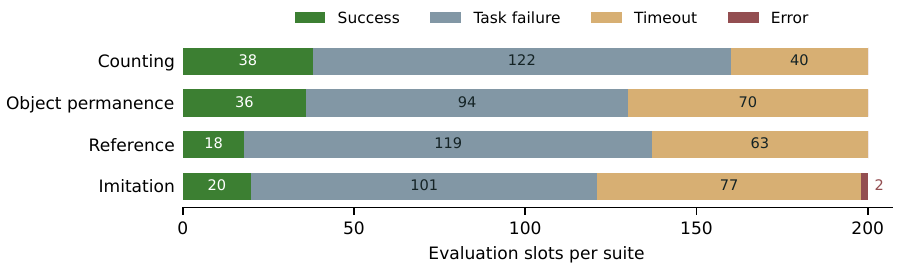}
\caption{\textbf{Frozen RoboMME-Plus outcomes on the Demo-only track.}
Each row partitions the 200 slots for four tasks. Across suites there were 112 successes,
436 task failures, 250 timeouts and two errors.}
\label{fig:plus-terminals}\end{figure}

On Plus, editors could examine the 50 released demonstrations and prior Original planner
code. The R0 protocol allowed no target simulator episodes before freezing.
Figure~\ref{fig:plus-terminals} separates the four terminal outcomes.
The five infrastructure-flagged \emph{MoveCube} resets comprise two errors and three
timeouts, all included in the 800 slots. A timeout gives an endpoint but does not
identify a failed physical operation. The release records a team audit. Organizer
verification had not been requested.

\begin{table}[H]\centering\small
\caption{Per-task terminal outcomes. Each Original column reports successes out of
50 for one policy seed. The four Plus columns partition all 50 slots per task
under Demo-only R0.}\label{tab:results-robomme-all}
\begin{tabular}{@{}llrrr@{\hspace{1.5em}}rrrr@{}}
\toprule
& & \multicolumn{3}{c}{\textbf{Original successes}} & \multicolumn{4}{c}{\textbf{Plus outcomes}} \\
\cmidrule(lr){3-5}\cmidrule(l){6-9}
\textbf{Suite} & \textbf{Task} & \textbf{Seed 7} & \textbf{Seed 42} & \textbf{Seed 0} & \textbf{Success} & \textbf{Fail} & \textbf{Timeout} & \textbf{Error} \\
\midrule
Counting & BinFill & 50 & 50 & 50 & 9 & 41 & 0 & 0 \\
 & PickXtimes & 50 & 50 & 50 & 10 & 13 & 27 & 0 \\
 & SwingXtimes & 49 & 49 & 49 & 8 & 29 & 13 & 0 \\
 & StopCube & 50 & 50 & 50 & 11 & 39 & 0 & 0 \\
\addlinespace[3pt]
Permanence & VideoUnmask & 50 & 50 & 50 & 29 & 13 & 8 & 0 \\
 & VideoUnmaskSwap & 50 & 50 & 50 & 0 & 0 & 50 & 0 \\
 & ButtonUnmask & 50 & 50 & 50 & 7 & 31 & 12 & 0 \\
 & ButtonUnmaskSwap & 50 & 50 & 50 & 0 & 50 & 0 & 0 \\
\addlinespace[3pt]
Reference & PickHighlight & 50 & 50 & 50 & 9 & 10 & 31 & 0 \\
 & VideoRepick & 50 & 50 & 50 & 8 & 21 & 21 & 0 \\
 & VideoPlaceButton & 49 & 49 & 49 & 0 & 45 & 5 & 0 \\
 & VideoPlaceOrder & 50 & 50 & 50 & 1 & 43 & 6 & 0 \\
\addlinespace[3pt]
Imitation & MoveCube & 50 & 50 & 50 & 0 & 21 & 27 & 2 \\
 & InsertPeg & 49 & 49 & 49 & 0 & 0 & 50 & 0 \\
 & PatternLock & 50 & 50 & 50 & 10 & 40 & 0 & 0 \\
 & RouteStick & 50 & 50 & 50 & 10 & 40 & 0 & 0 \\
\midrule
\multicolumn{2}{@{}l}{Total (800 slots per panel)} & 797 & 797 & 797 & 112 & 436 & 250 & 2 \\
\bottomrule
\end{tabular}\end{table}

\paragraph{Leaderboard comparison.}
Table~\ref{tab:robomme-leaderboards} gives the four suite scores for
each comparison method. On Plus, the four GigaEvo-Robotics
planners in each suite together solved 38/200 counting, 36/200
object-permanence, 18/200 reference and 20/200 imitation trials.

\begin{table}[H]\centering\small
\caption{\textbf{Success rate (\%) on RoboMME.} The
\href{https://robomme.github.io/leaderboard.html}{Original leaderboard}
supplies the human reference and the three highest-scoring methods with
complete results in each track. For Plus we compare with ASPIRE and RAX from
the \href{https://robomme.github.io/leaderboard.html?benchmark=plus&setting=demos&track=agentic}{Demo-only agentic leaderboard}.
Each suite averages
four tasks and the overall score averages all 16. Rows marked \emph{This work}
report our frozen-planner evaluations.}\label{tab:robomme-leaderboards}
\begin{tabular*}{\linewidth}{@{\extracolsep{\fill}}llrrrrr@{}}
\toprule
\textbf{Group} & \textbf{Method} & \textbf{Counting} & \textbf{Perm.} & \textbf{Ref.} & \textbf{Imit.} & \textbf{Overall} \\
\midrule
\multicolumn{7}{@{}l}{\textbf{RoboMME Original}}\\[2pt]
Human & Human performance & 88.50 & 91.00 & 93.00 & 89.50 & 90.50 \\
Non-agentic & GR-SAC & 91.50 & 96.00 & 82.00 & 86.00 & 88.88 \\
 & SimpleMemVLA & 91.50 & 96.00 & 82.50 & 83.00 & 88.25 \\
 & PonderPounce & 74.67 & 62.83 & 72.17 & 33.67 & 60.83 \\
Agentic & Code-as-Memory & 98.50 & 100.00 & 99.00 & 100.00 & 99.38 \\
 & Astra-Guide & 97.00 & 97.50 & 97.00 & 97.00 & 97.13 \\
 & MEMI-Astra-Act & 98.50 & 97.00 & 98.00 & 94.50 & 97.00 \\
This work & GigaEvo-Robotics & 99.50 & 100.00 & 99.50 & 99.50 & 99.63 \\
\midrule
\multicolumn{7}{@{}l}{\textbf{RoboMME-Plus}\quad Demo-only, zero simulator rollouts for adaptation}\\[2pt]
Agentic & ASPIRE & 26.00 & 28.00 & 10.50 & 5.50 & 17.50 \\
 & RAX & 20.50 & 14.00 & 27.50 & 7.50 & 17.38 \\
This work & GigaEvo-Robotics & 19.00 & 18.00 & 9.00 & 10.00 & 14.00 \\
\bottomrule
\end{tabular*}
\end{table}

\clearpage
\subsection{MIKASA-Robo-VLA rollout gallery}
\label{app:mikasa-gallery}
\begin{figure}[H]\centering
\captionsetup{skip=4pt}
\includegraphics[width=\linewidth]{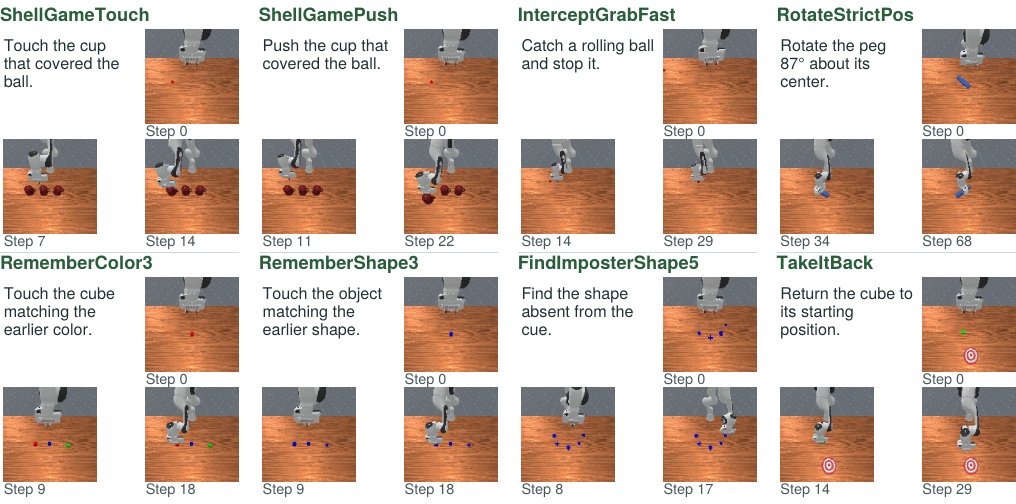}
\caption{\textbf{MIKASA-Robo-VLA rollouts, 1--8.} The cup tasks share an
initial observation but require different actions. In the shape tasks, the
instruction determines whether to select an object seen earlier or one
absent from the cue. Step numbers refer to the evaluated episode.}
\label{fig:mikasa-gallery-one}
\par\vspace{6pt}\nextfloat
\includegraphics[width=\linewidth]{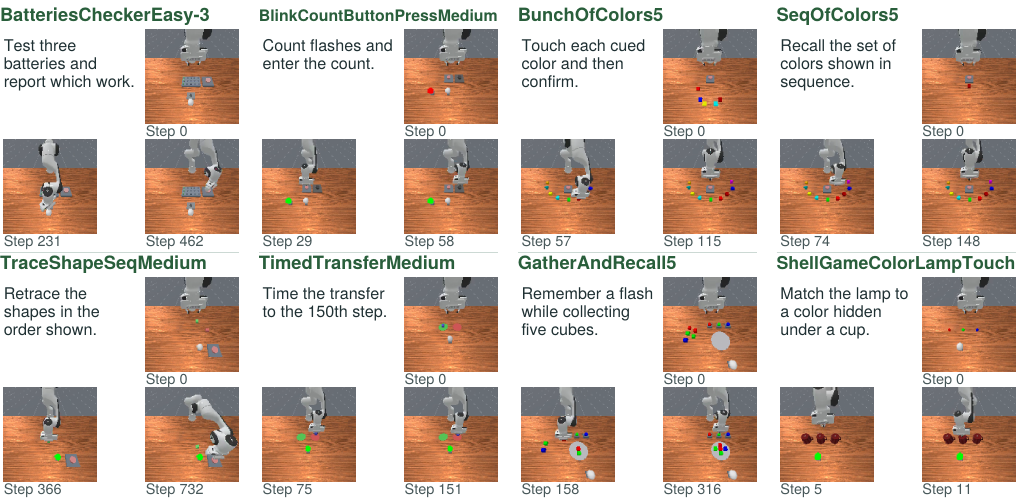}
\caption{\textbf{MIKASA-Robo-VLA rollouts, 9--16.} These episodes include
accumulating evidence across battery checks, counting flashes, recalling
colors and timing a transfer. Each tile follows a single evaluation
episode on seed 4,242,424,242.}
\label{fig:mikasa-gallery-two}
\end{figure}

Figures~\ref{fig:mikasa-gallery-one} and~\ref{fig:mikasa-gallery-two} show successful episodes on 16 tasks from the first frozen evaluation (seed 4,242,424,242). Each tile follows the fixed camera from reset to the midpoint and first success. The bundled large plates (\href{run:../paper-support/figures/results-mikasa-gallery-1.pdf}{1--8}, \href{run:../paper-support/figures/results-mikasa-gallery-2.pdf}{9--16}) and \href{run:../paper-support/rollouts/index.html}{video index} provide larger views. The index covers all 40 illustrated episodes across both benchmarks.

\clearpage
\subsection{RoboMME Original rollout gallery}
\label{app:robomme-gallery}
\begin{figure}[H]\centering
\captionsetup{skip=4pt}
\includegraphics[width=\linewidth]{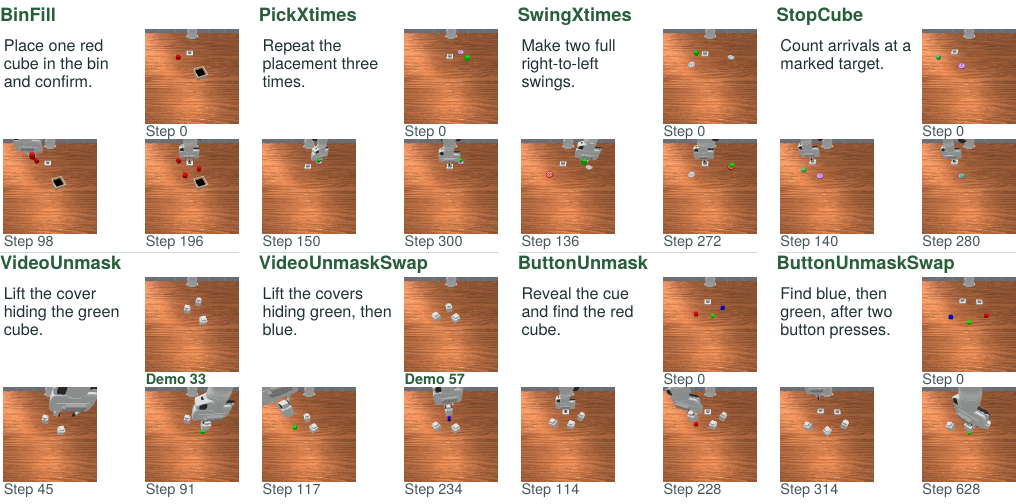}
\caption{\textbf{RoboMME Original rollouts, 1--8.} The counting suite
(top row) requires a prescribed number of placements, swings or
target arrivals. The permanence suite (bottom row) requires the robot
to find previously visible objects after the covers hide them. All frames
use the fixed camera.}
\label{fig:robomme-gallery-one}
\par\vspace{6pt}\nextfloat
\includegraphics[width=\linewidth]{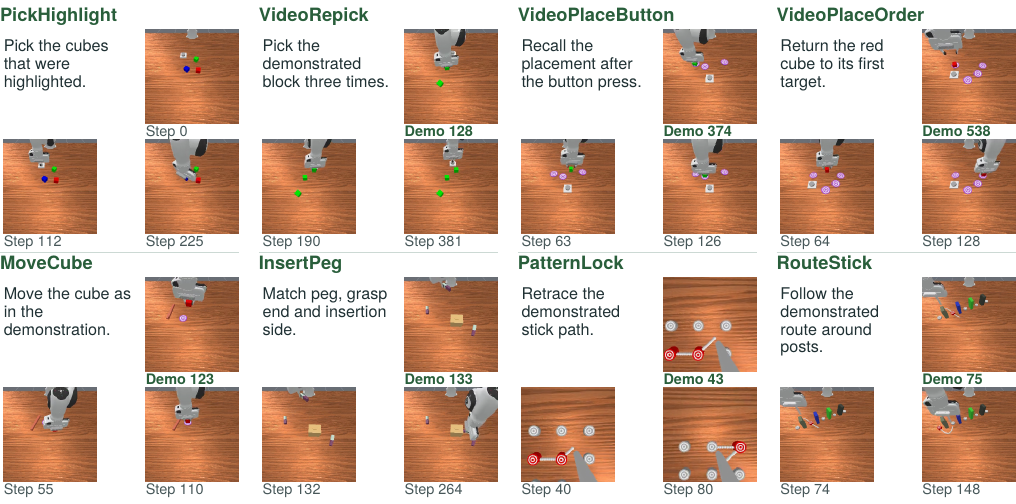}
\caption{\textbf{RoboMME Original rollouts, 9--16.} The reference suite
(top row) identifies targets by an earlier event. In the imitation
suite (bottom row), the demonstrator's motion specifies how to complete
the task. \emph{PatternLock} uses the wrist view to show the stick tip.
The other tiles use the fixed camera.}
\label{fig:robomme-gallery-two}
\end{figure}

Figures~\ref{fig:robomme-gallery-one} and~\ref{fig:robomme-gallery-two} show successes on all 16 tasks on test layout 0 (policy seed 7). \emph{Demo} indexes the conditioning video supplied before the first action. \emph{Step 0} is the reset observation, and later steps count executed actions. Larger plates are bundled for tasks \href{run:../paper-support/figures/results-robomme-gallery-1.pdf}{1--8} and \href{run:../paper-support/figures/results-robomme-gallery-2.pdf}{9--16}.

\clearpage
\section{BEHAVIOR-1K development records}
\label{app:behavior-frontiers}

\subsection{Scored episodes and task panels}
Four of 20 tasks produced an admitted planner that solved all ten development layouts.
Table~\ref{tab:behavior-all-panels} accounts for all 27 task--panel combinations,
including seven tasks that never achieved positive Q and the early five-layout
honey panel. Across 86 scored launches, 219 seed and 1,425 child evaluations
covered 12,320 episode slots. The 19 panels with any positive Q account for
76 launches, 1,376 evaluations and 10,980 slots. Of those evaluations, 1,174
had positive mean Q. Another 91 launch manifests had no matching primary receipt.

\begin{table}[H]\centering\footnotesize
\caption{\textbf{Complete BEHAVIOR development inventory.}
$n$ is the number of public layouts (301--305 or 301--310).
B and F denote bootstrap and fixed packages at launch. F includes reloads
of earlier bootstrap descendants. For each scope, Q is the highest mean Q,
\emph{at Q} gives full successes for that planner (ties broken by successes),
and \emph{best} maximizes full successes. Dashes mark a positive-Q panel
where no positive-Q planner had a matching admission.}
\label{tab:behavior-all-panels}
\setlength{\tabcolsep}{2pt}
\begin{tabular*}{\linewidth}{@{}l@{\extracolsep{\fill}}crrrrrrrrr@{}}
\toprule
 & & & & & \multicolumn{3}{c}{\textbf{All scored}} & \multicolumn{3}{c}{\textbf{Admitted}}\\
\cmidrule(lr){6-8}\cmidrule(l){9-11}
\textbf{Task} & \textbf{Seed} & $\boldsymbol{n}$ & \textbf{Runs} & \textbf{Evals.} &
\textbf{Q} & \textbf{At Q} & \textbf{Best} & \textbf{Q} & \textbf{At Q} & \textbf{Best}\\
\midrule
\csname @@input\endcsname tables/behavior-inventory.tex
\bottomrule
\end{tabular*}
\end{table}

\subsection{Reading the frontiers across launches}
For each panel, we order completed primary requests by completion time and
carry forward the highest Q. We match request and package IDs to saved
programs and require the returned seed/layout tuples to match the request.
Reloading a package in another launch can produce a fresh score. The curves
pool branches on the same layouts, even when services, cutoffs or evaluator
revisions differ. Table~\ref{tab:behavior} ranks by success first.

\begin{figure}[H]\centering
\includegraphics[width=.93\linewidth]{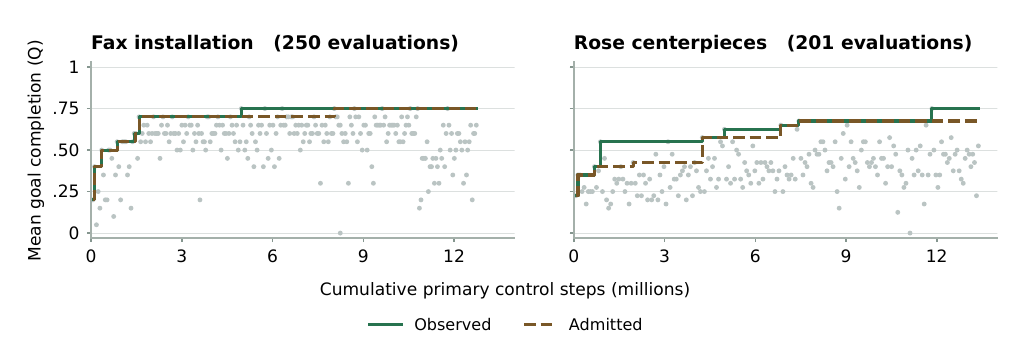}
\caption{\textbf{Progress per million controller steps on ten development layouts.}
Each dot is a scored package. Solid lines track the best observed Q and
dashed lines restrict the same evaluations to packages with matching archive
admission. The fax planner first reaches Q 0.750 after 4.97 million primary
steps. The rose campaign reaches the same observed Q after 11.84 million
steps, while its highest admitted Q remains 0.675.}
\label{fig:behavior-interaction-cost}
\end{figure}

\paragraph{Search cost.} The 12,320 primary episodes contain 66,566,004
recorded controller steps. Figure~\ref{fig:behavior-interaction-cost} shows
how far a fixed interaction budget took two ten-layout campaigns. Separate
receipts identify 247 completed admission rechecks (1,635 slots) and
3,249 completed scratch requests inside mutation directories (8,642 slots).
The latter are recoverable records from 60 launches. Token counters survive in
1,484 of 1,492 mutation-editor reports across 56 scored launches. They record
127.76 million uncached input and 33.54 million output tokens. Cache reads,
cache writes and reasoning are separate fields in the released inventory.
Coverage excludes unlogged edits, seed preparation and other agent roles.

\paragraph{Selection and stopping.} Of 1,644 primary evaluations, 333 match
a main-archive admission and 236 a novelty admission at the recorded success
rate. The other 1,075 lack such a match. At the 86 scored launch checkpoints,
60 record an external stop signal, eight record repeated errors while producing
a child, seven reach a configured fitness target, five reach their mutant
limit, one records an engine error and five leave the reason unset.
An external signal records interruption without identifying its cause.

\paragraph{Failure modes.} Of 9,537 unsuccessful primary episodes (including
230 planner exceptions), the adapter attributes 4,605 to placement, 1,423 to
articulation, 1,410 to grasping, 1,254 to navigation and 53 to transport.
The other 792 have unknown or missing stage labels. A stage identifies where
progress ended. For example, on five keyboard layouts a tracked-surface edit
increased benchmark-verified tool holds from one to three, but never started
a cleaning sweep. In hanging pictures, a revised controller reestimated
the held panel's pose before retrying attachment and revised its check before
release. It preserved the parent's one completion and solved two more layouts.

\begin{figure}[H]\centering
\includegraphics[width=\linewidth]{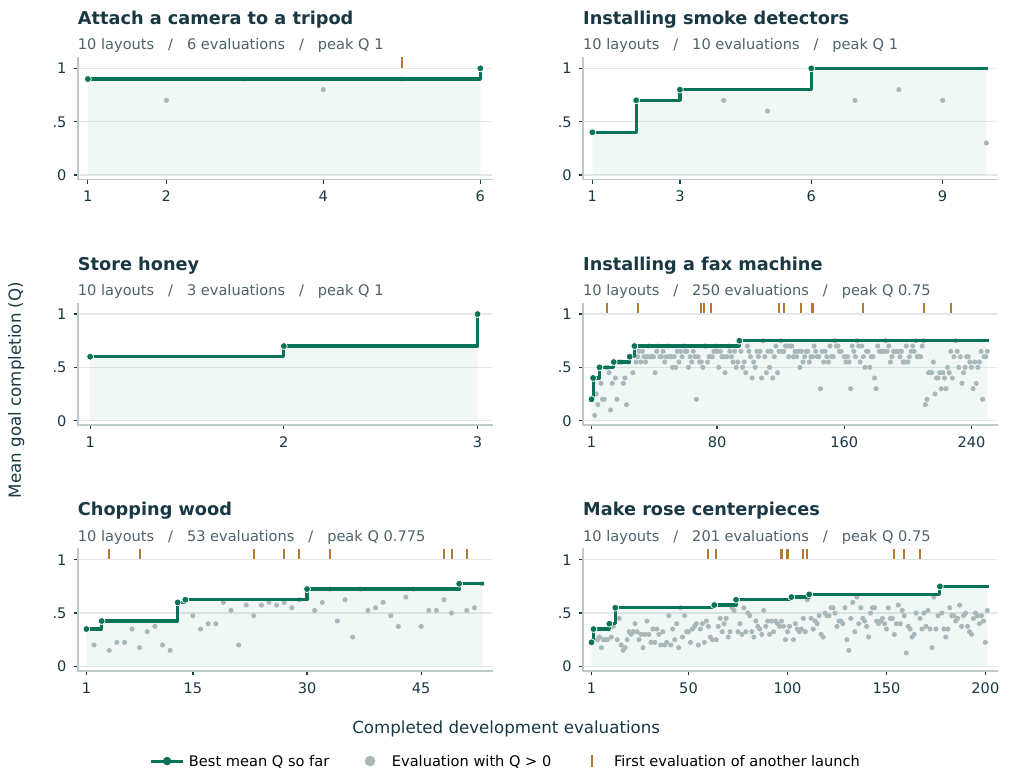}
\caption{\textbf{Ten-layout development histories.} The six panels complement
the modem and radio histories in Figure~\ref{fig:behavior-q-frontiers}.
The first two honey scores are evaluations of supplied planners. The first
10/10 tripod observation is a repeat evaluation of a package previously
scored at 9/10.}
\label{fig:behavior-atlas-ten}
\end{figure}

\begin{figure}[p]\centering
\includegraphics[width=\linewidth]{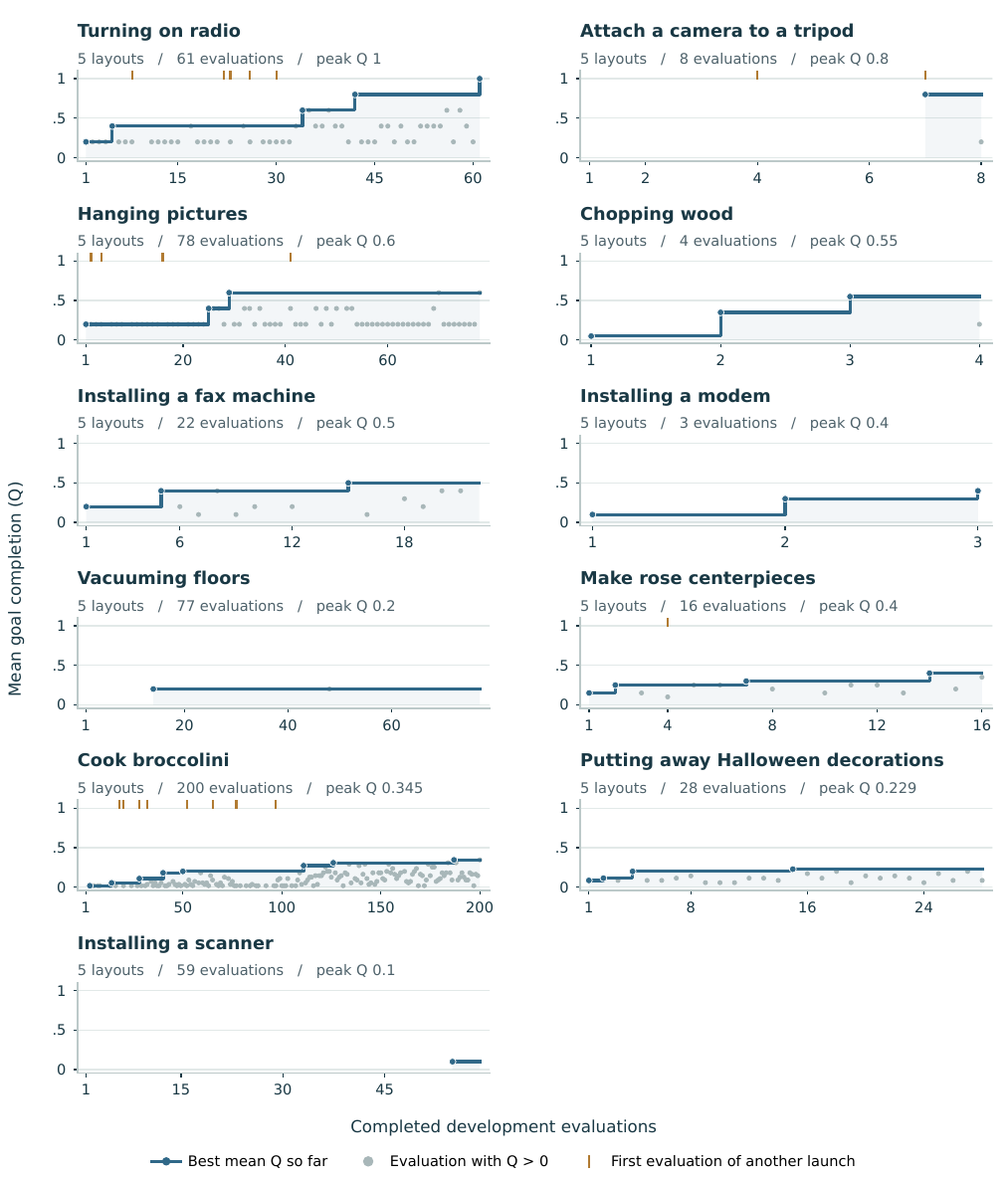}
\caption{\textbf{Five-layout development histories for the eleven panels with positive mean Q.}
Numerators and denominators for the highest-Q planners appear in
Table~\ref{tab:behavior-all-panels}. A planner can improve Q by satisfying
more of the goal without yet completing an episode.}
\label{fig:behavior-atlas-five-a}
\label{fig:behavior-atlas-five-b}
\end{figure}
\clearpage
\subsection{Seed provenance and the discovery of reusable experience}
\label{app:behavior-experience}

\paragraph{What a supplied planner contained.}
The main radio branch loaded eight copies of known-map v23, adapted from
an RGB-D strategy with a different action interface. It used a room map
and radio model. Early radio bootstrap attempts form a separate branch.
The supplied honey planner combined jar pickup with cabinet access, using
radio navigation as a reference. Direct code transfer from the historical
H100 honey planner remains unverified. Three supplied smoke-detector
planners started ten-layout search at 4/10, 7/10 and 8/10. Other branches
had separately bootstrapped drafts. Hanging pictures bootstrapped from
smoke-detector and tripod code, and Halloween decorations drew on honey,
rose and fax routines.

\paragraph{From an episode to a skill.}
The 7/10 honey parent held the jar in its three failed layouts. Its child
kept the map's intermediate waypoints and checked the final stance against
arm reach, then scored 10/10 twice. A pre-edit scratch repeat also solved
the three failures, so the causal contribution of this edit remains
unidentified. The harness recorded the routing advice about a minute after
the first 10/10. Roughly 27 hours later it linked three subgoals to callable
routines from that package (Table~\ref{tab:behavior-discovery}).

\begin{table}[H]\centering\small
\caption{\textbf{Three Store Honey skill candidates, version 0.1.0.}
Each entry links a recorded subgoal to a separately callable routine.
Times are relative to the first registration. All three routines came from the same jar-storage planner.}
\label{tab:behavior-discovery}
\begin{tabularx}{\linewidth}{@{}llX@{}}
\toprule \textbf{Elapsed} & \textbf{Source subgoal} & \textbf{Skill entry}\\\midrule
0 s & Jar held & Grasp proposals for an upright cylinder\\
2 min 24 s & Jar inside cabinet & Placement and release in an open drawer\\
6 min 33 s & Full task success & Base motion during a constrained pull\\
\bottomrule
\end{tabularx}
\end{table}

The cylinder skill maps a segmented metric point cloud and camera origin
to an axis estimate and parallel-jaw grasp proposals. Its synthetic tests
leave reachability and hold verification to the caller.

\paragraph{What the camera task actually reused.}
The tripod editor adapted the honey planner's pickup code to handle a
camera. It consulted guidance on map-based navigation, choosing a reachable
stance and locating a distant object. Two earlier insights prompted a fresh
view before the reach and a check of finger separation after closing. A
top-down grasp kept the mounting socket clear. The same controller scored
9/10 and then 10/10 on another worker about 32 minutes later. Both evaluations
preceded registration of the three honey skills.

\subsection{Controller comparison on Turning on Radio}
\label{app:radio-controllers}
On the same ten public layouts, the admitted GigaEvo-Robotics planner
scored 9/10, while ASPIRE and AMP1 each scored 10/10
(Section~\ref{sec:harness}). Their traces expose different priors and
execution-time model access (Table~\ref{tab:agent-roles}).

\textbf{GigaEvo-Robotics.} The package uses a room map to approach the radio,
registers its CAD model if the cap is hidden, then reacquires the cap from
the wrist. It can reorient the radio with a handle grasp and track displacement
during the press. \textbf{ASPIRE.} The RGB-D program estimates free floor and
searches for a red component with a dark surround covering at least 55\% of
the neighborhood. It inspects the opposite face if needed, refreshes the
target and presses. \textbf{AMP1.} An online model uses its practice notebook,
wrist calibration and collision previews to choose short fingertip motions.
On layout~309 a torso conflict led it to switch from the left arm to the right.

\clearpage
\section{RoboCasa365 generalization across kitchens}
\label{app:robocasa-records}
\subsection{Task scores, distributions and selection}
The package in each row of Table~\ref{tab:robocasa} stays fixed across three conditions.
Development reuses the search panel. Familiar kitchens retain layout and style frequencies
while resampling the reset. New kitchens change both layout and style.
The new set influenced finalist selection for eight of nine atomic packages, even though
those kitchens were absent during mutation. Only the counter-to-cabinet donor was fixed
before its atomic validation batch.

\begin{table}[H]\centering\small
\caption{Full-task successes / scored episodes for a fixed program in
each row. Superscripts link atomic donors to the composite tasks they
initialized. Eight atomic new-kitchen batches previously served in
finalist selection. The counter-to-cabinet donor was fixed before its
validation batch. The new-kitchen score for \emph{GetToastedBread}
includes two replacement kitchens after simulator initialization failures.}
\label{tab:robocasa}
\begin{tabularx}{\linewidth}{@{}Xrrr@{}}
\toprule
\textbf{Task} & \textbf{Development} & \textbf{Familiar kitchens} & \textbf{New kitchens}\\
\midrule
\multicolumn{4}{@{}l}{\textbf{A. Atomic manipulation}}\\[2pt]
PickPlaceDrawerToCounter$^{a}$ & 10/10 & 5/10 & 1/10\\
PickPlaceCounterToCabinet$^{b}$ & 10/10 & 5/10 & 3/10\\
CloseToasterOvenDoor & 10/10 & 4/10 & 3/10\\
OpenDrawer & 10/10 & 6/10 & 7/10\\
PickPlaceCounterToStove & 10/10 & 3/10 & 7/10\\
PickPlaceSinkToCounter & 10/10 & 7/10 & 8/10\\
PickPlaceToasterToCounter & 10/10 & 7/10 & 5/10\\
TurnOnElectricKettle & 9/10 & 8/10 & 7/10\\
TurnOnMicrowave & 7/10 & 6/10 & 2/10\\
\addlinespace[2pt]
\textbf{Atomic total} & \textbf{86/90} & \textbf{51/90} & \textbf{43/90}\\
\midrule
\multicolumn{4}{@{}l}{\textbf{B. Composite kitchen tasks}}\\[2pt]
SetUpCuttingStation$^{a}$ & 3/10 & 0/10 & 2/10\\
CategorizeCondiments$^{b}$ & 4/10 & 1/10 & 1/10\\
GetToastedBread & 7/10 & 2/10 & 4/10\\
LoadDishwasher & 3/10 & 0/10 & 0/10\\
WashLettuce & 2/10 & 1/10 & 2/10\\
RinseSinkBasin & 2/10 & 0/10 & 0/10\\
\addlinespace[2pt]
\textbf{Composite total} & \textbf{21/60} & \textbf{4/60} & \textbf{9/60}\\
\bottomrule
\end{tabularx}
\end{table}

\begin{figure}[htbp]\centering
\includegraphics[width=.68\linewidth]{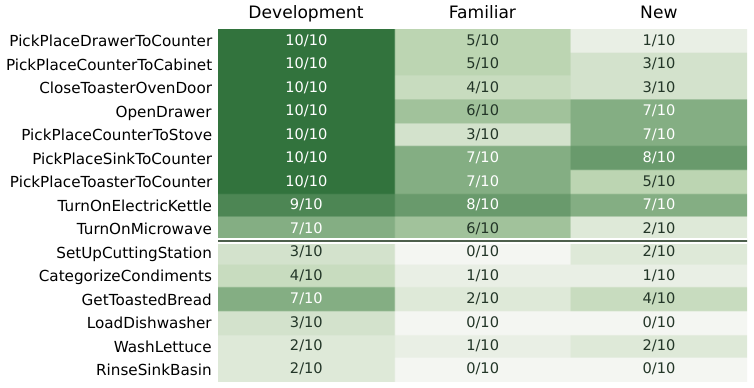}
\caption{\textbf{Generalization of each frozen RoboCasa365 program.} Cells give full-task
successes out of ten, using a common 0--100\% color scale. Nine atomic tasks appear above
the rule and six composite tasks below it.}
\label{fig:kitchen-heatmap}\end{figure}

Figure~\ref{fig:kitchen-heatmap} shows how much the transfer gap varies by task.
Of two atomic programs with 10/10 development successes, sink-to-counter succeeded in
8/10 new kitchens and drawer-to-counter in 1/10. Four of six composite programs
completed at least one new-kitchen episode. The aggregate difference between 9/60 in
new kitchens and 4/60 in familiar kitchens has no consistent task-level direction.

\paragraph{Which operations transferred?}
Search for \emph{SetUpCuttingStation} began with a drawer-to-counter
planner. Its descendant had to place both a knife and a piece of meat
on a cutting board. Search for \emph{CategorizeCondiments} began with
a counter-to-cabinet planner. Its descendant had to place two objects
beside their respective matches in the cabinet.
Figure~\ref{fig:robocasa-stages} follows these physical events across
all three conditions.

\begin{figure}[H]\centering
\resizebox{\linewidth}{!}{\input{figures/robocasa-task-stages}}
\caption{Physical events across three episode sets for each composite
planner. Each image is the first recorded left-camera view of the first
episode in its set, labeled by layout / style ID. Each cell counts episodes
out of ten in which the evaluator verified the event at least once.
\emph{Match} denotes placement beside an item of the same type.
The last column counts official full-task successes.}
\label{fig:robocasa-stages}
\end{figure}

In familiar kitchens, the cutting-station planner still grasped the knife
in 7/10 episodes, matching its development count. It placed the knife on
the board in 0/10, down from 3/10. In new kitchens it made three board
placements and completed the task twice. For condiment sorting in new
kitchens, the bottle reached the cabinet in 5/10 episodes and its matching
item in 2/10. Both placements satisfied the full task in 1/10.
Within each panel, Table~\ref{tab:robocasa-events} aligns events by episode.
For example, on one new-kitchen cutting-station reset the evaluator registered
knife placement without a recorded knife grasp. Event counts therefore need
not form a nested sequence. They describe what the complete controller achieved
under each reset distribution. The data do not isolate a perception module or the
contribution of donor code.

\clearpage
\subsection{Evaluation manifests and episode records}
Each program stayed fixed across its three episode sets
(Table~\ref{tab:robocasa-packages}). The familiar-kitchen sample retained
the development frequencies of layout and style. For example,
\emph{GetToastedBread} used seven development layouts over ten episodes.
In the new-kitchen batch two toaster placements failed during reset.
The frozen program scored 3/8 on the initialized kitchens. We filled the two
unscored slots in the predefined order with the first kitchens that initialized.
One replacement succeeded, giving 4/10 across the completed panel.

\begin{table}[H]\centering\small
\caption{RoboCasa365 controller selection and subsequent evaluation. Each task has a single frozen controller across the three columns of Table~\ref{tab:robocasa}.}
\label{tab:robocasa-packages}
\begin{tabularx}{\linewidth}{@{}lX@{}}\toprule
\textbf{Frozen controllers} & \textbf{Relationship to new-kitchen evaluation}\\\midrule
Eight atomic tasks & Finalist selection used these new-kitchen batches.\\
Counter-to-cabinet & The donor was fixed before the atomic validation batch.\\
Six composite tasks & Each selected program ran on task-specific episode sets.\\
\bottomrule\end{tabularx}\end{table}
Table~\ref{tab:robocasa-events} shows which events occurred together. Each
sequence follows the same ten episode positions within its column. The first
position corresponds to the camera view in Figure~\ref{fig:robocasa-stages}.

\ExplSyntaxOn
\newcommand{\episodedots}[1]{\str_map_inline:nn {#1}
  {\makebox[.83em]{\str_if_eq:nnTF {##1}{1}
     {\textcolor{titlegreen}{$\bullet$}}{\textcolor{black!40}{$\circ$}}}}}
\ExplSyntaxOff
\begin{table}[H]\centering\small\caption{Physical events and full-task outcomes by episode. A filled circle marks an observed event and an open circle marks its absence.}\label{tab:robocasa-events}
\begin{tabularx}{\linewidth}{@{}Xrrr@{}}\toprule \textbf{Event} & \textbf{Development} & \textbf{Familiar kitchens} & \textbf{New kitchens}\\
\midrule\multicolumn{4}{@{}l}{\textbf{SetUpCuttingStation}}\\
Grasp knife & \episodedots{0111111010} & \episodedots{1100110111} & \episodedots{1001010110}\\
Knife on board & \episodedots{0100010010} & \episodedots{0000000000} & \episodedots{0001011000}\\
Grasp meat & \episodedots{0100010010} & \episodedots{0000000000} & \episodedots{0000011000}\\
Meat on board & \episodedots{0100010010} & \episodedots{0000000000} & \episodedots{0000011000}\\
Full task & \episodedots{0100010010} & \episodedots{0000000000} & \episodedots{0000011000}\\
\midrule\multicolumn{4}{@{}l}{\textbf{CategorizeCondiments}}\\
Grasp bottle & \episodedots{1111111110} & \episodedots{1110111011} & \episodedots{1011101011}\\
Bottle in cabinet & \episodedots{1101101110} & \episodedots{0110111010} & \episodedots{0011101001}\\
Bottle beside matching bottle & \episodedots{1101101000} & \episodedots{0110001010} & \episodedots{0010100000}\\
Grasp shaker & \episodedots{1110111011} & \episodedots{1101111111} & \episodedots{0111111111}\\
Shaker beside matching shaker & \episodedots{1100101000} & \episodedots{1100010100} & \episodedots{0100111101}\\
Full task & \episodedots{1100101000} & \episodedots{0100000000} & \episodedots{0000100000}\\
\bottomrule\end{tabularx}\end{table}

\clearpage
\section{Cobot Magic deployment details}
\label{app:mobile}

The Cobot Magic case studies test two adaptations of mobile household controllers
(Section~\ref{sec:mobile}). In both, the robot must leave a navigation goal,
move within reach of a partially observed object and verify pickup on the physical gripper.

\paragraph{Hardware and twin.}
A Tracer2 differential-drive base carries two six-joint Piper arms, two-finger
grippers and three Orbbec Dabai DC1 RGB-D cameras (head and wrists). Two
teleoperation leader arms remain parked. An onboard i7-14700 with 32\,GB RAM
and an 8\,GB RTX 4060 runs perception and control. The Isaac Sim 5.1 twin
uses the measured camera calibration, masses and actuator limits. It emulates the
CAN protocols of both arms and base and the serial packets of the CH110 IMU, so the
same vendor drivers run under ROS~2. Physics advances at 200\,Hz and cameras publish
at 30\,Hz. Firmware speed compensation keeps odometry consistent when simulation
falls behind wall time. Command guards reproduce measured latency and acceleration limits.

\paragraph{Perception and navigation.}
RTAB-Map~\citep{labbe2019rtabmap} constructs the room map and localizes the robot.
Nav2~\citep{macenski2020marathon2} navigates between fixed stations using NavFn and
Regulated Pure Pursuit with a rotation shim. After a failed goal it can clear the
costmaps, back up and replan up to four times. Calibrated depth localizes SAM~3 masks
and supplies live obstacle geometry for navigation and MoveIt~2~\citep{coleman2014moveit}
arm checks. During transport the carried object is removed from the obstacle cloud and
included in the robot footprint.

Figure~\ref{fig:cobot-shared-interface} follows a sensor observation through the controller and back to the drives.

\subsection{Deployed revisions and physical trial protocol}
\label{app:mobile-trials}
On the carton task, the adapted controller checks pickup from measured gripper effort,
backs away from the table by odometry, then chooses a visible free area of the worktop.
During cleanup, the robot closes the final gap by odometry after Nav2 stops, updates
the grasp from a new view, turns the base or retries as needed, and measures basket
clearance before release. It checks that both tables are empty. The coding agent used
physical logs and recordings to adapt the selected simulated strategies under operator
supervision. The simulator has no corresponding grasp-effort signal.

In simulation, the cleanup controller picks up one package from one of three possible tables. On hardware, each trial starts with two packages on different tables. Table~\ref{tab:mobile} reports the physical outcomes for both tasks.

For juice transfer, the robot reached the worktop in the remaining trial but did not withdraw its arm. The trial record leaves release unconfirmed. The mean is 0.95 if release earned half credit and 0.90 otherwise. For cleanup, a trial earns half credit per package left in the basket. Thirteen of twenty packages were delivered.

\clearpage
\section{Tabletop reconstruction and physical deployment}
\label{app:tabletop-transfer}

\subsection{SO-101 cup shuffle}
\label{app:shell-transfer}
A scene-editing agent fitted a MuJoCo twin to three teleoperated demonstrations
with three, four and eleven exchanges. A separate visual critic compared synchronized
table and wrist images and identified discrepancies in hand placement and cup visibility.
The editor revised simulated grips accordingly. Recorded joint positions supplied the arm
replay. The reconstruction record gives no numerical convergence criterion.

In the released reproduction package, MuJoCo 4.0.1 renders nominal
$78\times78\times85$\,mm cups and a 37\,mm cube. Table and wrist cameras have
vertical fields of view of $68.15^\circ$ and $64.68^\circ$. The scene manifest
includes the two coordinate frames, lens distortion and hover tolerances. The
full calibration is bundled with the supplementary data. The simulator varied speed
and cup trajectories (row or shallow triangle), cup and cube scales independently
by up to 5\%, hand size and grip, and sleeve length and color. Only the range of
table-camera gain had a measurement from the source recordings. Camera stress bounds
represent engineering perturbations.

The seed solved 12/36 development shuffles. The first edit retained multiple possible
cup identities through occlusion and solved 36/36. Each of four selected revisions
solved all 96 held-out simulated shuffles, including 24 with five to fifteen exchanges.
The physical demonstration in Figure~\ref{fig:mikasa-shell-game} is
qualitative. Released videos alone do not define a physical success-rate denominator.

\subsection{RoboChemist tube handling}
\label{app:chem-transfer}
\begin{figure}[!htbp]
\centering
\includegraphics[width=0.67\linewidth]{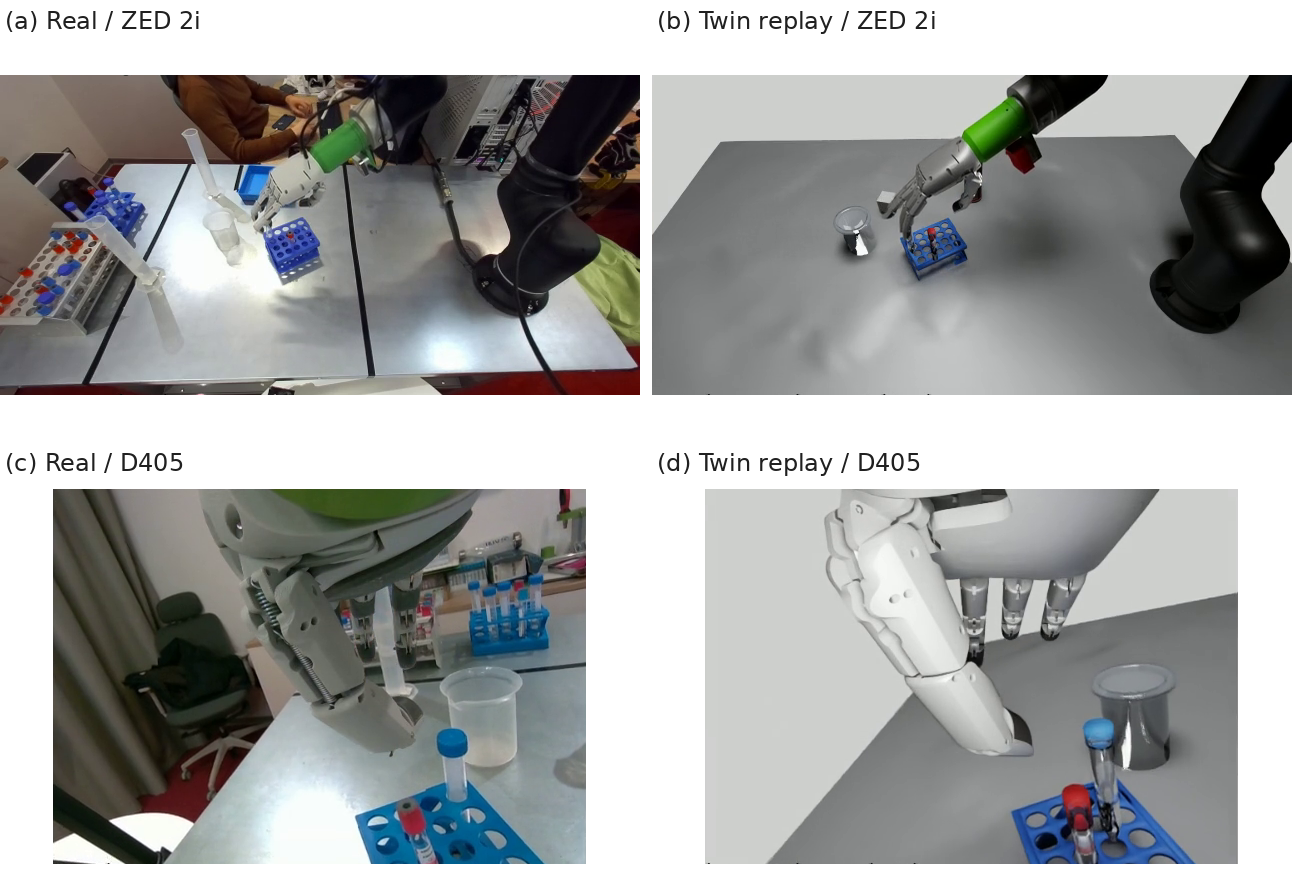}
\caption{\textbf{Real-to-simulation correspondence.} Fixed ZED 2i
and wrist-mounted D405 views of a recorded physical execution (left)
and the corresponding digital-twin replay (right).}
\label{fig:robochemist-twin}
\end{figure}

In Isaac Sim the digital twin combines the measured laboratory geometry, calibrated
cameras and demonstrated grasp poses. Teleoperation supplies reference hand-closing
and manipulation sequences. An explicit grasp-assistance rule approximates tube
retention in the tendon-driven hand. Figure~\ref{fig:robochemist-twin} pairs the real
camera views with a replay to show where simulated contact and occlusion matter.

\paragraph{Initialization and transfer.}
Programs in simulation receive two RGB-D streams, proprioception, calibration and static
geometry. They command the tool-center-point pose and hand channels. Development varies
initial arm pose, object configuration and occlusion. Motion checks cover joint limits,
self-clearance, camera and operator keep-out regions, speed and non-target contact.
Bootstrap builds its first controller from the task specification. Ported starts from the
demonstration-informed reference planner. Services starts without the reference and adds
external services. Its selected program invoked SAM~3. The available cuRobo, CoTracker3
and M2T2 services were never called.

On hardware the three adapted strategies share a pilot for incremental Cartesian or joint
motion, finger closing, live perception and path checks. Ported expands approach headings
and joint-space recovery. Bootstrap uses flatter, lateral approaches and recenters the arm.
Services adapts wrist orientation and target offsets to obstacles and revises grasp retries,
lift and placement. Physical recordings guided these edits before the counted comparison.

\paragraph{Counted attempts.}
The first ten supervised physical attempts per strategy vary the rack position, target
socket and tray placement. Success requires extracting the selected tube and releasing it in
the tray. Services, Ported and Bootstrap succeeded in 7, 6 and 3 attempts, respectively
(Table~\ref{tab:robochemist}). The video index links recordings for these 16 counted
successes, and identifies one additional Services recording outside the count.
It does not give per-trial rack poses, socket IDs or interventions for all 30 trials.
Figure~\ref{fig:robochemist-execution} illustrates one counted Services success.
\begin{table}[H]
\centering\small
\caption{\textbf{RoboChemist tube-to-tray success rates (SR) and token usage.}
Simulation scores use 30 development episodes per source program.
Real-robot scores use the first ten counted attempts per adapted
strategy executed through the common pilot without additional on-robot
training or evolutionary optimization. Token counts are in millions (M). Output tokens are included in the total, which also counts cached input.}
\label{tab:robochemist}
\renewcommand{\arraystretch}{1.15}
\setlength{\tabcolsep}{4pt}
\begin{tabularx}{\linewidth}{@{}Xrrrr@{}}
\toprule
\textbf{Approach} & \textbf{Total tokens} & \textbf{Output tokens} & \textbf{Simulation SR} & \textbf{Real-robot SR} \\
         & \textbf{incl.\ cache (M)} & \textbf{(M)} & \textbf{(dev., $n=30$)} & \textbf{($n=10$)} \\
\midrule
Services    & 252.028  & 2.387 & \textbf{100.0\%} & \textbf{70.0\%} \\
Ported$^{*}$ & 1787.342 & 5.604 & 93.3\%          & 60.0\%          \\
Bootstrap   & 202.550  & 1.970 & 63.3\%          & 30.0\%          \\
\bottomrule
\end{tabularx}
\par\smallskip
\begin{minipage}{\linewidth}
\footnotesize
$^{*}$Includes estimated tokens spent developing the ported planner.
\end{minipage}
\end{table}

Ported includes estimated development of the original controller. The reported totals
include cached input. Separate measurements for physical adaptation and a complete cache
breakdown were unavailable. The three budgets differ and the deployment required adaptation,
so the observed ranking cannot establish a service effect or zero-shot transfer.

\section{Implementation details of GigaEvo-Robotics}
\label{app:robot-method}

The sections below specify how the worker executes and scores a planner,
how the archives retain edits and how experience reaches the next task.
The companion records the exact software revisions, runtime contracts and
campaign-specific settings.

\subsection{Planner representation and runtime interface}
\label{app:robot-interface}

The worker verifies the package manifest, its entry file (usually
\texttt{main.py}), the hashes of every module, and any vendored skill pins.
For each episode, \texttt{make\_planner(spec)} creates the controller and
\texttt{reset(info)} supplies its horizon and any declared task instruction.
Each \texttt{act(obs)} maps sensor arrays and controller state to one finite
action vector, which the native host dimension-checks and clips to $[-1,1]$.
Optional \texttt{log()} exposes controller stages for diagnosis.
For example, the mobile PandaOmron has 12 command channels including its
base and torso. The stationary MIKASA Panda accepts seven arm and gripper
commands. The companion includes the runtime contracts and hashed radio manifest.

A planner may submit permitted inputs to a registered service while the
simulation waits. For instance, a SAM3~\citep{carion2026sam3segmentconcepts}
mask and observed depth can locate a target for
cuRobo~\citep{sundaralingam2023curobo}. Cached object models or a known
collision map additionally require a declared prior.

\subsection{Information isolation and permitted feedback}
\label{app:robot-feedback}

The evaluator sends a separate planner process the task's allowed sensor
arrays. Static package checks and worker filesystem and system-call
restrictions protect this boundary. The receipt records the active
restrictions. A missing required isolation level is an infrastructure
failure. Table~\ref{tab:robot-access} distinguishes execution inputs
from the editor's evidence and the evaluator's private measurements.

\begin{table}[!htbp]
\centering\small
\caption{Information available during execution, editing and scoring.
Conditional access (C) requires a declared prior, available sensor, enabled
channel or admissible provenance. Dashes denote withheld or unused inputs.
For the evaluator, entries refer to the information used to score a
development rollout.}
\label{tab:robot-access}
\begin{tabularx}{\linewidth}{@{}Xcccc@{}}
\toprule
\textbf{Source} & \textbf{Planner} & \textbf{Strict editor} & \textbf{Assisted editor} & \textbf{Evaluator} \\
\midrule
RGB, depth if present, proprioception & Yes & C & C & Yes \\
Planner stages, commands, service replies & Yes & C & C & C \\
Calibration, declared geometry or map & C & C & C & C \\
Official development outcomes and SR & --- & Yes & Yes & Yes \\
Verified subgoals, grasp checks and contact diagnostics & --- & --- & C & C \\
Simulator state, including global poses & --- & --- & --- & Yes \\
Episode seed and scene identity & --- & --- & --- & Yes \\
Full benchmark goal-predicate values & --- & --- & --- & C \\
Historical planner packages from the library & --- & --- & C & --- \\
Insight banks and pinned task facts & --- & C & C & --- \\
Feedback from interactive development trials & --- & C & C & C \\
Held-out outcomes during search & --- & --- & --- & --- \\
\bottomrule
\end{tabularx}
\end{table}

Interactive trials use the same evidence filter as scored development
receipts. The editor sees episode indices and may inspect robot-camera
frames. Under strict feedback, a base-motion estimate requires observed
odometry. Assisted editing may expose selected contacts and verified
subgoals. Strict editing excludes historical packages and unmarked insight
banks, although a launch may supply a fixed seed. Held-out outcomes enter
neither editing nor memory.

On RoboMME Original, developers could study task code and demonstrations
and run closed-loop training episodes. The Plus R0 protocol used released demonstrations,
16 Original bootstrap packages and offline review, with zero Plus simulator
starts before freezing (Appendix~\ref{app:robomme-results}). The BEHAVIOR
detector mutation used assisted diagnostics and a known-scene motion service.

\subsection{Paired admission and archive management}
\label{app:robot-search}

\equationrefalias{eq:robot-progress}{eq:method-progress}
\equationrefalias{eq:robot-fitness}{eq:method-fitness}
\equationrefalias{eq:robot-descriptor}{eq:method-descriptor}
\equationrefalias{eq:robot-parent}{eq:method-parent-selection}
Equations~\eqref{eq:method-progress}--\eqref{eq:method-descriptor}
define development quality and the three behavior coordinates.
Only complete evaluations enter selection. At official success, a
satisfied predicate may receive immediate credit once its prerequisites hold.
Missing progress or descriptor measurements contribute zero.
A stationary base or a task without grasps collapses the corresponding
descriptor axis. Strategies that differ in timing can occupy the same cell.

\begin{figure}[htbp]
\centering
\includegraphics[width=\linewidth]{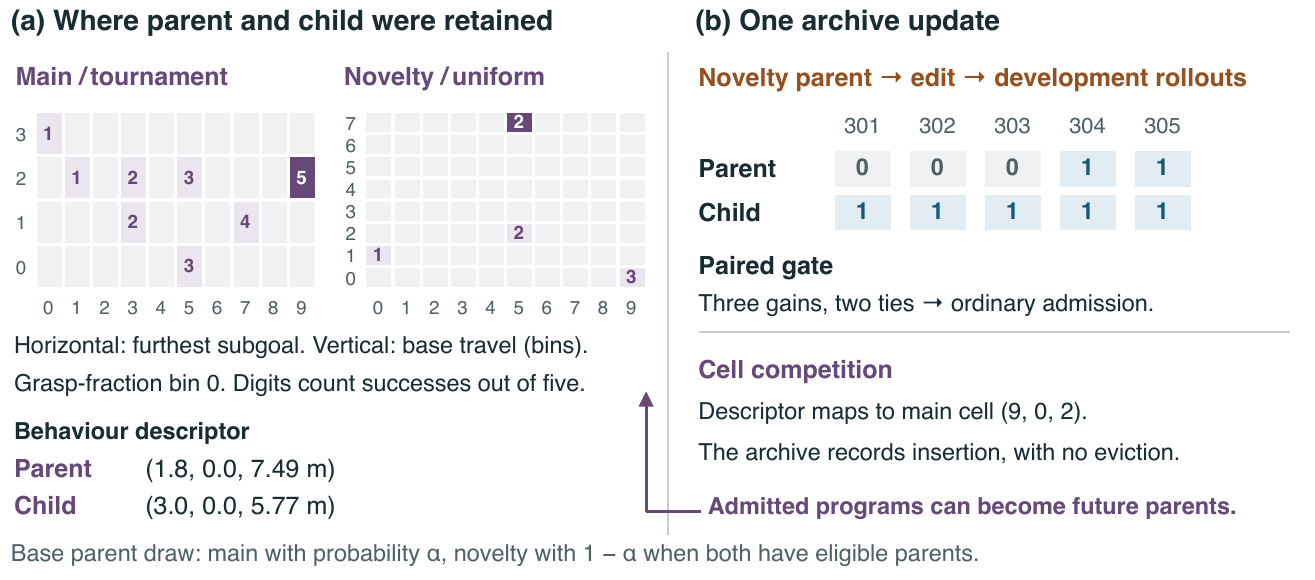}
\caption{\textbf{Parent selection and cell competition in a radio search.}
The saved main and novelty grids are shown at grasp-fraction bin zero.
The horizontal and vertical axes index furthest subgoal and base travel.
The grids discretize the same descriptors at different resolutions.
The highlighted child solved all five matched development episodes.
Sampling and routing connect this measured snapshot to the next edit.}
\label{fig:radio-map}
\end{figure}

Under Eq.~\eqref{eq:method-parent-selection}, the reference profile samples
the best of up to four main elites with probability 0.8 and otherwise draws
uniformly from novelty. Main breaks quality ties by recency. If the sampled
parent is busy, the coordinator tries another elite on the same island,
then the other island. Figure~\ref{fig:radio-map} shows a measured example.

\paragraph{Paired comparison.} Algorithm~\ref{alg:robot-gate} matches
the child to its first parent by seed, layout and style. Missing parents
and legacy parents with index-only keys bypass pairing. A key-set
mismatch between comparable receipts rejects the child. For
$z_i=(s_i,g_i,u_i)$, take the first coordinate $j$ satisfying
$|z_{ij}(P')-z_{ij}(P)|>\epsilon_j$, where
$\epsilon=(10^{-3},10^{-3},0.2)$. Its sign decides the episode. A
difference exactly at tolerance passes to the next coordinate. If none
differs, the episode ties. $D^+$ and $D^-$ denote improved and degraded
episodes. The ordinary route $J$ tries main before novelty.

\begin{algorithm}[!htbp]
\small
\caption{Paired admission of a scored child in the reference profile}
\label{alg:robot-gate}
\begin{algorithmic}[1]
\Require Parent $P$, child $P'$, complete development receipts, archives $\mathcal A$
\Ensure Updated archives and recorded disposition
\State $J\gets[\mathrm{main},\mathrm{novelty}]$ \Comment{ordinary routing order}
\If{parent has comparable episode keys}
  \State \textbf{if} key sets differ \textbf{then return} reject
  \State Compare (success, verified fraction, next-subgoal progress) in order, using tolerances $\epsilon$
  \State Let $D^+$ and $D^-$ be the episodes with a gain and a loss, respectively
  \If{mixed and success-priority applies}
    \State \textbf{if} replication does not confirm the new success \textbf{then return} reject
  \ElsIf{$D^+\ne\varnothing$ and $D^-\ne\varnothing$}
    \State \textbf{if} mixed draw fails \textbf{then return} reject
    \State $J\gets[\mathrm{novelty}]$ \Comment{direct submission}
  \ElsIf{$D^+\ne\varnothing$}
    \State \textbf{if} required marginal-gain recheck fails \textbf{then return} reject
  \Else
    \State \textbf{if} $|D^-|>1$ \textbf{then return} reject
    \State \textbf{if} $|D^-|=1$ and the recheck fails to clear it \textbf{then return} reject
    \State \textbf{if} neutral-drift draw fails \textbf{then return} reject
  \EndIf
\EndIf
\State On the ordinary route select the first island in $J$ whose cell check permits $P'$
\State On direct submission select novelty without the routing check
\State \textbf{if} no island selected \textbf{then return} reject
\State Expand bounds and reindex if necessary, then attempt insertion in the selected island
\State On insertion, optimize dynamic bounds and enforce capacity. Record the disposition
\end{algorithmic}
\end{algorithm}

\begin{figure}[!htbp]
\centering
\includegraphics[width=\linewidth]{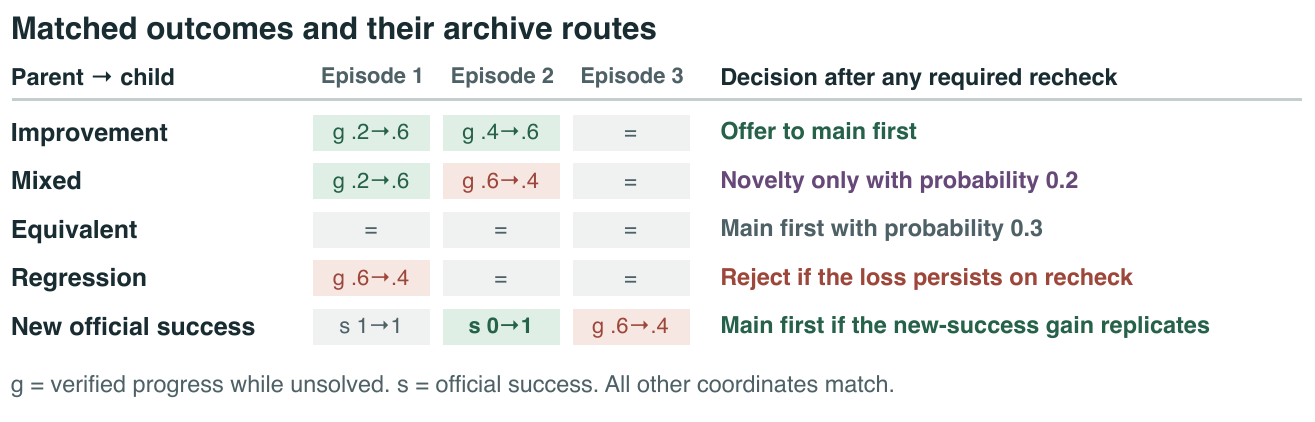}
\caption{\textbf{Parent--child comparisons on matched episodes (schematic).}
Each row describes a different proposed edit. Columns show changes in
official success $s$ or verified progress $g$. The final column shows the
archive route after any required recheck, with probabilities from the
reference profile. A child that passes the paired check still competes with the current planner in
its behavior cell.}
\label{fig:robot-gate-cases}
\end{figure}

The reference profile rechecks a pure gain once if only one episode
improves or all gains occur on $u_i$. Each repeat must preserve at
least one original gain on the same or an earlier coordinate and lose
no episode on $s_i$ or $g_i$. A mixed edit earns success priority if it
gains a success, preserves all parent successes and loses progress only
on episodes both programs fail. Each repeat must remain better, retain
all parent successes and solve at least one originally gained success.
Without rechecks this exception is unavailable. Other mixed edits go
directly to novelty with probability 0.2. A single pure regression clears
only if every repeat has no losses. Cleared and neutral edits need a 0.3
drift draw. The parent's receipt remains fixed. The child's first scores
supply archive fitness (Figure~\ref{fig:robot-gate-cases}).

\paragraph{Cell competition.} For $m_j$ bins and current bounds
$[l_j,h_j]$ along coordinate $j$, the index is

\begin{equation}
 c_j=\min\{m_j-1,\max\{0,\lfloor m_j(b_j-l_j)/(h_j-l_j)\rfloor\}\}.
 \label{eq:robot-bin}
\end{equation}

with a constant axis mapped to zero. Initial limits for $(f,r,\ell)$
are $[0,10]$, $[0,1]$ and $[0,20]$ m, respectively. Adaptive bounds
tighten or expand within those limits with a 10\% buffer and reindex
elites. Main has $10\times4\times4$ bins and at most 75 residents.
A newer exact quality tie wins a comparison with probability 0.3.
Routing and insertion each compare the incumbent. Main evicts by lowest
primary fitness at capacity. Novelty uses $10\times8\times8$ bins, keeps
the newer valid program per cell and evicts the oldest beyond 16.
Migration is off. The radio profile stops on Q-score and uses $F_D$
for main-cell competition.

The detector child improved from $(0,0.5,0)$ to $(1,1,1)$ on layouts
307 and 308, preserved the other eight outcomes and entered the main
archive. The radio child in Figure~\ref{fig:radio-map} improved from 2/5
to 5/5 on its five matched layouts. A separate two-parent implementation permits a read-only donor. Its paired baseline is
the first parent and single-parent Memory V2 is disabled.

\subsection{Experience-guided bootstrap and population initialization}
\label{app:robot-bootstrap}

A fixed recipe loads a named package. A composer recipe builds packages
with a designated script. Sequential bootstrap starts from a robot
template, retrieves compatible experience and repairs drafts on a guarded
scratch panel $S$. Admission-only mode tests a hash-pinned advisory
package against a metric floor without calling a coding agent.

\phantomsection\label{app:bootstrap-template}
\paragraph{BEHAVIOR template.} Before the agent adds task behavior, the
template converts joint encoder readings to normalized targets, holds
the arms, sets both grippers and leaves the base stationary.

For instance, the template maps a sensed joint position $q$ and its bounds
$[q_{\min},q_{\max}]$ to the normalized command
$\operatorname{clip}(2(q-q_{\min})/(q_{\max}-q_{\min})-1,-1,1)$.
The companion includes the Python implementation and action slices.

The adapter writes robot-specific facts to \texttt{embodiment.py}.
Algorithm~\ref{alg:robot-bootstrap} grades each submitted draft on $S$
separately from its optional interactive trials.

\begin{algorithm}[!htbp]
\small
\caption{Construction and admission of scratch drafts}
\label{alg:robot-bootstrap}
\begin{algorithmic}[1]
\Require Template, library $\mathcal L_0$, scratch episodes $S$, budgets, keep count $n_{\rm keep}$
\Ensure Ranked package trees $\mathcal P_0$ for scored evaluation
\State Set prefix length $p\gets1$ and completed drafts $\mathcal B\gets\varnothing$
\For{each draft allowed by the attempt and wall-clock budgets}
  \State Start from the best draft in $\mathcal B$ at prefix $p$, or from the template
  \State Retrieve compatible experience, edit and optionally test on subsets of $S$
  \State Grade the submitted package on $S$
  \If{the evaluation completes}
    \State Save the tree, scratch metrics and prefix scores in $\mathcal B$
    \State Advance $p$ while its score reaches threshold and later stages remain
  \EndIf
  \If{early admission enabled and $n_{\rm keep}$ drafts qualify} \State \textbf{break} \EndIf
\EndFor
\State \Return the top $n_{\rm keep}$ qualifying trees, or signal that scored search has no seed
\end{algorithmic}
\end{algorithm}

\begin{figure}[!htbp]
\centering
\includegraphics[width=\linewidth]{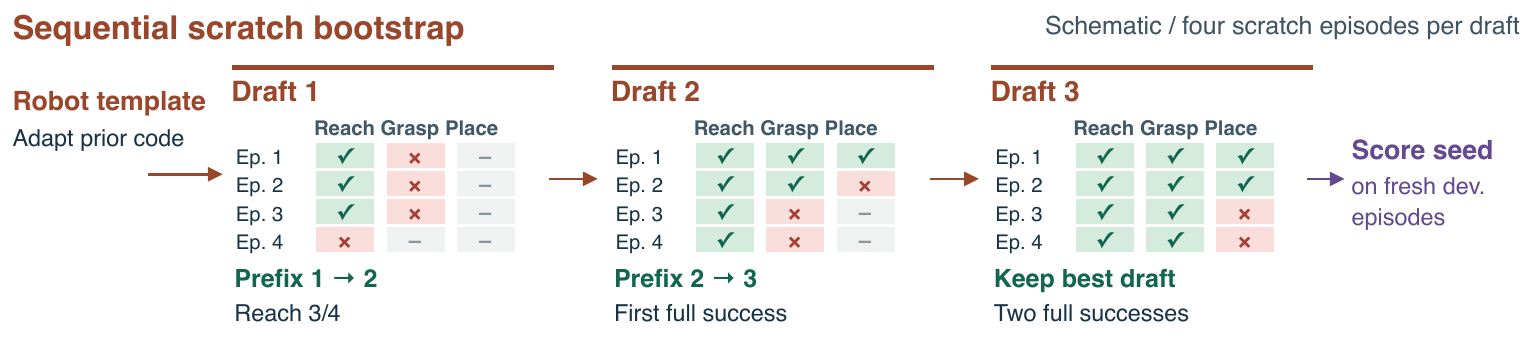}
\caption{\textbf{Sequential bootstrap on scratch episodes (schematic).}
Three drafts are graded on four scratch episodes with early admission disabled.
Ticks mark verified subgoals, crosses the first missed stage and dashes
stages beyond it. The agent starts the next draft from the best measured
package so far. Only the retained tree advances to scored development
evaluation.}
\label{fig:robot-prefix}
\end{figure}

\equationrefalias{eq:robot-scratch-prefix}{eq:method-prefix}
The worker rounds the prefix score in Eq.~\eqref{eq:method-prefix} to four
decimals and advances while it reaches 0.5 and another stage remains
(Figure~\ref{fig:robot-prefix}). With a configured quality floor, the
draft's score must strictly exceed it. Without one, any fully evaluated draft
is eligible. Only the selected trees enter scored development.
Table~\ref{tab:robot-knobs} gives the reference budgets.

\begin{table}[!htbp]
\centering\small
\caption{Base budgets for the sequential scratch bootstrap. Time limits
apply at different levels and a run may finish before any bound is reached.}
\label{tab:robot-knobs}
\begin{tabularx}{\linewidth}{@{}lX@{}}
\toprule
\textbf{Level} & \textbf{Reference settings} \\
\midrule
Drafting stage & 3 drafts, 14,400 s total, up to 1 seed. Early stop upon admission off.\\
One draft & 150 agent turns, 4,800 s agent timeout. Up to 4 interactive calls of at most 3 scratch episodes each.\\
Interactive trials & 900 s per call, 2,400 s cumulative per draft.\\
Measured draft & Full designated scratch set, up to 2 infrastructure retries with a 60 s delay.\\
Progression & Prefix threshold 0.5. Quality metric unset, optional strict floor defaults to 0.\\
\bottomrule
\end{tabularx}
\end{table}

A separate population utility starts from evaluated seeds, chooses parents
across distinct furthest-subgoal values and grades capability-focused
edits on development. Its exported trees can seed later searches. In a
stage-start arena, the evaluator instead prepares an intermediate physical
state before one episode.

\subsection{Coding agent and mutation context}
\label{app:robot-mutation}

The coding agent receives a writable parent package and a separate context
directory (Table~\ref{tab:robot-mutation-context}). It edits allowed paths,
optionally tests indexed development subsets, and submits a package and
hypothesis note. The worker excludes the note from executable code, checks
frozen paths and the entry point, and can reject unchanged or previously
seen packages before scoring. Each valid submission receives a fresh
full-panel evaluation. The attempt record binds the parent and child
digests, patch, prompt, backend and library snapshot.

\begin{table}[!htbp]
\centering\small
\caption{Sources of mutation evidence. Every edit receives the task and parent context. Optional channels supply only the evidence allowed by the campaign.}
\label{tab:robot-mutation-context}
\begin{tabularx}{\linewidth}{@{}lX@{}}
\toprule
\textbf{Evidence available to the editor} & \textbf{How it informs the next program} \\
\midrule
Task and package rules & Specify the robot's sensing and action interface, editable modules and required entry point.\\
Parent evaluation & Establish the baseline with scored episode outcomes, permitted telemetry and available camera frames.\\
Earlier attempts & Summarize recent edits to the same parent and recurring failures across lineages.\\
Optional diagnosis & Relate a stalled stage or failed action to evidence in a trace or image.\\
Memory and experience & Supply a delivered recommendation, compatible procedures or code from previous tasks, when enabled.\\
\bottomrule
\end{tabularx}
\end{table}

For the edit that repaired detector mounting, the prompt directed the agent to
failed episode indices 6 and 7 and asked it to “Cite visible
evidence with image path and step/time in HYPOTHESIS.md.” The patch added
a second-stance reachability search in \texttt{nail.py} and marked its
replanning stage in \texttt{main.py}. Four interactive calls of three
episodes each informed the edit. The scored ten-layout development result rose
from 8/10 to 10/10 (Appendix~\ref{app:robot-evidence}).

\subsection{Intra-task evolutionary memory}
\label{app:robot-memory}

Memory V2 chooses whether the coding agent sees an additional card when
editing a parent. A card contains text, a bank ID, a kind (insight or
program) and a payload digest. A program card describes a strategy. Its
executable code lives in the task dossier. The reference profile summarizes
up to 24 prior children, excludes cards from ineligible lineages and limits
outstanding assignments to two per card. Runs can explicitly share a bank.
The radio run started with an empty local bank.

\equationrefalias{eq:robot-card-utility}{eq:method-memory-utility}
\paragraph{Estimating the value of a card.}
Memory V2 fits separate models for immediate fitness change, invalid
offspring and delayed gains. It conditions them on parent fitness, search
iteration and behavior coordinates, with shared and card-specific effects.
For valid children, measurement variance adds to the Gaussian residual
variance. Invalid children train only the logistic invalidity model.
Censored attempts supply no numeric outcome. After 32 same-island opportunities,
an admitted descendant up to depth three can contribute additional gain.
The resolver subtracts the immediate gain and credits overlapping improvements
to the nearest eligible ancestor. Equation~\eqref{eq:method-memory-utility}
combines posterior draws under delivery and withholding using the feasible
gain interval of the parent. The companion records the feature map, priors
and inference settings.

\paragraph{Proposal and delivery.}
A card passes the reference risk gate when
$\Pr(p_1-p_0\leq0.10)>0.10$. In each proposal draw, the card with the
largest positive incremental utility wins, or the policy abstains.
Let $f_c$ and $f_{\varnothing}$ denote those frequencies. Challenger
weights $w_c$ favor runners-up and discount pending assignments. The
normalized proposal probabilities are
\begin{equation}
 \rho_c=0.95 f_c+0.05 w_c,\qquad \rho_{\varnothing}=0.95 f_{\varnothing}.
 \label{eq:robot-card-proposal}
\end{equation}
An empty eligible set forces abstention. Algorithm~\ref{alg:robot-memory-offer}
distinguishes proposal from randomized delivery. After a sweep with an
admission, the writer can create or merge a card, or leave the bank unchanged.

\begin{algorithm}[!htbp]
\caption{Assigning a memory card to one program edit}
\label{alg:robot-memory-offer}
\begin{algorithmic}[1]
\Require Parent context, eligible bank revisions, run ledger and random stream
\Ensure One recorded decision and its available immediate and delayed evidence
\State Exclude ineligible lineages and saturated cards. Fit models to eligible, completed assignments.
\State Draw a card or abstain using Eqs.~\eqref{eq:robot-card-utility} and~\eqref{eq:robot-card-proposal}.
\If{a card is proposed}
    \State Draw $a\sim\mathrm{Bernoulli}(0.70)$. Record the revision, context and assignment probabilities.
    \State Include the exact card text in the edit context if $a=1$, or withhold it if $a=0$.
\Else
    \State Record abstention and prepare the usual parent context.
\EndIf
\State Link the edit to its child. Record the terminal status, measured gain, citation and archive decision as available.
\State Refresh the posterior on later decisions. Resolve delayed credit when the opportunity window matures.
\end{algorithmic}
\end{algorithm}

\begin{figure}[htbp]
\centering
\includegraphics[width=\linewidth]{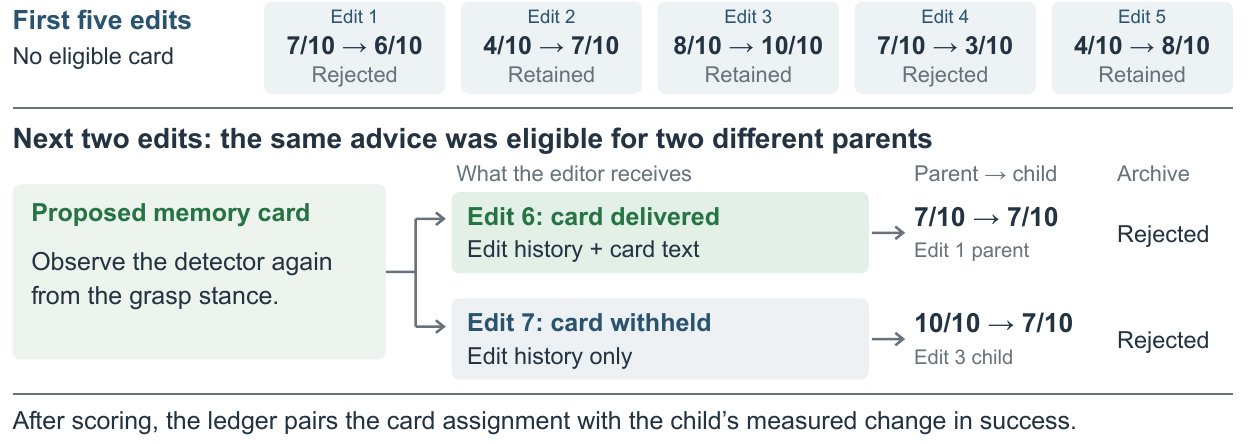}
\caption{\textbf{When does a repair suggestion reach the editor?}
Detector installation, ten development layouts per edit. The first five edits had no eligible card. Random assignment delivered the same proposed advice on edit six and withheld it on edit seven. Arrows compare each child to its own parent.}
\label{fig:memory-decisions}
\end{figure}

\paragraph{Observed use.}
Figure~\ref{fig:memory-decisions} shows a detector edit that solved ten
development layouts before any card was eligible. Across 122 distinct
coordinator ledgers for 22 tasks, 73 contain at least one decision.
Of 1,952 decisions, 1,446 listed a bank candidate before the risk gate
and 991 proposed one.
The editor received 697 cards and 294 proposed cards were withheld.
The other 961 decisions abstained. No recorded terminal cited its
assigned card. Citation is an explicit report by the editor. Among all
decisions, 1,402 had a valid endpoint, 266 were invalid, 185 were censored
and 99 lacked a terminal record. Of the valid children, 239 improved
development success rate, 856 tied and 307 regressed. The archive admitted
369 children. These counts describe exposure and outcomes under concurrent
search. They do not isolate the effect of delivery.

\begin{figure}[!htbp]
\centering
\includegraphics[width=.94\linewidth]{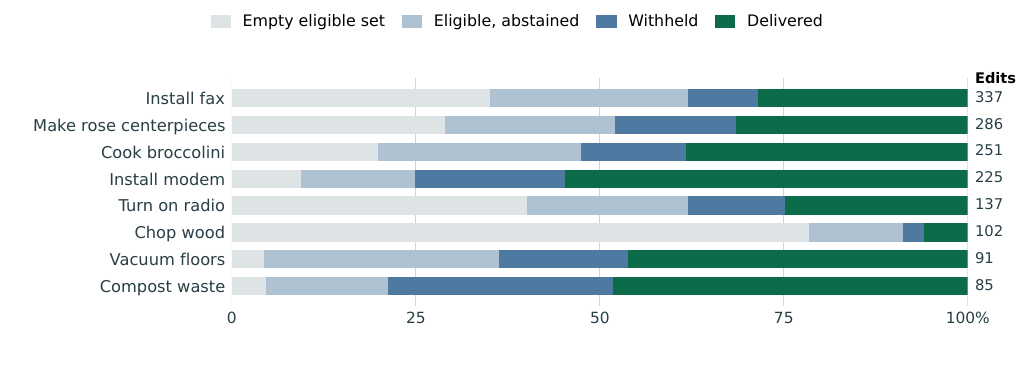}
\caption{\textbf{Opportunity to receive a memory card.} Bars show all ledger
decisions on the eight tasks with the most recorded edits. Withholding is
randomized only after a proposal. The integer at right is the denominator
for each row.}
\label{fig:robot-memory-exposure}
\end{figure}
Figure~\ref{fig:robot-memory-exposure} separates missing candidates from
deliberate abstention. Four tasks recorded delayed-credit observations
in fitted models. The sum of per-ledger peak observation counts was 95,
including zero residuals. The bundled audit gives every task's denominator
and records the evidence available at each decision.

\subsection{Retrieving experience for a new edit}
\label{app:robot-library}

A receiving agent can retrieve a complete planner, read a repair hypothesis,
or incorporate a compatible skill revision. The dossier index lists the
current task first. It ranks other tasks by exact embodiment and simulator
matches (weights 3 and 1) and Jaccard overlaps for capabilities, subgoal
types, subgoal categories, object categories and description words (weights
2, 2, 1, 2, 2). An empty union contributes zero. Up to three related tasks
scoring at least 2 are returned. Within a dossier, development coverage,
success count and then goal-predicate score rank saved packages.

\paragraph{Insight ranking.}
Pinned task facts enter the context directly. For other insights, permitted
failures and prior repair hypotheses form the query, falling back to the
task description. Obsolete, contradicted and mechanism-incompatible
records are filtered out. For eligible record $j$ the score is
\begin{equation}
 r_j = w_j (1+0.3 e_j)\frac{b_j+\gamma c_j}{1+\gamma}.
 \label{eq:robot-insight-rank}
\end{equation}
Here $b_j$ is BM25~\citep{Robertson_2009} ($k_1=1.5$, $b=0.75$), normalized
by the best positive lexical score. The embedding cosine $c_j$ is rescaled
across candidates. Its weight $\gamma=2$ falls to zero if embeddings
are unavailable. The documentation score $e_j\leq1$ credits numerical
statements and source references. The scope weight $w_j$ is 1 for the
task, 0.8 for its embodiment, 0.6 for simulator-level or portable advice,
and 0.4 for a different target. Maximal marginal relevance~\citep{Carbonell_1998}
balances relative relevance and token-vector redundancy with weights 0.75
and 0.25. Records below 15\% of a positive maximum are dropped. The budget
allows up to 30 whole records and approximately 4,000 tokens. This retrieval
can supply advice even when Memory V2 abstains.

\subsection{From a development trace to a reusable artifact}
\label{app:robot-extraction}

\equationrefalias{eq:robot-exemplar}{eq:method-skill-support}
A development exemplar links its package digest and evaluation receipt to
verified episodes. Using the support in Eq.~\eqref{eq:method-skill-support},
live extraction requires at least two episodes and at least half the
development panel. Each run may attempt a given subgoal once. The post-run
worker has a separate budget.

\begin{figure}[H]
\centering
\includegraphics[width=\linewidth]{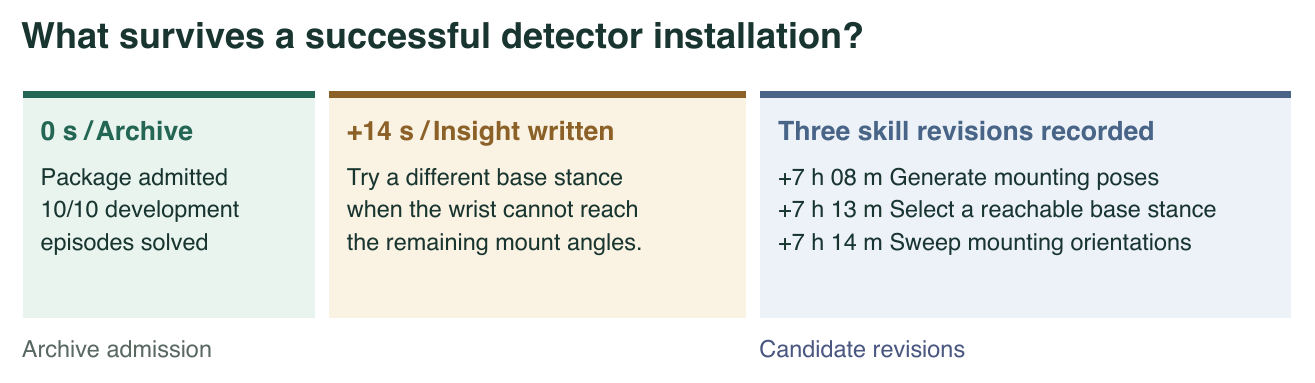}
\caption{\textbf{Experience recorded after a detector-mounting edit.}
Elapsed time starts at archive admission. The writer recorded an insight within 15 seconds. Discovery recorded three version-0.1.0 candidates just over seven hours later.}
\label{fig:experience-events}
\end{figure}

Algorithm~\ref{alg:robot-publication} and
Figure~\ref{fig:experience-events} distinguish archive admission, writing
advice and extracting executable code.
\begin{algorithm}[!htbp]
\caption{Recording experience and publishing a revision}
\label{alg:robot-publication}
\begin{algorithmic}[1]
\Require Development receipts, package store, per-run budgets, registry and publication policy
\Ensure Provenance-linked records and, when released, an immutable library snapshot
\State \textbf{On a memory refresh:} propose cards from eligible edits and permitted outcome changes
\State Deduplicate and record writer decisions in the run bank
\State \textbf{On a planner save:} compare the package with the task's best recorded planner
\State Save a qualifying package, its development evidence and dependencies as a dossier revision
\State \textbf{On a live extraction poll:} find an unattempted subgoal $j$ passing the support threshold
\If{a qualifying exemplar and an extraction slot are available}
  \State Verify the development receipt, source hash and subgoal count
  \State Ask the extractor for a procedure, an existing equivalent, or no candidate
  \State Stage any new candidate with its source, interface, tests and provenance
  \State Release the advisory candidate to the registry if publication checks pass
\EndIf
\State \textbf{On a promotion request:} verify the evidence required for the requested status
\State Commit an approved revision to a new snapshot and retain previous pins
\end{algorithmic}
\end{algorithm}
\begin{table}[!htbp]
\centering\small
\caption{Evidence stored at each granularity of reuse. A receiving task can
inspect each record before allocating a rollout.}
\label{tab:robot-artifacts}
\begin{tabularx}{\linewidth}{@{}lXX@{}}
\toprule
\textbf{Artifact} & \textbf{Identity and evidence} & \textbf{Reuse operation} \\
\midrule
Insight & Text, scope, source and applicability, with optional measured evidence
& Retrieve a hypothesis and implement or test it on the target. \\
Skill & Version, source digest, callable interface, dependencies, supported targets, origin and status-specific evidence
& Inspect, adapt or vendor an eligible revision with a content pin. \\
Planner & Task dossier and revision, complete package, dependencies, development coverage and metrics
& Load a fixed seed or adapt selected source files. \\
\bottomrule
\end{tabularx}
\end{table}

\begin{figure}[H]
\centering
\includegraphics[width=\linewidth]{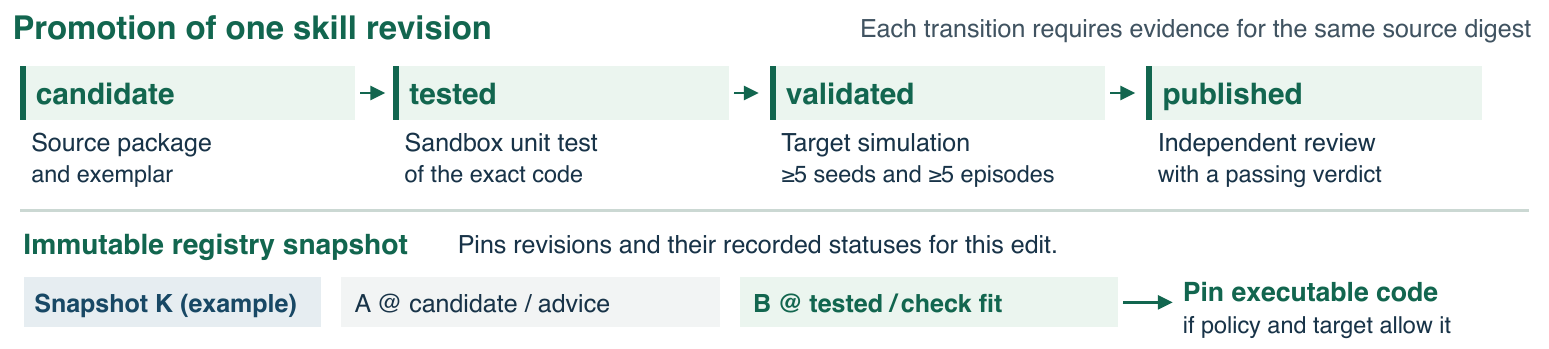}
\caption{\textbf{Promotion of a skill and release of a library snapshot
(schematic).} A snapshot may contain revisions at different statuses. The receiver pins the snapshot before editing. Status and compatibility determine which revisions may be imported.}
\label{fig:robot-lifecycle}
\end{figure}

Table~\ref{tab:robot-artifacts} describes each artifact. A candidate needs a
source. Testing requires a passing sandboxed unit test on the exact digest.
Validation checks the interface, dependencies and competing implementations,
and requires passing simulation evidence covering at least five episodes
and five distinct seeds, with evidence for each claimed target. Publication additionally requires independent
review. Deprecated revisions retain their histories. A snapshot can include
candidates as reading material. The receiver separately checks permitted
statuses, sensors, coordinate frames, controller and dependencies before
executable reuse (Figure~\ref{fig:robot-lifecycle}). Frozen runs retain one
snapshot. Live runs pin the current snapshot at the start of each edit.

\paragraph{Snapshot contents.}
The library available during the detector edit contained
31 skill names across 49 revisions (14 candidate, 15 tested, five validated,
eight published and seven deprecated). It contained 197 insight entries,
two pinned documents and 42 planner cards across 18 dossier revisions for
nine tasks. A snapshot from a second registry contained 66 skill
names across 87 revisions (50, 17, five, eight and seven in the same order),
504 insights, four pinned documents and 314 planner cards across 135 dossier
revisions for 44 tasks. A card occurrence is counted in each dossier revision
that includes it. These are inventories of two identified snapshots.

\begin{figure}[!htbp]
\centering
\includegraphics[width=\linewidth]{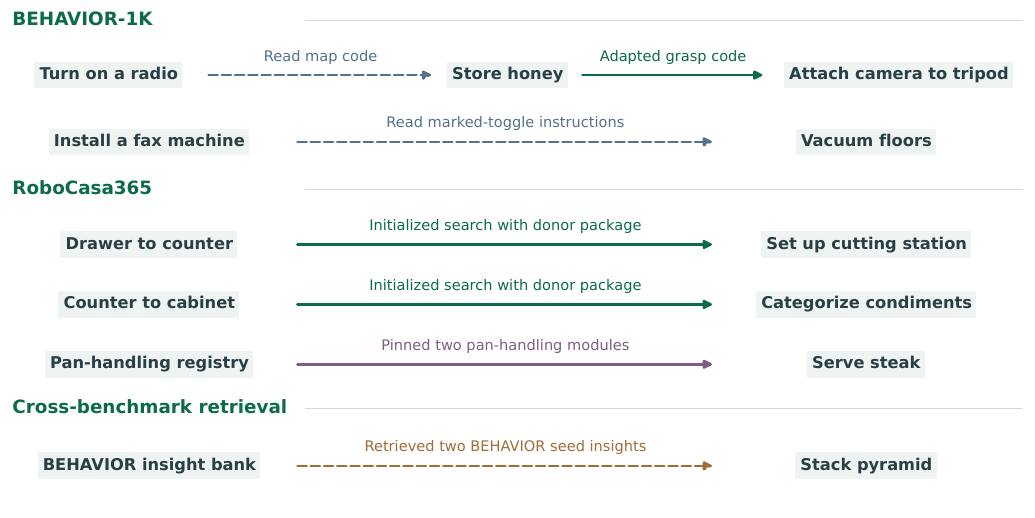}
\caption{\textbf{Documented routes from an artifact to a receiving task.}
Solid arrows show source adaptation, complete-package initialization or an
exact dependency pin. Dashed arrows show reading or retrieval. The two
RoboCasa365 donor packages initialized separate composite searches. The
cross-benchmark selection manifest records two relevant BEHAVIOR insights
as unverified in ManiSkill.}
\label{fig:robot-cross-task-reuse}
\end{figure}

\paragraph{Which artifacts reached another task?}
Figure~\ref{fig:robot-cross-task-reuse} connects named sources and receivers.
Store Honey consulted the radio controller's map code. The tripod editor
then adapted the honey acquisition modules for a camera. This adaptation
predated the extraction of three honey skill candidates. In contrast, the
fax-to-vacuum receipt records a read of candidate instructions, while
ServeSteak's manifest pins exact pan-grasp and level-carry implementations.
Runtime invocation requires a trace, and attributing a target success to
reuse requires a controlled comparison.

\begin{figure}[htbp]
\centering
\includegraphics[width=\linewidth]{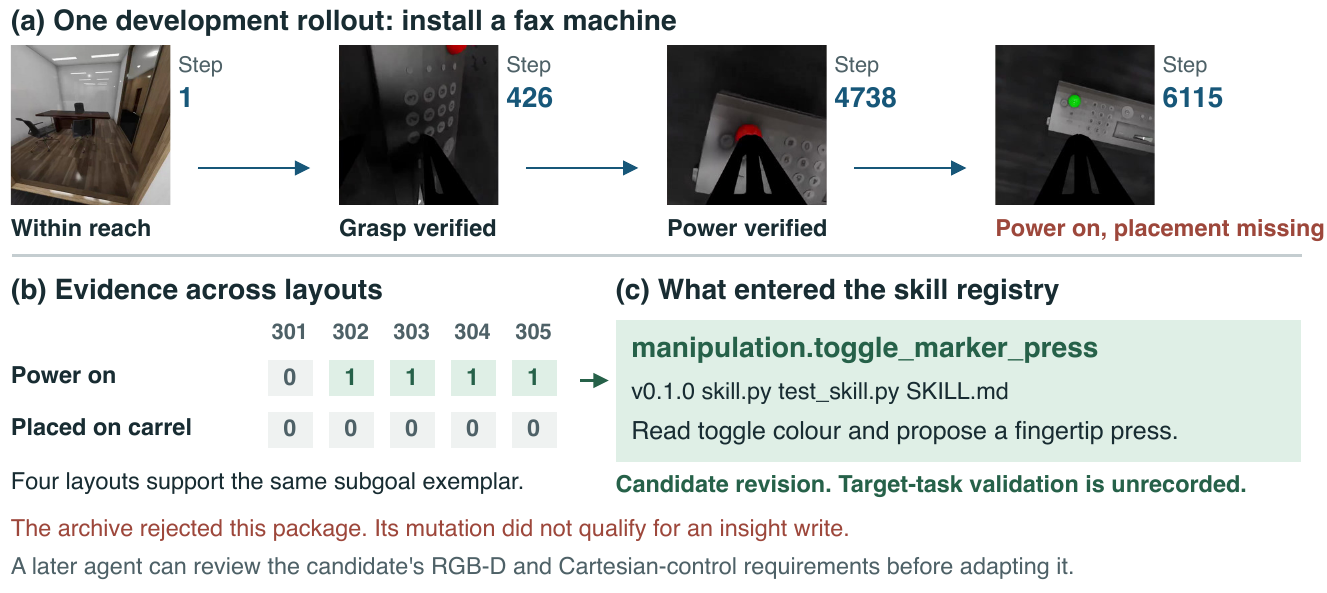}
\caption{\textbf{From a verified switch press to a skill card read on another task.}
The verified press and planner source led to an advisory candidate. A later vacuuming editor read its instructions. The source records are identified in Appendix~\ref{app:robot-evidence}.}
\label{fig:robot-evidence-paths}
\end{figure}

The fax exemplar reached the switch-on subgoal in four of five development
episodes. A vacuuming editor later read the extracted toggle-press
candidate under a published-only execution rule
(Figure~\ref{fig:robot-evidence-paths}).

\subsection{Asynchronous search and rollout termination}
\label{app:robot-async}

\begin{figure}[!htbp]
\centering
\includegraphics[width=\linewidth]{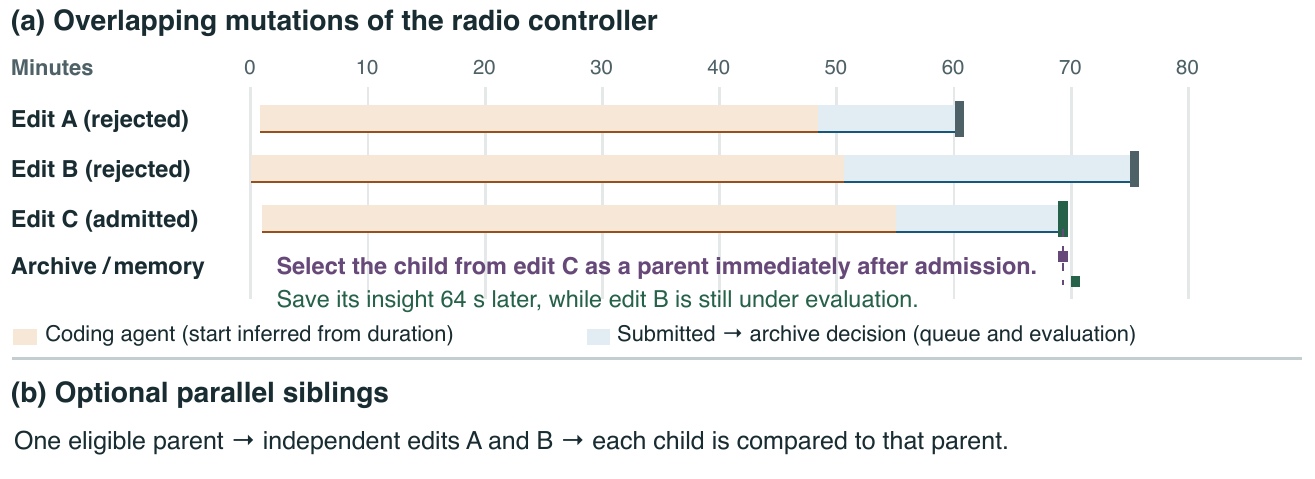}
\caption{\textbf{Overlapping edits on BEHAVIOR-1K radio.}
(a) Elapsed minutes from the earliest inferred edit start. Submission-to-admission intervals include queueing and rollout. The selected child was available as a parent before its insight was written. (b) Optional sibling mode permits overlapping edits to one parent.}
\label{fig:async-routing}
\end{figure}

Each outstanding edit pins a parent revision, its recorded episodes and a
library view. The coordinator limits outstanding edits independently of
coding slots and rollout workers. Completed children compete with the
current cell occupant. The paired comparison always uses their original
parent. By default the parent stays locked until completion. Parallel
sibling mode releases it after the edit context is prepared
(Figure~\ref{fig:async-routing}).

An incomplete worker reply can trigger an infrastructure retry.
Planner exceptions remain program errors. After a restart, the coordinator
recovers completed decisions before retrying eligible missing results.

\paragraph{Optional rollout cutoff.}
A task can end stalled episodes early using gaps between verified subgoals
on previous uncut runs. Every fifth job runs to its normal endpoint, and cut
episodes never update the gap estimate. This can suppress late recoveries.
Seven reference BEHAVIOR task profiles, including radio and detector installation,
enable this option. The campaign manifest records historical settings where recovered.

\subsection{Configuration profiles and metric roles}
\label{app:robot-profiles}

Table~\ref{tab:robot-profiles} distinguishes preset defaults, task
overrides and a stored radio configuration. Table~\ref{tab:robot-metric-roles}
identifies the metric consumed at each decision. For example, the reference
radio profile stops on accepted Q-score 1.0 while its archive still ranks
success first. The historical radio run used a success-rate stopping target.
\begin{table}[!htbp]
\centering\small
\caption{Search settings across versions. The last column is the stored
configuration of the five-episode radio archive in Figure~\ref{fig:radio-map}.
The middle settings column describes the later reference profile for the same
task. Time limits are seconds.}
\label{tab:robot-profiles}
\begin{tabularx}{\linewidth}{@{}p{.27\linewidth}XXX@{}}
\toprule
\textbf{Parameter and role} & \textbf{Robotics preset} & \textbf{Radio reference profile} & \textbf{Recorded radio run} \\
\midrule
Seed source & Configurable & Fixed dossier rev.\ 4 & Fixed known-map v23, 8 copies \\
Agent and effort & Explicit choice & Claude Opus 5.5, medium & GPT-6 Astra, high \\
Child budget / in flight & 300 / 4 & 300 / 4 & 300 / 8 \\
Worker jobs / episodes per job in parallel & Pool-dependent & 4 / 5 & 8 / 4 \\
Main parent share / tournament & 0.8 / 4 & 0.5 / 4 & 0.8 / 4 \\
Concurrent siblings & Off & On & Parent locked \\
Trial calls $\times$ episodes & $4\times3$ if enabled & $2\times2$ & $4\times3$ \\
Trial call / agent timeout & 900 / 4,800 & 3,600 / 9,000 & 1,800 / 40,000 \\
Worker attempt / evaluation stage & 5,400 / 18,000 & 10,800 / 33,000 & 10,800 / 33,000 \\
Neutral / mixed admission & 0.3 / 0.2 & 0.3 / 0.2 & 0.3 / 0.2 \\
Additional rechecks & 1 & 1 & 1 \\
Target for stopping & SR 1.0 & Q-score 1.0 & SR 1.0 \\
Live skill exchange (calls / poll / timeout) & Optional & 2 / 30 s / 300 s & 2 / 30 s / 300 s \\
Final validation shortlist & 1 by default & 1 & 1 configured \\
\bottomrule
\end{tabularx}
\end{table}
\begin{table}[!htbp]
\centering\small
\caption{\textbf{Roles of evaluation and search metrics.} The BEHAVIOR radio
and ManiSkill peg-insertion columns describe the reference profiles. Shared denotes the quantity in the reference column.
Scratch measurements rank drafts. Separate episode sets determine development,
validation and final scores.}
\label{tab:robot-metric-roles}
\begin{tabularx}{\linewidth}{@{}>{\raggedright\arraybackslash}p{.195\linewidth}
>{\raggedright\arraybackslash}X >{\raggedright\arraybackslash}p{.16\linewidth}
>{\raggedright\arraybackslash}p{.20\linewidth}@{}}
\toprule
\textbf{Decision} & \textbf{Reference configuration} & \textbf{BEHAVIOR radio} & \textbf{ManiSkill peg insertion} \\
\midrule
Task objective & Probability of official task success & Shared & Shared \\
Bootstrap rank & Scratch SR, current prefix, verified progress, next progress, recency & Fixed seed & Shared \\
Seed admission & Completed scratch evaluation, optional metric lower bound & Fixed seed & Completion, up to 3 drafts kept \\
Main parent tournament & Lexicographic $F_D$ & Shared & Shared \\
Paired gate & Per-episode $z_i=(s_i,g_i,u_i)$ & Shared & Shared \\
Main cell & Lexicographic $F_D$, recency on eligible ties & Shared & Shared \\
Size-limit eviction & Main primary fitness (SR), novelty oldest first & Shared & Shared \\
Target stop & Admitted SR reaches 1 & Q-score reaches 1 & Shared \\
Development shortlist & $F_D$, then recency & Shared & Shared \\
Validation choice & Maximum validation SR, then development rank & One candidate & Shared if finalized \\
Official reporting & Number of official successes per split divided by its episode count & BEHAVIOR task success & Environment success on insertion \\
\bottomrule
\end{tabularx}
\end{table}

Finalization ranks valid archive members by their development key, then
recency. Among shortlisted packages, validation success selects the winner,
breaking ties by development rank. Each finalist needs a complete, valid
validation record before freezing. The held-out evaluator checks split
disjointness and scores the frozen manifest.
\paragraph{Configuration of the reported evaluations.}
Table~\ref{tab:campaign-settings} gives the unit of evaluation and the evidence available before freezing.
The accompanying campaign manifest identifies task packages and distinguishes release revisions from search checkouts.
A missing launch record leaves its configuration unknown.

\begin{table}[htbp]\centering\small
\caption{Historical protocols. Episode counts refer to one selected controller per task or strategy unless a repeat is specified.}
\label{tab:campaign-settings}
\begin{tabularx}{\linewidth}{@{}lXX@{}}\toprule
\textbf{Campaign} & \textbf{Development and selection} & \textbf{Reported evaluation}\\\midrule
MIKASA & Family bootstrap, selected edits and targeted repairs. & First frozen panel, 50 seeds per task. Follow-up panels reported separately.\\
RoboMME Original & Coding agent, medium effort, training code and demonstrations. Pinned candidates selected on validation. & 50 test layouts per task at each of three policy seeds.\\
RoboMME-Plus & High-effort editor, 50 released demonstrations and prior controller code. Zero Plus development rollouts. & 50 frozen test slots per task, including reset failures.\\
BEHAVIOR-1K & Multiple initial packages, panel sizes and launch continuations. & Paired development results, grouped by task and panel.\\
RoboCasa365 & Atomic and composite packages selected on task-specific evidence. & Ten episodes per condition. Eight atomic new-kitchen sets informed selection.\\
SO-101 & Fixed selection interface, 36 development shuffles. & Four revisions on the same 96 simulated shuffles. Hardware demonstration.\\
RoboChemist & Bootstrap, Ported and Services. & 30 development episodes and ten adapted physical attempts per strategy.\\
Cobot Magic & Household strategies adapted with physical recordings. & Two deployments. Counted outcomes pending.\\\bottomrule
\end{tabularx}\end{table}

\subsection{Provenance of the worked examples}
\label{app:robot-evidence}

The companion lists the package, receipt, episode panel and source revision
for each case in the \href{run:../paper-support/data/method/worked-examples.md}{worked-example records}.
The detector record includes both scored receipts, four interactive
requests, original prompt excerpts and the submitted patch.
The five-layout radio archive and the 9/10 radio dossier use different panels.
The fax-to-vacuum record establishes that the editor read a skill card.
The two MIKASA shuffle-and-touch variants executed the same frozen package
and each scored 50/50.

\clearpage
\section{Challenge history and related robot programming systems}
\label{app:challenge-context}
\paragraph{From challenge entry to research framework.}
BEHAVIOR household activities require navigation and contact-rich manipulation over many
steps~\citep{li2023behavior1k}. The Robot Learning Collective's winning 50-task policy
combined 30-step action chunks with stage tracking~\citep{larchenko2025behavior}.
This extended the use of vision-language-action policies~\citep{kim2024openvla} to tasks
with visually similar stages, a memory requirement also tested by RoboMME~\citep{dai2026robomme}.
In the subsequent challenge, HiPhys-RSI~\citep{huawei2026hiphys} combined programs
revised from video with learned policies. Anyverse used an agent to correct policy
execution~\citep{liang2026agentic} and placed fourth~\citep{behavior2026ranks}.
The Robot Learning Collective's ninth-place hybrid delegated 14 tasks to a coding
agent~\citep{larchenko2026one}. Our entry, VERA-Volve~\citep{vera2026volve}, used
evolution to produce executable per-task planners. GigaEvo-Robotics extends this line
of work to other benchmarks and embodiments. Historical challenge scores and the
development panels in Appendix~\ref{app:behavior-frontiers} use different protocols.

\begin{table}[H]\centering\small
\caption{\textbf{Where robot programs change and what a later task can reuse.}
Entries describe the published mechanisms. Protocols, priors and development budgets
vary across systems.}
\label{tab:agent-roles}
\begin{tabularx}{\linewidth}{@{}lXXX@{}}\toprule
\textbf{System} & \textbf{When the model acts} & \textbf{How a change is assessed} & \textbf{Experience and deployment}\\\midrule
AMP1~\citep{chen2026amp} & The model issues manipulation commands during an episode. &
Live observations inform its next command. & The augmented harness retrieves persistent
episode memory. The reference policy continues to consult the model.\\
ASPIRE~\citep{lu2026aspire} & A coding agent branches and repairs control programs. &
Multimodal execution traces support diagnosis and testing of candidate fixes. &
Validated repairs become reusable skills. A synthesized program can execute the task.\\
RAX~\citep{huang2026rax} & An agent explores through tools and compiles working
decisions into code. & It tests successive versions and runs the assembled program
unattended. & Notes persist across work sessions. Executable skills are stored with
evidence of unattended success. An exception can return control to the agent.\\
HiPhys-RSI~\citep{huawei2026hiphys} & A frozen model revises hierarchical pipelines
from execution traces and video. & New executions test revised routines.
& Procedures and constraints accumulate across edits. A router selects programs or VLA
policies at inference.\\
GigaEvo-Robotics & A coding agent edits an archive-selected parent between evaluations. &
Paired layout outcomes distinguish gains from regressions before cell competition. &
Memory cards inform edits. Skills, insights and complete saved programs can transfer
across tasks. A frozen planner commands the robot.\\\bottomrule
\end{tabularx}\end{table}

Table~\ref{tab:agent-roles} compares the decision each system delegates to a model.
The cited reports do not provide a common parent-sampling rule, paired regression
threshold, or validation protocol for admitting reusable artifacts. The comparison
therefore describes mechanisms, without ranking their development efficiency.

\end{document}